\documentclass[12pt]{colt2026}
\usepackage[T1]{fontenc}
\usepackage[utf8]{inputenc}
\usepackage{times}

\usepackage{microtype,booktabs,array}
\usepackage{mathtools,seqsplit}
\usepackage{flafter}
\usepackage{tikz}
\usetikzlibrary{arrows.meta,decorations.markings}
\hypersetup{colorlinks=true,linkcolor=blue!45!black,citecolor=blue!45!black,urlcolor=blue!45!black,hypertexnames=false}

\makeatletter
\def\undefthm#1{\expandafter\let\csname #1\endcsname\relax\expandafter\let\csname end#1\endcsname\relax
  \expandafter\let\csname c@#1\endcsname\relax\expandafter\let\csname the#1\endcsname\relax}
\undefthm{theorem}\undefthm{proposition}\undefthm{lemma}\undefthm{corollary}\undefthm{conjecture}
\undefthm{definition}\undefthm{example}\undefthm{remark}
\makeatother
\newtheorem{theorem}{Theorem}[section]
\newtheorem{proposition}[theorem]{Proposition}
\newtheorem{lemma}[theorem]{Lemma}
\newtheorem{corollary}[theorem]{Corollary}
\newtheorem{conjecture}[theorem]{Conjecture}
\newtheorem{definition}[theorem]{Definition}
\newtheorem{example}[theorem]{Example}
\newtheorem{remark}[theorem]{Remark}

\providecommand{\R}{\mathbb{R}}
\providecommand{\C}{\mathbb{C}}

\providecommand{\ev}{\operatorname{ev}}

\providecommand{\spn}{\operatorname{span}}
\providecommand{\Lie}{\operatorname{Lie}}
\providecommand{\ad}{\operatorname{ad}}

\providecommand{\tr}{\operatorname{tr}}

\providecommand{\fL}{\mathfrak{L}}

\providecommand{\cT}{\mathcal{T}}
\providecommand{\cP}{\mathcal{P}}
\providecommand{\cQ}{\mathcal{Q}}

\providecommand{\cK}{\mathcal{K}}
\providecommand{\cA}{\mathcal{A}}

\providecommand{\NN}{\mathsf{N}}
\providecommand{\Hp}{\textup{(H)}}
\providecommand{\Hz}{\textup{(H$_0$)}}
\providecommand{\ant}{\operatorname{ant}}
\providecommand{\suc}{\operatorname{suc}}
\providecommand{\val}{\operatorname{val}}
\providecommand{\lev}{\operatorname{lev}}
\newcounter{runitem}
\newcounter{runitemii}
\makeatletter
\newcommand{\run@item}[1]{\par\refstepcounter{#1}\csname the#1\endcsname\enspace\ignorespaces}
\newcommand{\run@itemopt}[1]{\par #1\enspace\ignorespaces}
\newenvironment{runlist}[1]{\par\setcounter{runitem}{0}\renewcommand{\therunitem}{#1}%
  \def\item{\@ifnextchar[{\run@it@o}{\run@item{runitem}}}\def\run@it@o[##1]{\run@itemopt{##1}}}{\par}

\newenvironment{runlistn}[1]{\par\def\item{\par}}{\par}

\makeatother

\newcolumntype{L}[1]{>{\raggedright\arraybackslash}p{#1}}
\newcommand{\grad}{\nabla_{\theta}}
\newcommand{\spanof}{\operatorname{span}}
\newcommand{\diff}{\mathrm{d}}
\providecommand{\norm}[1]{}\renewcommand{\norm}[1]{\lVert#1\rVert}
\newcommand{\WW}{\mathcal{W}}
\newcommand{\eulerH}{\tag{H}\label{eq:H}}

\makeatletter
\long\def\@makecaption#1#2{\vskip 10pt
  \setbox\@tempboxa\hbox{#1: #2}%
  \ifdim\wd\@tempboxa>\hsize {\noindent #1: #2\par}\else\hbox to\hsize{\hfil\box\@tempboxa\hfil}\fi}
\makeatother

\jmlrvolume{}
\jmlryear{2027}
\ifanonsubmission
  \editor{Under Review for COLT 2027}
  \jmlrworkshop{40th Annual Conference on Learning Theory}
\else\iffinalsubmission
  \editors{}
  \jmlrworkshop{40th Annual Conference on Learning Theory}
\else
  \jmlrproceedings{}{Preprint}
  \jmlrpages{}
  \jmlryear{2027}
\fi\fi

\title[Beyond Homogeneity]{Beyond Homogeneity:\\ A Classification of Conservation Laws in Neural Networks}
\coltauthor{\Name{Alexandru Cr\u aciun} \Email{a.craciun@tum.de}\\
  \addr School of Computation, Information and Technology, Technical University of Munich, Germany
  \AND
  \Name{Debarghya Ghoshdastidar} \Email{ghoshdas@cit.tum.de}\\
  \addr School of Computation, Information and Technology, Technical University of Munich, Germany\\
  \addr Munich Center for Machine Learning, Germany
  \AND
  \Name{Harish Guruprasad Ramaswamy} \Email{hariguru@cse.iitm.ac.in}\\
  \addr Department of Data Science and Artificial Intelligence, Indian Institute of Technology Madras, India}
\ifanonsubmission
  \newcommand{\leanrepo}{[anonymized repository]}
  \hypersetup{pdfauthor={}}
\else
  \newcommand{\leanrepo}{\url{https://github.com/Craciun-Alexandru/CL-proofs}}
\fi
\ifdefined\pdfinfoomitdate\pdfinfoomitdate=1\fi
\ifdefined\pdftrailerid\pdftrailerid{}\fi

\begin{document}
\maketitle
\begin{abstract}
A conservation law is a function of the parameters that remains constant along gradient flow, irrespective of the training data and the loss function. For homogeneous activations, one such law is known for each hidden neuron. We determine when nonconstant conservation laws exist, and whether the neuron laws account for all of them. For fully connected networks of any depth and width with biases and a non-affine real-analytic activation, a nonconstant law exists if and only if the activation is a shifted power or an exponential. In both cases every conservation law is, near a generic parameter, a function of the neuron laws. Without biases only monomials remain, and we count all laws for scalar output. The proof reduces the question to a single neuron. The gradient of a law acts on each hidden neuron through one number, and perturbing the neuron shows that this number vanishes unless the activation is a power or an exponential. The same idea classifies the laws of a recurrent layer, and it shows that deep convolutional networks have no laws for activations such as softplus, GELU, and $\tanh$. We also describe how the laws behave when attention, convolutional, and fully connected blocks are composed, and we bound the drift of the neuron laws when they are not exact. All theorems and propositions of the main text are formalized in Lean~4.
\end{abstract}

\section{Introduction}\label{sec:introduction}

Gradient flow on the parameters of a neural network conserves certain quantities exactly, whatever the training data and the loss function. In a ReLU network every hidden neuron contributes one of them \citep{DHL18}. More generally, if the activation of a hidden neuron is positively homogeneous of degree $r$, $w$ denotes its incoming weights, including the bias, and $a$ denotes its outgoing weights, then
\[
  \Lambda=\norm{w}^2-r\norm{a}^2
\]
remains constant along trajectories that avoid kinks almost everywhere in time \citep{ZGWYD23}.

Such invariants are called \emph{conservation laws} \citep{MGP23}. Their values at initialization constrain the entire training trajectory and therefore restrict the minima reachable by gradient flow. They enter analyses of both convergence and implicit bias \citep[Section~5]{ZWY25}. For example, balancedness between layers (which means that the value of the conservation laws at initialization is $0$) drives convergence proofs for deep linear networks \citep{BRTW22}, and initial imbalances determine how rapidly features change in two-layer networks \citep{KRD24}.

Two natural questions remain open. First, \textbf{is homogeneity necessary for the existence of a nonconstant conservation law?} Second, when the individual neuron laws exist, \textbf{can a further independent law couple parameters across several layers?} The second question asks whether the known neuron laws are \emph{complete} \citep[Section~5.1]{ZWY25}. Table~\ref{tab:known} summarizes the answers that were known for the common architectures and the answers given in this paper.

\begin{table}[!ht]
\floatconts
{tab:known}
{\caption{Conservation laws of gradient flow for each type of architecture. Here $w$, $b$, and $a$ are the incoming weights, the bias, and the outgoing weights of a neuron. A set of laws is \emph{complete} if every law is locally a function of the laws in the set, near generic parameters unless stated otherwise. For networks without biases, set $b=0$.}}
{\footnotesize
\begin{tabular}{@{}L{0.17\linewidth}L{0.41\linewidth}L{0.36\linewidth}@{}}
\toprule
\textbf{Architecture} & \textbf{Known} & \textbf{This Work}\\
\midrule
\multicolumn{3}{@{}l}{\emph{Fully connected networks (MLPs)}}\\
Linear
 & $W_\ell W_\ell^\top-W_{\ell+1}^\top W_{\ell+1}$ \citep{ACH18,DHL18}, complete for one hidden layer \citep{MGP23}
 & ---\\
\addlinespace[1.5pt]
ReLU, leaky ReLU
 & $\norm{w}^2+b^2-\norm{a}^2$ \citep{DHL18}, complete for one hidden layer \citep{MGP23} and on some open sets at any depth \citep{GM26}
 & complete for one hidden layer with biases (Theorem~\ref{app-thm:two-count}), extra laws on other open sets (Section~\ref{app-sec:open})\\
\addlinespace[1.5pt]
$(z-z_0)^n$, $n\geq2$
 & $\norm{w}^2-n\norm{a}^2$ for $z^n$ \citep{ZGWYD23}, complete if identifiable \citep{NM26}
 & $\norm{w}^2+(b-z_0)^2-n\norm{a}^2$, complete (Theorem~\ref{thm:analytic}), exact count without biases (Theorem~\ref{thm:monomial})\\
\addlinespace[1.5pt]
$e^{\gamma z}$
 & ---
 & $b-\frac\gamma2\norm{a}^2$, complete (Theorem~\ref{thm:analytic})\\
\addlinespace[1.5pt]
Other analytic activations
 & no law for GELU and SiLU with one hidden layer \citep{TBL26} and for $\tanh$ \citep{GrT26}
 & no law (Theorems~\ref{thm:analytic} and~\ref{thm:monomial})\\
\midrule
Skip connections, acyclic graphs
 & The laws of a residual block remain laws of the whole ResNet \citep{MGP25}
 & One law per neuron on every graph for powers and exponentials. Completeness or absence of laws for several classes of activations and graphs (Section~\ref{sec:extensions})\\
\addlinespace[1.5pt]
Convolution
 & $\norm{K^{\rm in}_c}^2-\norm{K^{\rm out}_c}^2$ per channel for ReLU, complete for one hidden layer \citep{MGP25}, and summed over the channels at any depth \citep{DHL18}
 & one law per channel for powers and exponentials, complete for $e^{\gamma z}$, no law for softplus, GELU, $\tanh$, at any depth (Theorem~\ref{thm:conv})\\
\addlinespace[1.5pt]
Recurrent
 & only for a linear equilibrium model \citep{DR25}
 & one law per unit for powers and exponentials, complete (without biases for input dimension at least two), no law otherwise (Theorem~\ref{thm:recurrent})\\
\addlinespace[1.5pt]
Attention
 & $QQ^\top-KK^\top$, $VV^\top-OO^\top$ per head, complete for one head \citep{MGP25,TBL26,NM26}
 & laws of composed attention, convolution, and MLP blocks (Proposition~\ref{prop:glue})\\
\bottomrule
\end{tabular}}
\end{table}

\input{sections/first-figure}

Figure~\ref{fig:one} contrasts two three-parameter networks to illustrate both questions. In each network, the training gradients at a generic parameter span a plane, and the parameters that fit a given dataset form a curve $\mathcal M$. For the quadratic network in panel~(a), the gradient planes integrate into a conserved surface $\Lambda=0$ that, with $w_1,w_2,a>0$, meets $\mathcal M$ at a unique point, the limit of every gradient flow that starts on this part of the surface. For the network with $\sigma(z)=z/\sqrt{1+z^2}$ in panel~(b), no nonconstant conservation law exists. Three trajectories of the squared loss for identical data, starting from the same initial predictor, converge to distinct minima whose sharpness ranges from $1.3$ to $12.3$.

The same distinction appears in wide networks. A network with $\sigma(z)=z^2+z$, one hidden layer of width $100$, scalar input and output, and no biases has $200$ weights and computes a polynomial $Ax^2+Bx$. At any parameter, at least $198$ independent directions preserve the output to first order. Yet every conservation law on a connected open set is constant (Proposition~\ref{prop:wide}).

\par\textbf{Contributions.}
For fully connected networks of arbitrary depth and width with biases, exactly two families of non-affine real-analytic activations admit nonconstant laws, the shifted powers $c(z-z_0)^n$ and the exponentials $ce^{\gamma z}$, and in both cases the neuron laws are complete (Theorem~\ref{thm:analytic}). In particular, replacing ReLU by softplus destroys all laws, no matter how closely softplus approximates ReLU. Proposition~\ref{prop:drift} quantifies this. The neuron laws of ReLU drift at a rate of order $1/\beta$ if ReLU is replaced by $\beta^{-1}\log(1+e^{\beta z})$. Without biases only the monomials $cz^n$ remain, and we count all laws for scalar output (Theorem~\ref{thm:monomial}). The same classification holds for one recurrent layer (Theorem~\ref{thm:recurrent}). For convolutional networks of any depth we obtain it for exponentials and for most nonpolynomial activations (Theorem~\ref{thm:conv}). Finally, we describe which laws survive when attention, convolutional, and MLP blocks are composed (Proposition~\ref{prop:glue}), and we measure them in a simple experiment.

\par\textbf{Formal verification.}
We also provide a Lean~4 certificate for all theorems and propositions of the main text at \leanrepo. It depends only on Mathlib \citep{Mathlib20} and the standard axioms of Lean \citep{MU21}. Table~\ref{tab:lean} in Appendix~\ref{sec:appendix-overview} lists the formal counterpart of each result.

\par\textbf{Related work: conservation laws.}\phantomsection\label{sec:related}
\citet{SMG14} identified the balancedness of deep linear networks, and \citet{ACH18} and \citet{DHL18} used it to analyze convergence. Several works derive conservation laws from continuous symmetries of the loss \citep{KSGYT21,GU21,TK21,ZGWYD23}, surveyed by \citet{ZWY25}. A direction that preserves the output to first order need not be the gradient of a law, however. \citet{MGP23} count laws by the rank of the Lie algebra generated by the training gradients and prove completeness for two-layer linear and ReLU networks. Subsequent works treat momentum \citep{MGP24} and ResNets and Transformers \citep{MGP25}. \citet[Theorem~4.1]{TBL26} prove that every law of a network with one hidden layer, without biases, and with GELU or SiLU is constant. They also classify laws of gated layers, of attention with positional encodings, and of mixtures of experts. \citet[Theorem~12]{NM26} show that the number of laws equals the number of independent infinitesimal symmetries precisely if the training gradients span an involutive distribution. Their Proposition~19 proves completeness of the rescaling laws of polynomial networks where the parameters are determined up to finitely many choices and rescalings, by the identifiability results of \citet{UBDC25}. For a fixed degree and wide layers this hypothesis fails, and much of our analysis treats this regime. For $\sigma(z)=z^r$, $d_0=2$, and scalar output, the function is a binary form of degree $r^{h-1}$ with $r^{h-1}+1$ coefficients, while $D-S$ grows with the widths.

\par\textbf{Related work: identifiability and infinitesimal symmetries.}
\citet{Zhang10} studies the equation $\sum_iq_i(\theta)\,\partial_{\theta_i}f_\theta(x)=0$, which describes the directions that preserve the function to first order, for networks with one hidden layer whose pre-activations can be varied independently. Continuous symmetries then occur only for powers, exponentials, and logarithms. The logarithm is not real-analytic on $\R$. In wide networks and in deep networks the pre-activations cannot be varied independently, and such directions can exist although there is no law, as for $\sigma(z)=z^2+z$. This is why the proof needs Lie brackets. \citet[Theorem~1.3]{GrT26} determine all parameters of deep $\tanh$ networks with biases at which no such direction exists. Our Theorem~\ref{thm:kernel} covers generic parameters only, but it applies to all activations for which $1,\sigma,\sigma'$ are linearly independent over the rational functions, with and without biases, and to acyclic graphs. For ReLU networks, \citet{GM26} construct open sets of identifiable parameters, and \citet{GGM26} describe generic fibers for three layers with a bottleneck. Section~\ref{app-sec:open} relates these results to conservation laws.

\section{Conservation Laws and Homogeneity}\label{sec:results}\label{subsec:setting}

Consider a fully connected network with positive layer widths $d=(d_0,\ldots,d_h)$, $h\geq2$, and activation $\sigma$,
\[
  a^0=x,\qquad a^\ell=\sigma(W_\ell a^{\ell-1}+b_\ell)\quad(1\leq\ell<h),\qquad f_\theta(x)=W_ha^{h-1}+b_h .
\]
Write $S=d_1+\cdots+d_{h-1}$ for the number of hidden neurons and $D$ for the number of trainable parameters. In a network without biases, all $b_\ell$ are fixed at zero. Until Section~\ref{sec:extensions}, $\sigma$ is nonconstant and real-analytic on $\R$. For a training set $(x_j,y_j)$ and a loss that is $C^1$ in the output, gradient flow satisfies $\dot\theta=-\grad L(\theta)$ with $L(\theta)=\sum_j\ell(f_\theta(x_j),y_j)$. The derivative of a function $H$ along the flow is a combination of the inner products $\langle\nabla H,\grad f^i_\theta(x_j)\rangle$. It vanishes for all data and losses exactly when each of these products vanishes \citep{MGP23}.

\begin{definition}\label{def:law}
Let $U\subseteq\R^D$ be open. A function $H\in C^1(U)$ is a \emph{conservation law} if, for all $\theta\in U$, all $x\in\R^{d_0}$, and all $1\leq i\leq d_h$,
\begin{equation}\label{eq:law}
  \langle\nabla H(\theta),\grad f_\theta^i(x)\rangle=0.
\end{equation}
\end{definition}

Laws are \emph{independent} at $\theta$ if their gradients at $\theta$ are linearly independent. A collection of laws is \emph{complete} near $\theta$ if every law defined near $\theta$ is locally a $C^1$ function of the collection. A property holds at a \emph{generic} parameter if it holds outside a proper analytic subset of the parameter space, and therefore almost surely for every initialization with a density.

\par\textbf{From homogeneity to property \Hp.}\phantomsection\label{subsec:existence}
Fix a hidden neuron with incoming weights $w$, bias $b$, and outgoing weights $a$. For the signal $v$ from the previous layer it contributes $a\,\sigma(z)$ with $z=\langle w,v\rangle+b$ to the next layer. If $\sigma$ is positively homogeneous of degree $r$, then this contribution is invariant under rescaling,
\[
  (w,\,b,\,a)\mapsto(\lambda w,\,\lambda b,\,\lambda^{-r}a),\qquad
  \lambda^{-r}a\,\sigma(\lambda z)=a\,\sigma(z)\qquad(\lambda>0).
\]
A conservation law only needs such an invariance to first order, and the bias may also be shifted. For real numbers $p,q,r$, consider the perturbation
\begin{equation}\label{eq:perturb}
  w_t=(1+pt)\,w,\qquad b_t=(1+pt)\,b+qt,\qquad a_t=(1-rt)\,a .
\end{equation}
It changes the pre-activation to $z_t=z+t\,(pz+q)$, and therefore
\begin{equation}\label{eq:firstorder}
  \frac{\diff}{\diff t}\Big|_{t=0}a_t\,\sigma(z_t)=a\,\bigl[(pz+q)\,\sigma'(z)-r\,\sigma(z)\bigr].
\end{equation}
The contribution is unchanged to first order for every input precisely when the bracket vanishes. For $(p,q)=(1,0)$ this is Euler's identity for homogeneous functions.

\begin{definition}\label{def:H}
We say that $\sigma$ has \emph{property \Hp} if there are real numbers $(p,q)\neq(0,0)$ and $r\neq0$ with
\begin{equation*}
  (pz+q)\,\sigma'(z)=r\,\sigma(z)\qquad(z\in\R),\eulerH
\end{equation*}
and \emph{property \Hz} if one can take $q=0$.
\end{definition}

\begin{proposition}[Activations]\label{prop:classH}
A nonconstant real-analytic function has property \Hp{} if and only if it equals $c(z-z_0)^n$ with an integer $n\geq1$, or $ce^{\gamma z}$, where $c,\gamma\neq0$. Only the monomials $cz^n$ satisfy \Hz.
\end{proposition}

This follows by solving~\eqref{eq:H} and expanding in a power series at $z_0=-q/p$. The shifted powers are homogeneous about the point $z_0$, and the exponentials are the case $p=0$, where only the bias is shifted.

\begin{proposition}[Neuron laws]\label{thm:H}
If $\sigma$ has property \Hp, then for every hidden neuron the function
\begin{equation}\label{eq:balance}
  \Lambda=\tfrac{p}{2}\bigl(\norm{w}^2+b^2\bigr)+qb-\tfrac{r}{2}\norm{a}^2
\end{equation}
is a conservation law. These $S$ \emph{neuron laws} are independent at a generic parameter. Without biases the same holds under \Hz{} with $b=q=0$.
\end{proposition}

Indeed, $\nabla\Lambda=(pw,\,pb+q,\,-ra)$ is the direction of the perturbation~\eqref{eq:perturb}, which preserves every output to first order by~\eqref{eq:firstorder} and~\eqref{eq:H}. This is condition~\eqref{eq:law}. Appendix~\ref{sec:appendix-H} gives the details. Up to constants, the laws are
\begin{equation}\label{eq:shift}
  \tfrac12\bigl(\norm{w}^2+(b-z_0)^2-n\norm{a}^2\bigr)\ \text{ for }c(z-z_0)^n
  \qquad\text{and}\qquad
  b-\tfrac\gamma2\norm{a}^2\ \text{ for }ce^{\gamma z}.
\end{equation}

\section{Main Results}\label{sec:classification}

\subsection{Fully Connected Networks}\label{sec:mlp}

Nothing else is conserved, even if a law is allowed to couple all weights arbitrarily.

\begin{theorem}[Classification]\label{thm:analytic}\label{thm:complete}
Let $\sigma$ be real-analytic and not affine, and consider a fully connected network with biases, of any depth and any widths.
\begin{runlist}{\textup{(\roman{runitem})}}
\item If $\sigma$ has property \Hp, then the $S$ neuron laws are complete near a generic parameter.
\item Otherwise, every conservation law on a connected open set of parameters is constant.
\end{runlist}
\end{theorem}

So a network with biases has either exactly $S$ independent laws or none. Softplus, SiLU, Swish, Mish, GELU, $\tanh$, and the sigmoid have none. Affine activations have to be excluded, since a linear network also conserves the off-diagonal entries of $W_1W_1^\top+b_1b_1^\top-W_2^\top W_2$, which couple distinct neurons.

Without biases there are fewer activations with laws, but there can be more laws. For one hidden layer of width $m$ with $\sigma(z)=z^r$ and scalar input and output, the network computes $P(\theta)x^r$ with $P=\sum_ka_kw_k^r$. Every training gradient is a multiple of $\nabla P$, so the flow never leaves an integral curve of $\nabla P$. The $2m-1$ functions that label these curves are laws, which is $m-1$ more than the neuron laws. The same excess appears in a deep network behind a layer of width one.

\begin{theorem}[Networks without biases]\label{thm:monomial}
Let $\sigma$ be real-analytic and not affine, and consider a fully connected network without biases. A nonconstant conservation law exists on some connected open set if and only if $\sigma(z)=cz^r$ with an integer $r\geq2$. In this case, the neuron laws are complete near a generic parameter if $d_0,\ldots,d_{h-2}\geq2$. For scalar output, let $\ell_1$ be the first layer of width one, including the input and the output layer. The number of independent laws near a generic parameter is
\begin{equation}\label{eq:excess}
  S+\sum_{\ell=\ell_1+1}^{h}d_\ell\,(d_{\ell-1}-1).
\end{equation}
\end{theorem}

For example, $(2,1,m,1)$ and $(2,m,1,1)$ have the same number of hidden neurons, yet the first architecture has $m-1$ additional laws and the second has none.

\subsection{Recurrent and Convolutional Networks}\label{sec:other}

The computation for one neuron also applies to a unit that is used repeatedly, and completeness can be reduced to Theorem~\ref{thm:analytic}. Consider first the recurrent layer
\begin{equation}\label{eq:rnn}
  h_t=\sigma(Wh_{t-1}+Ux_t+b),\qquad h_0=0,\qquad y_t=Vh_t+c,
\end{equation}
with $m$ hidden units, inputs $x_t\in\R^d$, and a loss that may depend on all outputs $y_1,y_2,\ldots$.

\begin{theorem}[Recurrent layer]\label{thm:recurrent}
Let $\sigma$ be real-analytic and not affine. If $\sigma$ has property \Hp, then the $m$ functions
\begin{equation}\label{eq:rnnlaw}
  \Lambda_k=\tfrac p2\bigl(\norm{W_{k,:}}^2+\norm{U_{k,:}}^2+b_k^2\bigr)+q\,b_k-\tfrac r2\bigl(\norm{W_{:,k}}^2+\norm{V_{:,k}}^2\bigr)
\end{equation}
are independent conservation laws and complete near a generic parameter. Otherwise, every conservation law on a connected open set is constant. Without biases the same holds with \Hz{} in place of \Hp, where we assume $d\geq2$ for completeness.
\end{theorem}

The output $y_1$ is that of a network with one hidden layer, so Theorem~\ref{thm:analytic} determines how a law depends on $(U,b,V,c)$. The output $y_2$ then removes all remaining dependence on $W$ (Appendix~\ref{arch-sec:rnn}).

Next consider a convolutional network with $h-1$ hidden layers of any channel numbers, kernel sizes, strides, and spatial dimension, without padding, followed by a linear layer on all positions or after global average pooling. For a hidden channel $c$, let $K^{\rm in}_c$ be the kernel into $c$, $b_c$ its bias, and $K^{\rm out}_c$ the kernel out of $c$. For the last hidden layer, $K^{\rm out}_c$ consists of the weights of the linear layer that multiply $c$.

\begin{theorem}[Convolutional networks]\label{thm:conv}
Let $\sigma$ be real-analytic and not affine, and consider a convolutional network as above.
\begin{runlist}{\textup{(\alph{runitem})}}
\item If $\sigma$ has property \Hp, then $\frac p2(\norm{K^{\rm in}_c}^2+b_c^2)+q\,b_c-\frac r2\norm{K^{\rm out}_c}^2$ is a conservation law for every hidden channel $c$. These laws are independent at a generic parameter. Without biases the same holds under \Hz.
\item If $1,\sigma,\sigma'$ are linearly independent over the rational functions, or if $\sigma$ is rational and not a polynomial, then every conservation law on a connected open set is constant, with and without biases.
\item If $\sigma(z)=ce^{\gamma z}$ with $c,\gamma\neq0$, then the channel laws are complete near a generic parameter with biases, and without biases every law is constant.
\end{runlist}
\end{theorem}

Part~(b) covers softplus, SiLU, GELU, $\tanh$, and the sigmoid. For the proof we vary the input at a single corner position. The network then acts as a fully connected network, and all other positions enter as additional biases (Appendix~\ref{arch-sec:cnn}). 

Laws of the form~(a) are known for activations that are homogeneous of degree one. \citet[Theorem~2.3]{DHL18} prove at any depth that the difference between the squared norms of consecutive convolutional layers is conserved, \citet{LJ22} study further invariances, and \citet[Theorem~3.6]{MGP25} show for ReLU and one hidden layer that the channel laws are conserved and complete. Part~(a) extends these laws to all activations with property~\Hp. To our knowledge, parts~(b) and~(c) are the first results that determine all laws of convolutional networks with more than one hidden layer or with a smooth nonlinear activation. Completeness for deep networks with polynomial activations is open.

\subsection{Approximate Laws and Finite Data}\label{sec:drift}

If a neuron law is not exact, equation~\eqref{eq:H} still measures how fast it changes. For real numbers $p,q,r$ we call $\Delta(z)=(pz+q)\sigma'(z)-r\sigma(z)$ the \emph{defect} of $\sigma$.

\begin{proposition}[Drift]\label{prop:drift}
Let $\sigma$ be $C^1$, let $\Lambda_v$ be the function~\eqref{eq:balance} of a hidden neuron $v$ for any $p,q,r$, with $q=0$ if there are no biases, and let $u_v(x)$ be the pre-activation of $v$. Along gradient flow,
\begin{equation}\label{eq:drift}
  \frac{\diff}{\diff t}\Lambda_v=-\sum_j\delta_v(x_j)\,\Delta\bigl(u_v(x_j)\bigr),\qquad
  \delta_v(x_j)=\frac{\partial\,\ell(f_\theta(x_j),y_j)}{\partial\,\sigma(u_v(x_j))}.
\end{equation}
For $\sigma(z)=\beta^{-1}\log(1+e^{\beta z})$ and the triple $(p,q,r)=(1,0,1)$ of ReLU, $\lvert\Delta\rvert\leq(\log2)/\beta$ and
\begin{equation}\label{eq:softplus}
  \bigl\lvert\Lambda_v(T)-\Lambda_v(0)\bigr\rvert\leq\frac{\log2}{\beta}\int_0^T\sum_j\lvert\delta_v(x_j)\rvert\,\diff t\qquad(T\geq0).
\end{equation}
\end{proposition}

So a softplus network has no exact law, yet the balances of ReLU are recovered at the rate $1/\beta$ while the backpropagated errors stay integrable. For GELU and SiLU, $\lvert\Delta\rvert$ is at most $0.30$ and $0.44$.

\begin{remark}[Finite data]\label{rem:finite}
Definition~\ref{def:law} tests all inputs, whereas training uses finitely many. For analytic activations, a suitable finite set of inputs already has the same laws, because the absence of further laws amounts to the linear independence of finitely many brackets (Section~\ref{sec:brackets}), which involve finitely many inputs (Appendix~\ref{app-sec:finite}).
\end{remark}

\section{The Proof: One Neuron at a Time}\label{sec:proofideas}

A conservation law may couple all weights of a deep network. The proof of Theorems~\ref{thm:analytic} and~\ref{thm:monomial} reduces the question to a single hidden neuron, where property~\Hp{} is the only alternative to a constant law. Appendix~\ref{sec:appendix-details} carries out the steps in representative cases, and Appendices~\ref{sec:appendix-nolaw}, \ref{sec:appendix-monomial}, and~\ref{sec:appendix-analytic} contain the complete proofs.

\subsection{The Plan}\label{sec:plan}

\begin{figure}[t]
\floatconts
{fig:neuron}
{\caption{Step~2 for one neuron with $\sigma(z)=e^z-1$, one input weight, and a bias, in the plane of its bias $b$ and outgoing weight $a$ at fixed $w$ (left). The gradient of a law can only be a multiple $c\,\zeta$ of the generator $\zeta=\nabla\Lambda$ of $\Lambda=b-\frac12a^2$. Along a level curve of $\Lambda$ (gray) $c$ is constant, but the rate $\langle c\,\zeta,\grad f_\theta(x)\rangle=c\,a$ is proportional to $a$ (right), so $c=0$. For $\sigma(z)=e^z$ the rate vanishes, and $\Lambda$ is a law.}}
{\begin{tikzpicture}[x=38pt,y=38pt,font=\footnotesize]
\definecolor{lawc}{HTML}{006D83}
\definecolor{mv}{HTML}{B74816}
\foreach \c in {-1.1,-0.35,1.15}{\draw[black!30,line width=.6pt] plot[domain=0:1.95,samples=40] ({\c+\x*\x/2},\x);}
\draw[lawc,line width=1.1pt] plot[domain=0:1.95,samples=40] ({0.4+\x*\x/2},\x);
\node[lawc,anchor=south] at (2.3,1.95) {\scriptsize $\Lambda=\text{const}$};
\draw[-{Stealth[length=3.5pt]},black!65,thin] (-1.2,0) -- (3.4,0) node[below left,inner sep=2pt] {$b$};
\draw[-{Stealth[length=3.5pt]},black!65,thin] (-1.2,0) -- (-1.2,2.2) node[left,inner sep=2pt] {$a$};
\draw[mv,line width=1.1pt,-{Stealth[length=5pt]}] plot[domain=0.62:1.5,samples=30] ({0.4+\x*\x/2},\x);
\draw[lawc,-{Stealth[length=4.5pt]},line width=.9pt] (0.58,0.6) -- (1.28,0.18) node[right,inner sep=1.5pt] {$c\,\zeta(\theta)$};
\draw[lawc,-{Stealth[length=4.5pt]},line width=.9pt] (1.58,1.536) -- (2.28,0.461) node[right,inner sep=1.5pt] {$c\,\zeta(\theta')$};
\fill (0.58,0.6) circle (1.8pt) node[left,inner sep=3pt] {$\theta$};
\fill (1.58,1.536) circle (1.8pt) node[above left,inner sep=2pt] {$\theta'$};
\begin{scope}[xshift=185pt]
\draw[-{Stealth[length=3.5pt]},black!65,thin] (0,0) -- (2.4,0) node[below left,inner sep=2pt] {$a$ along the curve};
\draw[-{Stealth[length=3.5pt]},black!65,thin] (0,0) -- (0,2.2) node[right,inner sep=3pt] {rate of change of $H$};
\draw[mv,line width=1.1pt] (0,0) -- (2.1,1.68) node[above,inner sep=2pt] {\scriptsize $e^z-1$};
\draw[lawc,line width=1.1pt] (0,0.02) -- (2.1,0.02) node[above,inner sep=3pt] {\scriptsize $e^z$};
\fill (0.6,0.48) circle (1.8pt) node[above left,inner sep=2pt] {$\theta$};
\fill (1.536,1.229) circle (1.8pt) node[above left,inner sep=2pt] {$\theta'$};
\end{scope}
\end{tikzpicture}}
\end{figure}
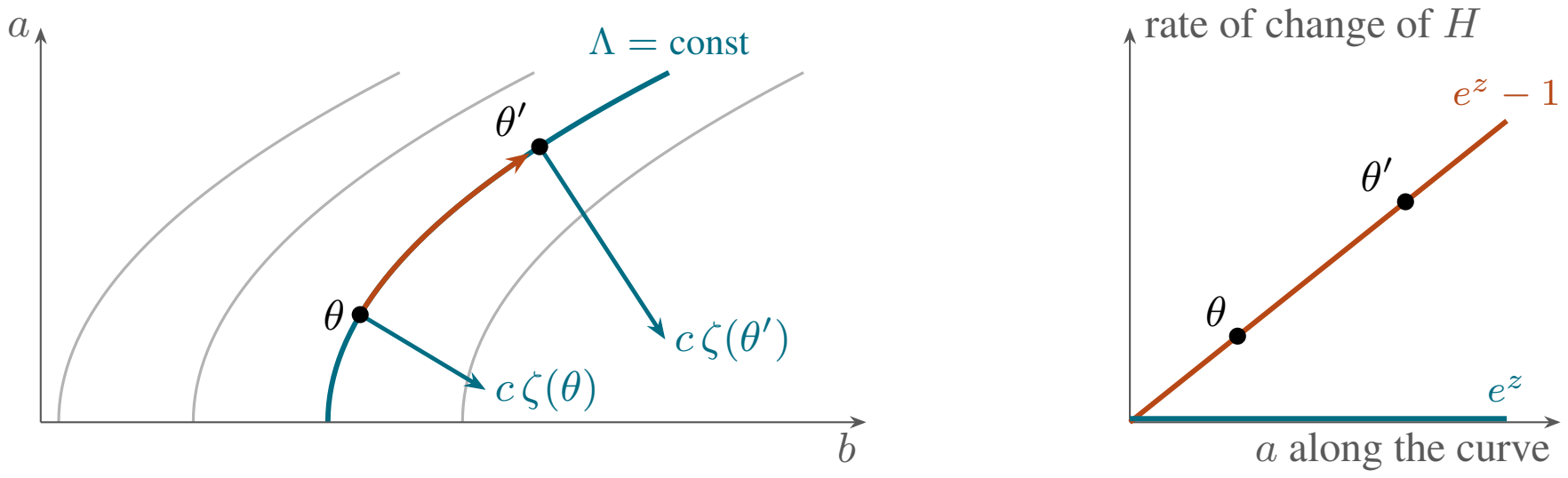

For a hidden neuron $v$ with incoming weights $w_v$, bias $b_v$, outgoing weights $a_v$, and pre-activation $u_v$, fix a triple $(p,q,r)$ and call $\zeta_v=\nabla\Lambda_v=(pw_v,\,pb_v+q,\,-ra_v)$ the \emph{generator} of $v$, whether or not $\sigma$ has property \Hp. By the chain rule,
\begin{equation}\label{eq:defect}
  \langle\zeta_v,\grad f_\theta(x)\rangle=\partial_vf_\theta(x)\,\Delta\bigl(u_v(x)\bigr),\qquad
  \Delta(z)=(pz+q)\,\sigma'(z)-r\,\sigma(z),
\end{equation}
where $\partial_vf_\theta$ is the derivative of the output with respect to the activation of $v$.

\par\textbf{Step 1: separate the neurons.}
We show that the gradient of every conservation law $H$ is a combination of generators,
\begin{equation}\label{eq:stepone}
  \nabla H(\theta)=\sum_vc_v(\theta)\,\zeta_v(\theta),
\end{equation}
for a triple $(p,q,r)$ that depends only on $\sigma$. A law acts on each hidden neuron through a single number $c_v$.

\par\textbf{Step 2: perturb the neurons.}
By~\eqref{eq:law}, \eqref{eq:defect}, and~\eqref{eq:stepone},
\begin{equation}\label{eq:steptwo}
  \sum_vc_v(\theta)\,\partial_vf_\theta(x)\,\Delta\bigl(u_v(x)\bigr)=0\qquad\text{for all }x.
\end{equation}
By~\eqref{eq:stepone}, $H$ is locally a function of the $\Lambda_v$, and so are the $c_v$. We change $\theta$ inside a common level set of the $\Lambda_v$. The numbers $c_v$ stay fixed while the other factors in~\eqref{eq:steptwo} vary, which forces $c_v=0$ for all $v$ unless $\Delta=0$ (Figure~\ref{fig:neuron}). The identity $\Delta=0$ is property~\Hp.

\smallskip
If $\sigma$ has property~\Hp, then Step~1 is the completeness theorem. Otherwise both steps together show that every law is constant. For powers without biases, Step~1 needs $d_0,\ldots,d_{h-2}\geq2$. Only the tool for Step~1 depends on the activation. It is a lemma on dilations for activations that are not rational, a comparison of complex poles for rational ones, and Lie brackets for polynomials (Table~\ref{tab:plan} in Appendix~\ref{sec:appendix-details}).

\subsection{Step 1 by Dilations}\label{sec:stepone}

Consider one hidden layer and scalar output, $f_\theta(x)=\sum_ka_k\,\sigma(u_k(x))+b_2$ with $u_k(x)=\langle w_k,x\rangle+b_k$. Perturb the parameters in a direction $\xi=(\dot w_k,\dot b_k,\dot a_k,\dot b_2)$. A Taylor expansion gives $f_{\theta+t\xi}(x)=f_\theta(x)+t\,\langle\xi,\grad f_\theta(x)\rangle+O(t^2)$ with
\begin{equation}\label{eq:taylor}
  \langle\xi,\grad f_\theta(x)\rangle=\dot b_2+\sum_k\Bigl[\alpha_k\,\sigma(u_k)+\beta_k\,\sigma'(u_k)\Bigr],\qquad
  \alpha_k=\dot a_k,\quad \beta_k(x)=a_k\bigl(\langle\dot w_k,x\rangle+\dot b_k\bigr).
\end{equation}
We say that $\xi$ \emph{preserves the function to first order} if~\eqref{eq:taylor} vanishes for all $x$. By Definition~\ref{def:law}, the gradient $\xi=\nabla H(\theta)$ of every conservation law has this property. The derivative of the loss along $\xi$ is then zero for all data, although $f_{\theta+t\xi}$ may differ from $f_\theta$ at order $t^2$.

Now fix all neurons except the $k$th and multiply $w_k$ and $b_k$ by a number $s$. If~\eqref{eq:taylor} vanishes at the new parameter for some direction $\xi$, then
\begin{equation}\label{eq:dilated}
  \alpha_k\,\sigma(su_k)+\beta_k\,\sigma'(su_k)\in V,\qquad
  V=\operatorname{span}\bigl\{1,\;\sigma(u_j),\;\sigma'(u_j),\;x_i\,\sigma'(u_j)\;:\;j\neq k\bigr\}.
\end{equation}
Here $x_i$ runs over the input coordinates. The space $V$ is finite-dimensional and does not depend on $s$. It cannot absorb the dilated functions $\sigma(su_k)$ and $\sigma'(su_k)$ for more than exceptional values of $s$, unless $\sigma$ satisfies a linear relation with rational coefficients (Lemma~\ref{an-dil}).

If $1,\sigma,\sigma'$ are linearly independent over the rational functions, then $\alpha_k=0$ and $\beta_k=0$, so $\dot a_k=0$ and, for $a_k\neq0$, also $\dot w_k=0$ and $\dot b_k=0$. This holds for every neuron at a generic parameter. So no direction $\xi\neq0$ preserves the function to first order, and every law is constant. The same argument applies layer by layer from the output to the input, since the functions computed by the earlier layers also span a finite-dimensional space. It covers softplus, SiLU, GELU, and $\tanh$ at every depth (Theorem~\ref{thm:kernel}).

For $\sigma(z)=ce^{\gamma z}$ we have $\sigma'=\gamma\sigma$, and the same argument leaves $\alpha_k+\gamma\beta_k=0$. Hence $\dot w_k=0$ and $\dot a_k=-\gamma\,a_k\dot b_k$, which means that $\xi=\sum_k\dot b_k\,\zeta_k$ with the generators $\zeta_k=(0,\,1,\,-\gamma a_k)$. This is~\eqref{eq:stepone} with $c_k=\dot b_k$.

In the remaining nonrational cases, $\sigma=R\,\sigma'+Q$ with rational functions $R\neq0$ and $Q$. The lemma gives $\beta_k=-\alpha_kR(u_k)$. Since $\beta_k$ is affine, a nonconstant law requires $R(z)=pz+q$, and then~\eqref{eq:stepone} holds for the triple $(p,q,1)$. The defect is $\Delta=-Q$, so Step~2 yields $Q=0$ and property~\Hp{} (Proposition~\ref{prop:onelayer}).

\subsection{Step 1 by Lie Brackets}\label{sec:brackets}

For a polynomial $\sigma$, the training gradients span a space whose dimension is bounded independently of the widths. Further constraints on a law come from brackets. If two vector fields $X$ and $Y$ annihilate $H$, then flowing along $X$, $Y$, $-X$, and $-Y$ for time $t$ displaces the parameter by $t^2[X,Y]+O(t^3)$ without changing $H$, so $\langle\nabla H,[X,Y]\rangle=0$ for the \emph{Lie bracket} $[X,Y]=DY\,X-DX\,Y$. Let $K$ be the generic dimension of the span of all training gradients and their iterated brackets. Then there are exactly $D-K$ independent laws near a generic parameter \citep[Theorem~3.3]{MGP23}.

For $\sigma(z)=z^2+z$ with one hidden layer and scalar input, the gradients span the plane of $X=\nabla\sum_ka_kw_k^2$ and $Y=\nabla\sum_ka_kw_k$. Their bracket
\[
  [X,Y]=-\sum_k\bigl(w_k^2+2a_k^2\bigr)\,\partial_{w_k}
\]
is a new direction. Long brackets act on every neuron by the same formula, with a power of its weights that grows with the length of the bracket. A Vandermonde determinant then separates distinct neurons, for every width (Propositions~\ref{prop:wide} and~\ref{prop:onepower}).

For deeper networks we use induction. For powers we add the neurons of a new layer one at a time, with incoming weights $\varepsilon v$ and outgoing weight $\varepsilon^{2-r}\kappa$. As $\varepsilon\to0$ the old network evolves as if the new neuron were absent, so brackets that return it to its position leave a displacement of the new neuron alone. This needs at least two incoming weights per neuron, which is the condition on the widths in Theorem~\ref{thm:monomial}. For other polynomials, the leading part of the network for large inputs reduces Step~1 to powers. With biases, a first layer with small weights changes much faster than the other parameters, and its brackets reduce the depth by one.

\section{Extensions}\label{sec:extensions}

\subsection{Composing Architectures}\label{sec:glue}

Modern networks compose attention, convolutional, and fully connected blocks.

\begin{proposition}[Composition]\label{prop:glue}
Let $f_\theta=F_L\circ\cdots\circ F_1$, where each block $F_\ell$ is a differentiable function of its own parameters $\theta_\ell$ and of its input.
\begin{runlist}{\textup{(\alph{runitem})}}
\item Every conservation law of a block $F_\ell$ is a conservation law of $f$.
\item Suppose that a block ends with a linear map $y=uA$ of its signals $u$ and that the next block uses $y$ only through $yB$. Then every entry of $A^\top A-BB^\top$ is a conservation law.
\item Let $F_L$ be a fully connected network with hidden layers whose activation $\sigma$ is real-analytic and such that $1,\sigma,\sigma'$ are linearly independent over the rational functions. Let the other blocks be analytic, and let their composition be a nonconstant function of $x$ for some value of $\theta_1,\ldots,\theta_{L-1}$. Then every conservation law of $f$ depends locally only on $\theta_1,\ldots,\theta_{L-1}$ and on the first linear layer of $F_L$. It is a law of the network truncated after this layer.
\end{runlist}
\end{proposition}

Part~(a) is known for residual blocks \citep[Theorem~4.6]{MGP25} and for stacked modules \citep[Propositions~15 and~16]{NM26}. In a composition of attention, convolutional, and fully connected layers, each attention head conserves $QQ^\top-KK^\top$ and $VV^\top-OO^\top$, and each hidden channel and neuron conserves its law if its activation has property~\Hp. The interface between two blocks conserves the matrix in~(b), or only its diagonal in the form of neuron laws if an activation with property~\Hp{} stands in between. If the MLP uses GELU, it adds no law beyond its first linear layer. A skip connection around a block keeps the laws in~(a) and destroys the interface laws in general \citep[Theorem~4.7]{MGP25}.

\subsection{Neuron Laws in a Vision Transformer}\label{sec:experiment}

We train a composition of all three types of blocks on MNIST \citep{LeCun98}, a vision transformer \citep{Dosovitskiy21} with a stem of three convolutions \citep{Xiao21}, two blocks of attention and MLP with layer normalization and skip connections, and an MLP head ($27{,}082$ parameters). We integrate the gradient flow of the loss on a minibatch of $64$ images for time $0.1$ and then change the minibatch. By Definition~\ref{def:law} this preserves every conservation law. For ReLU, the neuron laws are constant up to the integration error, more than a factor of $300{,}000$ below the change of $\frac12(\norm w^2+b^2)$ and $\frac12\norm a^2$ (Figure~\ref{fig:mnist}). For GELU and softplus the neuron laws drift at least $500$ times more, and for softplus the drift decreases roughly like $1/\beta$, in line with Proposition~\ref{prop:drift}. The attention laws are conserved for every activation. Under SGD all laws drift. For the MLP neurons, the drift decreases in proportion to the step size only for ReLU. With SGD the network reaches a test accuracy of about $95\%$. Appendix~\ref{app-sec:experiment} contains the details.

\begin{figure}[!ht]
\floatconts
{fig:mnist}
{\caption{Drift of the ReLU laws (root mean square over all MLP neurons) in a vision transformer trained on MNIST with several activations. \textbf{(a)}~Gradient flow, one seed. Dashed: attention laws. \textbf{(b)}~Softplus of sharpness $\beta$ at time $80$, three seeds and their mean. \textbf{(c)}~The same for stochastic gradient descent (SGD).}}
{\includegraphics[trim=0 5pt 0 5pt,clip]{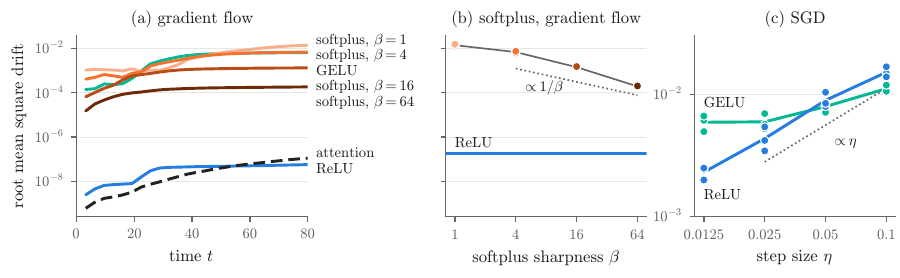}}
\end{figure}

\subsection{Kinks and Acyclic Graphs}\label{sec:kinks}

For continuous activations that are analytic outside finitely many kinks, we require~\eqref{eq:law} at inputs for which no pre-activation is a kink. Proposition~\ref{thm:H} extends, but completeness depends on the parameter region. A ReLU neuron in the second layer with positive incoming weights is linear for all inputs, which leads to further laws (Section~\ref{app-sec:open}). For the powers $c_\pm\lvert z-z_0\rvert^r$ with a kink, which include ReLU, the neuron laws are complete for one hidden layer with biases (Theorem~\ref{app-thm:two-count}). Theorem~\ref{app-thm:kernel}\textup{(c)} treats deep networks with noninteger $r$.

The neuron laws hold on arbitrary directed acyclic graphs. The proof by dilations uses only an order of the neurons, so Theorem~\ref{thm:analytic} holds on every graph for exponentials, softplus, SiLU, GELU, and $\tanh$ (Theorem~\ref{app-thm:kernel}). For monomials, the balances remain complete if arbitrary skip connections are added to a layered network with $d_0,\ldots,d_{h-2}\geq2$ and scalar output (Theorem~\ref{dag-thm:skip}). Subgraphs with a single entry and a single exit carry additional laws (Proposition~\ref{dag-prop:module}).

\section{Discussion and Open Problems}\label{sec:discussion}

\par\textbf{What the classification means for training.}
Exact conservation laws are a property of very few activations. Arguments that rest on balanced layers, such as the convergence proofs and the descriptions of feature learning mentioned in Section~\ref{sec:introduction}, can have an exact counterpart only for shifted powers and exponentials among the non-affine analytic activations. For GELU, SiLU, or $\tanh$ there is no substitute, even if a law may couple all weights. What remains is approximate conservation. Proposition~\ref{prop:drift} expresses the drift of a neuron law through the defect of the activation, and in our experiment the laws of ReLU still change by much less than the weights if ReLU is replaced by GELU or by a sharp softplus. So a balance can be a useful quantity for a network that has no conservation law, but its drift has to be controlled along the trajectory. The absence of laws does not mean that gradient flow forgets its initialization. It means that no function of the parameters retains information about the initialization for all data sets and losses at once.

\par\textbf{Limitations.}
Our results concern gradient flow and the laws that hold for every data set and every loss. A small training set can admit further invariants, because fewer gradients constrain them, and these invariants depend on the data. Completeness holds near generic parameters, and special parameters, such as those with a vanishing neuron, are not covered. Finite step sizes break the laws, as Figure~\ref{fig:mnist}(c) shows for SGD, and momentum changes which laws exist \citep{MGP24}. The classification assumes a real-analytic activation. For activations with kinks we have complete answers only for one hidden layer and in special deep cases.

\par\textbf{Open problems.}
For ReLU networks with three or more layers the count depends on the open set of parameters, and the identifiable regions of \citet{GM26} and \citet{GGM26} are a natural starting point. For monomials on directed acyclic graphs we conjecture that the balances and the laws of single-entry, single-exit subgraphs are complete for scalar output (Conjecture~\ref{dag-conj:count}). For networks with attention, completeness is open even for one head followed by a linear layer.

\section*{AI Usage}
Large language models were used in all stages of this work. We had first counted the conservation laws for activations with property~\Hp{} and conjectured that other analytic activations have none. For $\tanh$ with biases this follows from \citet{GrT26}. GPT-6.3 Astra produced the first proof of the conjecture for all other activations without property~\Hp{} (Theorem~\ref{app-thm:analytic}). Claude Opus~5.6 was used to find a considerably shorter proof of the unified result and to extend the results to recurrent and convolutional networks, together with the drift formula. Claude models also wrote the Lean formalization and the code of the experiment. Finally, Claude was used for the literature search, the faithful attribution of previous results, and editorial work.

\bibliography{references}
\clearpage
\appendix
\section{Organization of the Proofs and Formalization}\label{sec:appendix-overview}

\subsection{Organization of the proofs}\label{app-sec:org}

The proofs of the classification follow the plan of Section~\ref{sec:plan}, which Appendix~\ref{sec:appendix-details} carries out in representative cases. Table~\ref{app-tab:org} lists where each main result is proved and which statements carry the two steps of the plan.

\begin{table}[htp]
\floatconts
{app-tab:org}
{\caption{The appendices, their principal statements, and the methods of proof.}}
{\small
\begin{tabular}{@{}L{0.25\textwidth}L{0.10\textwidth}L{0.27\textwidth}L{0.29\textwidth}@{}}
\toprule
Result & Appendix & Main statements & Method \\
\midrule
Prop.~\ref{prop:classH}, \ref{thm:H} & \ref{sec:appendix-H} &
Prop.~\ref{app-prop:classH}, Thm.~\ref{app-thm:H} &
Differential equation \eqref{eq:H}, rescaling flows \\
\addlinespace[2pt]
Thm.~\ref{thm:analytic}, \ref{thm:monomial}, nonpolynomial $\sigma$ & \ref{sec:appendix-nolaw} &
Thm.~\ref{app-thm:kernel}, Thm.~\ref{app-thm:nonpoly} &
Step~1 by dilations or poles, Step~2 for one neuron \\
\addlinespace[2pt]
Thm.~\ref{thm:monomial}, powers & \ref{sec:appendix-monomial} &
Thm.~\ref{app-thm:monomial}, Thm.~\ref{app-m-thm:ext}\textup{(i)} &
Step~1 by brackets, induction on depth and width \\
\addlinespace[2pt]
Thm.~\ref{thm:analytic}, \ref{thm:monomial}, polynomial $\sigma$ & \ref{sec:appendix-analytic} &
Thm.~\ref{app-bias-thm}, Lem.~\ref{pt-insert} &
Step~1 by brackets, Step~2 for one layer \\
\addlinespace[2pt]
Thm.~\ref{thm:recurrent}, \ref{thm:conv}, Prop.~\ref{prop:drift}, \ref{prop:glue} & \ref{sec:appendix-arch} &
Lem.~\ref{arch-lem:shared} and the proofs of the statements &
Reduction to fully connected networks \\
\addlinespace[2pt]
Section~\ref{sec:extensions}, kinks & \ref{sec:appendix-other}, \ref{sec:appendix-nolaw} &
Thm.~\ref{app-thm:two-count}, Thm.~\ref{app-thm:kernel}\textup{(c)} &
Crossing one kink, dilations \\
\addlinespace[2pt]
Section~\ref{sec:extensions}, graphs & \ref{sec:appendix-dag} &
Prop.~\ref{dag-prop:H}, Prop.~\ref{dag-prop:module}, Thm.~\ref{dag-thm:skip} &
Private modules, leading parts \\

\bottomrule
\end{tabular}}
\end{table}

Appendices~\ref{sec:appendix-setting} and~\ref{sec:appendix-H} contain the common foundation. Appendix~\ref{sec:appendix-setting} introduces the tangent kernel $\NN(\theta)$ and the two criteria for completeness, and Appendix~\ref{sec:appendix-H} classifies property~\Hp{} and constructs the neuron laws. The other appendices are organized by the type of the activation.
\begin{runlistn}{}

\item \emph{Nonpolynomial activations (Appendix~\ref{sec:appendix-nolaw}).} The full classification is stated as Theorem~\ref{app-thm:analytic}. The appendix completes the computation of the kernel that Theorem~\ref{thm:kernel} begins, for noninteger powers and directed acyclic graphs and for rational activations in layered networks. It then extends the argument of Proposition~\ref{prop:onelayer} to arbitrary depth and to networks without biases. Besides Appendices~\ref{sec:appendix-setting} and~\ref{sec:appendix-H} it uses the Frobenius criterion (Theorem~\ref{app-thm:MGP}) and the notation for graphs of Section~\ref{dag-sec:setting}.

\item \emph{Powers (Appendix~\ref{sec:appendix-monomial}).} The laws of $z^r$ without biases are counted, for scalar output and for $d_0,\ldots,d_{h-2}\geq2$. The main result, Proposition~\ref{app-m-prop:main}, covers a slightly larger class of networks, which includes the leading parts of all polynomial networks.

\item \emph{Other polynomials (Appendix~\ref{sec:appendix-analytic}).} With biases, an induction on the depth treats all polynomials at once, including the shifted powers. Without biases, Proposition~\ref{app-m-prop:main} is applied to the leading part.

\item \emph{Extensions (Appendices~\ref{sec:appendix-other} and~\ref{sec:appendix-dag}).} Appendix~\ref{sec:appendix-other} treats two-layer networks whose activation has a kink and collects the open cases. Appendix~\ref{sec:appendix-dag} treats directed acyclic graphs. It explains the additional laws of Theorem~\ref{app-thm:monomial}(B) by private modules and proves completeness for powers with arbitrary skip connections.

\end{runlistn}

\subsection{The Lean formalization}\label{app-sec:lean}

The formalization is written in Lean~4 with Mathlib \citep{MU21,Mathlib20}. It covers the numbered statements of the main text and of the appendices, except for Conjecture~\ref{dag-conj:count} and quoted results of other papers. It contains no \texttt{sorry}, and its theorems depend only on the axioms \texttt{propext}, \texttt{Quot.sound}, and \texttt{Classical.choice}. For the main results, the repository contains separate files that state the theorems without proof, and the tool \texttt{comparator} checks that the proved statements agree with them. A formal proof certifies the formal statement. Whether this statement expresses the theorem of the paper has to be judged by reading it, and Table~\ref{tab:lean} is meant to make this easy.

\begin{table}[htp]
\floatconts
{tab:lean}
{\caption{Results of the paper and their counterparts in Lean. The names in the upper part are in the namespace \texttt{ConservationLaws.MainText}, and those in the lower part are in \texttt{ConservationLaws}. A dagger marks results that are formalized with a proof that differs from the one in the paper.}}
{\footnotesize
\begin{tabular}{@{}L{0.36\textwidth}L{0.59\textwidth}@{}}
\toprule
\textbf{Result} & \textbf{Lean declarations}\\
\midrule
Prop.~\ref{prop:classH} & \texttt{\seqsplit{FC.propertyH\_iff}}, $\texttt{FC.propertyH}_0\texttt{\_iff}$\\
\addlinespace[0.5pt]
Prop.~\ref{thm:H} & \texttt{\seqsplit{FC.neuronLaws\_withBiases}}, \texttt{\seqsplit{FC.neuronLaws\_withoutBiases}}\\
\addlinespace[0.5pt]
Thm.~\ref{thm:analytic}$^\dagger$ & \texttt{\seqsplit{FC.classification}}\\
\addlinespace[0.5pt]
Thm.~\ref{thm:monomial} & \texttt{\seqsplit{FC.networks\_without\_biases}}\\
\addlinespace[0.5pt]
Thm.~\ref{thm:recurrent} & \texttt{\seqsplit{Rnn.recurrent\_withBiases}}, \texttt{\seqsplit{Rnn.recurrent\_withoutBiases}}\\
\addlinespace[0.5pt]
Thm.~\ref{thm:conv} & \texttt{\seqsplit{Cnn.conv\_allPositions}}, \texttt{\seqsplit{Cnn.conv\_avgPool}}\\
\addlinespace[0.5pt]
Prop.~\ref{prop:drift} & \texttt{\seqsplit{DriftLaw.drift}}, \texttt{\seqsplit{DriftLaw.drift\_softplus}}\\
\addlinespace[0.5pt]
Prop.~\ref{prop:glue}(a), (b), (c) & \texttt{\seqsplit{Glue.isLaw\_chain}}, \texttt{\seqsplit{Glue.isLaw\_balance}}, \texttt{\seqsplit{Glue.glue\_tail}}\\
\addlinespace[0.5pt]
\midrule
Remark~\ref{rem:finite}, Prop.~\ref{arch-prop:finite} & \texttt{\seqsplit{Appendix.FiniteInputs.finite\_inputs}}\\
\addlinespace[0.5pt]
Lem.~\ref{an-dil}, Thm.~\ref{thm:kernel} & \texttt{\seqsplit{Appendix.DilGeneral.dilation}}, \texttt{\seqsplit{Appendix.KernelFC.tangent\_kernel}}\\
\addlinespace[0.5pt]
Prop.~\ref{prop:onelayer}, \ref{prop:wide}, \ref{prop:onepower} & \texttt{\seqsplit{OneLayer.onelayer\_noLaw}}, \texttt{\seqsplit{Appendix.WideNet.wide\_noLaw}}, \texttt{\seqsplit{Appendix.OnePowerNet.onePower\_complete}}\\
\addlinespace[0.5pt]
Thm.~\ref{app-thm:kernel}(b), (c), (d) & \texttt{\seqsplit{Appendix.KernelLaws.exp\_laws}}, \texttt{\seqsplit{Appendix.KernelLaws.power\_laws}}, \texttt{\seqsplit{Appendix.KernelLaws.rat\_laws}}\\
\addlinespace[0.5pt]
Thm.~\ref{app-thm:monomial}(A) & \texttt{\seqsplit{Appendix.MonoLawForm.partA\_laws}}\\
\addlinespace[0.5pt]
Thm.~\ref{app-thm:two-count} & \texttt{\seqsplit{TwoCount.two\_count\_multi}}\\
\addlinespace[0.5pt]
Prop.~\ref{dag-prop:module}, Thm.~\ref{dag-thm:skip} & \texttt{\seqsplit{Appendix.ModGenericBalances.module\_laws\_generic\_with\_balances}}, \texttt{\seqsplit{Appendix.SkipGeneric.skip\_generic}}\\
\addlinespace[0.5pt]
Other statements of the appendices & see the table in the repository\\
\bottomrule
\end{tabular}}
\end{table}

\section{Setting, the Kernel of the Tangent Map, and Counting}\label{sec:appendix-setting}

We give the precise definition of a conservation law when the activation function has kinks, and review the two ways of proving completeness used in Section~\ref{sec:proofideas}. Throughout, $d=(d_0,\ldots,d_h)$ denotes the architecture, $D$ the number of parameters, and $S$ the number of hidden neurons.

\subsection{Setting}\label{app-sec:setting}

\subsubsection{Networks}
An architecture is a tuple $d=(d_0,\ldots,d_h)$ of positive integers with $h\geq2$, where $h$ is the number of layers, $d_0$ the dimension of the input, and $d_h$ that of the output. Let $\sigma\colon\R\to\R$ be the activation. For $x\in\R^{d_0}$ put $a^0=x$ and
\begin{equation}\label{app-s-eq:net}
  u^\ell=W_\ell\,a^{\ell-1}+b_\ell\in\R^{d_\ell},\qquad a^\ell=\sigma(u^\ell)\quad(1\leq\ell\leq h-1),\qquad f_\theta(x)=u^h ,
\end{equation}
with $\sigma$ applied to each entry. \emph{With biases} the parameter is $\theta=(W_\ell,b_\ell)_{\ell\leq h}$, and \emph{without biases} all $b_\ell$ are zero and $\theta=(W_\ell)_{\ell\leq h}$. In both cases $D$ denotes the number of parameters and
\[
  S=d_1+\cdots+d_{h-1}
\]
the number of hidden neurons. The neuron $k$ of the hidden layer $\ell$ has incoming weights $W_\ell[k,:\,]$, bias $b_{\ell,k}$, and outgoing weights $W_{\ell+1}[\,:\,,k]$. We write $f^i_\theta$ for the components of $f_\theta$.

We assume throughout that $\sigma$ is continuous and $C^1$ outside a finite set of points, which we call kinks. For a parameter $\theta$ let $\mathcal X_\theta$ be the set of inputs $x$ for which no pre-activation $u^\ell_k(x)$ is a kink. On the open set of pairs $(\theta,x)$ with $x\in\mathcal X_\theta$ the function $f_\theta(x)$ is $C^1$ in $\theta$, and we put
\[
  X^i_x(\theta)=\nabla_\theta f^i_\theta(x)\in\R^D .
\]
Statements ``for all $x$'' about these vectors are meant for $x\in\mathcal X_\theta$. If $\sigma$ is $C^1$, then $\mathcal X_\theta=\R^{d_0}$.

\subsubsection{Conservation laws}

\begin{definition}\label{app-def:law}
Let $U\subseteq\R^D$ be open. A function $H\in C^1(U)$ is a \emph{conservation law} on $U$ if
\[
  \bigl\langle\nabla H(\theta),X^i_x(\theta)\bigr\rangle=0\qquad\text{for all }\theta\in U,\ \text{all }x\in\mathcal X_\theta\text{ and all }i .
\]
\end{definition}

Along a gradient flow on an interval where all training inputs are admissible, write $\dot\theta=-\nabla L(\theta)$ with $L(\theta)=\sum_j\ell(f_\theta(x_j),y_j)$ and compute
\[
  \frac{d}{dt}H(\theta)=-\sum_{j,i}\partial_i\ell\bigl(f_\theta(x_j),y_j\bigr)\,\bigl\langle\nabla H(\theta),X^i_{x_j}(\theta)\bigr\rangle .
\]
So $H$ is a conservation law if and only if it is constant along the gradient flow of every such loss, for all finite data sets and all differentiable $\ell$ on such intervals.

For the converse take a single datum and a coordinate loss, for which the vector field is continuous locally at any admissible pair. For absolutely continuous trajectories the same conclusion holds if admissibility and the flow equation hold almost everywhere in time. This is the definition of \citet{MGP23}. Note that it refers to the Euclidean metric on the parameters.

\subsubsection{The kernel of the tangent map}
For $\theta\in\R^D$ and $v\in\R^D$, let $\mathsf T_\theta(v)$ be the function on $\mathcal X_\theta$ given by
\[
  \mathsf T_\theta(v)(x)=\left.\frac{d}{ds}f_{\theta+sv}(x)\right|_{s=0}=\bigl(\langle v,X^i_x(\theta)\rangle\bigr)_i,
\]
and let
\[
  \NN(\theta)=\ker\mathsf T_\theta=\bigl\{v\in\R^D:\ \langle v,X^i_x(\theta)\rangle=0\text{ for all }x\text{ and }i\bigr\}.
\]
This is the space of infinitesimal parameter changes that do not alter the function computed by the network. It is the orthogonal complement of the span of the vectors $X^i_x(\theta)$.

\begin{lemma}\label{app-s-lem:kernel}
A function $H\in C^1(U)$ is a conservation law on $U$ if and only if $\nabla H(\theta)\in\NN(\theta)$ for all $\theta\in U$. Moreover:
\begin{runlist}{\textup{(\alph{runitem})}}

\item If $\NN(\theta)=0$ for all $\theta$ in a dense subset of $U$, then every conservation law on $U$ is locally constant.

\item The same holds for every flow $\dot\theta=-P(\theta)\nabla L(\theta)$ with continuous, invertible matrices $P(\theta)$.

\item Every $\theta_0$ has a neighborhood on which $\dim\NN(\theta)\leq\dim\NN(\theta_0)$. In particular, the set $\{\theta:\NN(\theta)=0\}$ is open.
\end{runlist}
\end{lemma}

\begin{proof}
The first statement is the definition. Part~(a) follows since $\nabla H$ is continuous. For~(b), $H$ is constant along all such flows if and only if $P(\theta)^\top\nabla H(\theta)\in\NN(\theta)$.

For~(c), let $n=\dim\NN(\theta_0)$. There are $D-n$ pairs $(x_j,i_j)$ with $x_j\in\mathcal X_{\theta_0}$ such that the vectors $X^{i_j}_{x_j}(\theta_0)$ are linearly independent. For $\theta$ near $\theta_0$ we still have $x_j\in\mathcal X_\theta$, and the vectors $X^{i_j}_{x_j}(\theta)$ depend continuously on $\theta$, so they remain linearly independent.
\end{proof}

\begin{lemma}\label{app-s-lem:generic}
Let $\sigma$ be real-analytic on $\R$. If $\dim\NN(\theta_0)\leq n$ for one $\theta_0\in\R^D$, then $\dim\NN(\theta)\leq n$ for all $\theta$ outside a proper analytic subset of $\R^D$. In particular, if $\NN(\theta_0)=0$ for one $\theta_0$, then no network of this architecture has a nonconstant conservation law on any connected open set.
\end{lemma}

\begin{proof}
In the proof of Lemma~\ref{app-s-lem:kernel}(c), a minor of size $D-n$ of the matrix with the columns $X^{i_j}_{x_j}(\theta)$ is an analytic function of $\theta\in\R^D$ that does not vanish at $\theta_0$. Its zero set is a proper analytic subset, with dense complement. The last statement follows from Lemma~\ref{app-s-lem:kernel}(a).
\end{proof}

We say that a property holds for \emph{generic} $\theta$ if it holds outside a proper analytic subset of $\R^D$ (for monomial activations, where every expression is polynomial, outside a proper algebraic subset).

\begin{lemma}\label{app-s-lem:sub}
\begin{runlist}{\textup{(\alph{runitem})}}

\item If $\NN(\theta)=0$ for the network with biases at a parameter $\theta=(W,b)$ with $b=0$, then $\NN(W)=0$ for the network without biases.

\item Let $\Phi\colon\R^{D'}\to\R^D$ be $C^1$ with injective differential and let $f'_{\theta'}=f_{\Phi(\theta')}$ be a second family, with kernel $\NN'$. If $\NN(\Phi(\theta'))=0$, then $\NN'(\theta')=0$.
\end{runlist}
\end{lemma}

\begin{proof}
In~(b), the map $\mathsf T'_{\theta'}=\mathsf T_{\Phi(\theta')}\circ D\Phi(\theta')$ is a composition of injective maps. Part~(a) is the special case $\Phi(W)=(W,0)$.
\end{proof}

\subsubsection{Counting laws}
There are two ways to count conservation laws, and we use both.

The general one is due to \citet{MGP23}. Assume that $\sigma$ is smooth, and let $\fL$ be the Lie algebra of vector fields on $\R^D$ generated by the fields $\theta\mapsto X^i_x(\theta)$. A conservation law is annihilated by these fields, hence by all elements of $\fL$.

For $C^1$ laws this follows by composing the local flows for times $t,t,-t,-t$. The displacement is $t^2[X,Y]+o(t^2)$ up to sign and the value of the law is unchanged, so its differential annihilates the bracket, and one can repeat the argument with this new field.

By the theorem of Frobenius \citep[Chapter~19]{Lee13} (with singular extensions due to \citet{Nagano66,Sussmann73}), near a parameter at which $K(\theta)=\dim\{Z(\theta):Z\in\fL\}$ is locally constant there are exactly $D-K(\theta)$ independent conservation laws (Theorem~\ref{app-thm:MGP} below). Since $\fL$ contains the fields $X^i_x$, we have $K(\theta)\geq D-\dim\NN(\theta)$, and in general the inequality is strict: $\NN(\theta)\neq0$ is necessary for a law, and not sufficient, because the kernel may contain no gradient field. This is the situation of wide polynomial networks, and it is the reason why Appendices~\ref{sec:appendix-monomial} and~\ref{sec:appendix-analytic} work with Lie brackets.

The second way applies when the kernel is as small as the known laws allow. It needs no Lie brackets and no smoothness.

\begin{theorem}[Completeness from the kernel]\label{app-thm:M}
Let $U\subseteq\R^D$ be open and let $H_1,\ldots,H_m\in C^1(U)$ be conservation laws with linearly independent gradients everywhere on $U$. If
\[
  \NN(\theta)=\spn\bigl\{\nabla H_1(\theta),\ldots,\nabla H_m(\theta)\bigr\}
\]
on a dense subset of $U$, then every conservation law $H$ on $U$ is locally a function of $H_1,\ldots,H_m$: every point of $U$ has a neighborhood $V$ with $H=\Psi(H_1,\ldots,H_m)$ on $V$ for a $C^1$ function $\Psi$. Thus there are exactly $m$ independent conservation laws on $U$.
\end{theorem}

\begin{proof}
Let $H$ be a conservation law on $U$. By Lemma~\ref{app-s-lem:kernel}, $\nabla H(\theta)$ lies in the span of the $\nabla H_i(\theta)$ for all $\theta$ in a dense subset of $U$. Since the $\nabla H_i$ are continuous and linearly independent, this is a closed condition, so it holds on all of $U$.

Let $\theta_0\in U$. By the inverse function theorem \citep[Chapter~4]{Lee13} we can complete $H_1,\ldots,H_m$ to $C^1$ coordinates $(H_1,\ldots,H_m,y_1,\ldots,y_{D-m})$ on a neighborhood $V$ of $\theta_0$ that is a product of intervals in these coordinates. There $dH\in\spn\{dH_1,\ldots,dH_m\}$ means that $\partial H/\partial y_j=0$ for all $j$, so $H$ does not depend on the $y_j$.
\end{proof}

At the spanning points of Theorem~\ref{app-thm:M} the vectors $X^i_x(\theta)$ span a space of dimension $D-m$. For smooth activations this gives $K(\theta)=D-m$ without having to compute any brackets. We call a network \emph{identifiable up to symmetry} at $\theta$ when this happens with the laws that come from symmetries (Section~\ref{app-sec:H}).

\section{Property (H): Classification and Laws}\label{sec:appendix-H}

In Section~\ref{subsec:existence} we solved \eqref{eq:H} by expanding the activation function about the zero of $pz+q$. Here we allow a finite number of kinks, including at this very point. This gives the two-sided powers, which include ReLU and leaky ReLU. We also explain to what extent the form of \eqref{eq:H} is forced if we require a symmetry acting on a single neuron to be generated by a gradient field.

\subsection{Classification and independence}\label{app-sec:H}

\subsubsection{The activation equation}
We first extend Definition~\ref{def:H} to piecewise smooth activations.

\begin{definition}\label{app-def:H}
Let $\sigma\colon\R\to\R$ be continuous, $C^1$ outside a finite set of kinks, and not identically zero. We say that $\sigma$ has \emph{property \Hp} if there are real numbers $p,q,r$ with $(p,q)\neq(0,0)$ and $r\neq0$ such that
\begin{equation}\label{app-eq:H}
  (p\,z+q)\,\sigma'(z)=r\,\sigma(z)\qquad\text{for all }z\text{ that are not kinks.}
\end{equation}
It has \emph{property \Hz} if this holds with $q=0$.
\end{definition}

The triple $(p,q,r)$ is only defined up to a common factor. Property~\Hz{} is Euler's equation $z\,\sigma'=(r/p)\,\sigma$, that is, positive homogeneity of degree $r/p$. Property~\Hp{} is relevant for networks with biases and \Hz{} for networks without biases.

\begin{proposition}[The activations with \Hp]\label{app-prop:classH}
A function $\sigma$ as in Definition~\ref{app-def:H} has property \Hp{} if and only if it belongs to one of the following two classes.
\begin{runlist}{\textup{(\Alph{runitem})}}

\item[\textup{(P)}] \emph{Powers about a point.} There are $z_0\in\R$, $r>0$, and $(c_+,c_-)\neq(0,0)$ with
\[
  \sigma(z)=c_+\,(z-z_0)^r\quad\text{for }z\geq z_0,\qquad\sigma(z)=c_-\,(z_0-z)^r\quad\text{for }z\leq z_0 .
\]
Then \eqref{app-eq:H} holds with $(p,q,r)=(1,-z_0,r)$.

\item[\textup{(E)}] \emph{Exponentials.} There are $c\neq0$ and $\gamma\neq0$ with $\sigma(z)=c\,e^{\gamma z}$. Then \eqref{app-eq:H} holds with $(p,q,r)=(0,1,\gamma)$.
\end{runlist}
It has property \Hz{} if and only if it is in the class~\textup{(P)} with $z_0=0$. A real-analytic function has property~\Hp{} if and only if it is $c\,(z-z_0)^n$ with an integer $n\geq1$, or $c\,e^{\gamma z}$.
\end{proposition}

\begin{proof}
The functions in~(P) and~(E) satisfy \eqref{app-eq:H}. Conversely, let \eqref{app-eq:H} hold. On an interval containing no kink and no zero of $pz+q$, the equation $\sigma'=r\sigma/(pz+q)$ is linear of first order. Its solutions are $c\,\lvert pz+q\rvert^{r/p}$ if $p\neq0$, and $c\,e^{(r/q)z}$ if $p=0$.

At a kink $z_1$ with $pz_1+q\neq0$, the continuity of $\sigma$ forces the constants on the two sides to agree. So for $p=0$ we are in case~(E) with $\gamma=r/q$.

For $p\neq0$ put $z_0=-q/p$. Then $\sigma=c_\pm\lvert z-z_0\rvert^{r/p}$ on the two sides of $z_0$. If $r/p<0$, continuity at $z_0$ forces $c_+=c_-=0$, which is excluded.

Thus $r/p>0$, and after dividing $(p,q,r)$ by $p$ we are in case~(P). The function $c_\pm\lvert z-z_0\rvert^r$ is real-analytic at $z_0$ if and only if $r$ is an integer $n$ and $c_-=(-1)^nc_+$.
\end{proof}

\begin{example}\label{app-ex:H}
The class~(P) with $z_0=0$ contains ReLU ($r=1$, $c_+=1$, $c_-=0$), leaky ReLU ($r=1$, $c_-=-\alpha c_+$ with $\alpha\neq1$), the absolute value, the monomials $z^n$ and the rectified powers $\max(0,z)^n$ with $n\geq1$, and the non-integer powers $\lvert z\rvert^r$ and $\operatorname{sign}(z)\lvert z\rvert^r$ with $r>0$. With $z_0\neq0$ it contains the shifted versions of all of these, in particular the affine functions $c\,(z-z_0)$.

We will always write a function of the class~(P) as $c_\pm\lvert z-z_0\rvert^r$ and call $r$ its \emph{degree}. Such a function is a polynomial on $\R$ if and only if $r$ is an integer and $c_-=(-1)^rc_+$. Otherwise we call it \emph{non-polynomial}. Thus ReLU, leaky ReLU, and $\lvert z\rvert$ are non-polynomial functions of class~(P) of degree one.
\end{example}

\subsubsection{Independence of the neuron laws}
Let $\sigma$ have property~\Hp{} with $(p,q,r)$ for a network with biases, or let $\sigma$ have property~\Hz{} with $q=0$ for a network without biases. For a hidden neuron $(\ell,k)$, that is, $1\leq\ell\leq h-1$ and $1\leq k\leq d_\ell$, let $\zeta_{\ell,k}(\theta)\in\R^D$ be the vector with the entries
\begin{equation}\label{app-eq:zeta}
  p\,W_\ell[k,:\,]\ \text{ in }W_\ell[k,:\,],\quad p\,b_{\ell,k}+q\ \text{ in }b_{\ell,k},\quad
  -r\,W_{\ell+1}[\,:\,,k]\ \text{ in }W_{\ell+1}[\,:\,,k],
\end{equation}
and zero elsewhere (without biases there is no entry for $b_{\ell,k}$), and let
\begin{equation}\label{app-eq:Lambda-general}
  \Lambda_{\ell,k}(\theta)=\frac p2\Bigl(\lVert W_\ell[k,:\,]\rVert^2+b_{\ell,k}^2\Bigr)+q\,b_{\ell,k}-\frac r2\,\lVert W_{\ell+1}[\,:\,,k]\rVert^2 .
\end{equation}

\begin{theorem}[Property \Hp{} gives one law per hidden neuron]\label{app-thm:H}
Let $\sigma$ have property~\Hp{} and consider networks with biases, or let $\sigma$ have property~\Hz{} and consider networks without biases. Let $d$ be any architecture. Then for every hidden neuron $(\ell,k)$:
\begin{runlist}{\textup{(\roman{runitem})}}

\item \emph{Symmetry.} The flow $\phi^\tau$ of the vector field $\zeta_{\ell,k}$ is defined for all times, and $f_{\phi^\tau(\theta)}=f_\theta$ for all $\theta$ and $\tau$. In particular $\zeta_{\ell,k}(\theta)\in\NN(\theta)$.

\item \emph{Law.} $\nabla\Lambda_{\ell,k}=\zeta_{\ell,k}$, and $\Lambda_{\ell,k}$ is a conservation law on $\R^D$.

\item \emph{Independence.} At every $\theta$ such that $\bigl(p\,W_\ell[k,:\,],\,p\,b_{\ell,k}+q\bigr)\neq0$ for all hidden neurons, the $S$ vectors $\zeta_{\ell,k}(\theta)$ are linearly independent.
\end{runlist}
Consequently $\dim\NN(\theta)\geq S$ at these parameters, and there are at least $S$ independent conservation laws.
\end{theorem}

In the normal forms of Proposition~\ref{app-prop:classH} the laws are, up to additive constants,
\begin{equation}\label{app-eq:lawlist}
\begin{aligned}
  &\text{\textup{(P)}, with biases:}&\Lambda_{\ell,k}&=\tfrac12\Bigl(\lVert W_\ell[k,:\,]\rVert^2+(b_{\ell,k}-z_0)^2\Bigr)-\tfrac r2\,\lVert W_{\ell+1}[\,:\,,k]\rVert^2,\\
  &\text{\textup{(P)}, $z_0=0$, without biases:}&\Lambda_{\ell,k}&=\tfrac12\,\lVert W_\ell[k,:\,]\rVert^2-\tfrac r2\,\lVert W_{\ell+1}[\,:\,,k]\rVert^2,\\
  &\text{\textup{(E)}, with biases:}&\Lambda_{\ell,k}&=b_{\ell,k}-\tfrac\gamma2\,\lVert W_{\ell+1}[\,:\,,k]\rVert^2 .
\end{aligned}
\end{equation}
The second line is $-1/2$ times the \emph{balance} $\delta_{\ell,k}=r\,\lVert W_{\ell+1}[\,:\,,k]\rVert^2-\lVert W_\ell[k,:\,]\rVert^2$ of the neuron, which is the well-known law of homogeneous activations \citep{DHL18,ZGWYD23}.

\begin{proof}
For~(i), the field $\zeta_{\ell,k}$ is affine, and its flow multiplies $W_{\ell+1}[\,:\,,k]$ by $e^{-r\tau}$ and replaces $(W_\ell[k,:\,],b_{\ell,k})$ by $(e^{p\tau}W_\ell[k,:\,],\,b_\tau)$, where $\dot b_\tau=p\,b_\tau+q$. Fix an input $x$ and let $u=u^\ell_k(x)$. The layers below $\ell$ and the other neurons of layer $\ell$ are not affected, and the pre-activation of our neuron becomes $u_\tau=e^{p\tau}(u-b_{\ell,k})+b_\tau$, solving $\dot u_\tau=p\,u_\tau+q$ with $u_0=u$.

We claim that $e^{-r\tau}\sigma(u_\tau)=\sigma(u)$ for all $\tau$. If $p\,u+q=0$, then $u_\tau=u$ for all $\tau$, and the claim says that $\sigma(u)=0$. If $u$ is not a kink, this follows from \eqref{app-eq:H} at $z=u$ because $r\neq0$. If $u$ is a kink, then $p\neq0$ and $u=-q/p$ is the point $z_0$ of Proposition~\ref{app-prop:classH}, at which a function of the class~(P) vanishes.

If $p\,u+q\neq0$, then $u_\tau$ is strictly monotone in $\tau$, so it meets the kinks at isolated times. Away from these times, by \eqref{app-eq:H},
\[
  \frac{d}{d\tau}\Bigl(e^{-r\tau}\sigma(u_\tau)\Bigr)=e^{-r\tau}\Bigl(-r\,\sigma(u_\tau)+\sigma'(u_\tau)\,(p\,u_\tau+q)\Bigr)=0 .
\]
Since $\tau\mapsto e^{-r\tau}\sigma(u_\tau)$ is continuous, it is constant, which proves the claim. Thus the contribution $W_{\ell+1}[\,:\,,k]\,\sigma(u^\ell_k)$ of the neuron to $u^{\ell+1}$ does not change, and neither does $f_\theta(x)$. Differentiating $f^i_{\phi^\tau(\theta)}(x)=f^i_\theta(x)$ at $\tau=0$ for $x\in\mathcal X_\theta$ gives $\langle\zeta_{\ell,k}(\theta),X^i_x(\theta)\rangle=0$.

For~(ii), the first claim is read off from \eqref{app-eq:zeta} and \eqref{app-eq:Lambda-general}, and the second follows from~(i) and Lemma~\ref{app-s-lem:kernel}.

For~(iii), suppose that $\sum_{\ell,k}c_{\ell,k}\,\zeta_{\ell,k}(\theta)=0$. Among the vectors $\zeta_{\ell,k}(\theta)$, only those with $\ell=1$ have nonzero entries in $(W_1,b_1)$, namely $(p\,W_1[k,:\,],p\,b_{1,k}+q)$ in row $k$. Thus $c_{1,k}=0$ for all $k$. Among the remaining vectors, only those with $\ell=2$ have nonzero entries in $(W_2,b_2)$, and continuing layer by layer gives all $c_{\ell,k}=0$.
\end{proof}

\subsubsection{Gradient generators of affine symmetries}
Property~\Hp{} also characterizes the affine reparametrizations of a single neuron whose infinitesimal generators are gradients. Indeed, an affine change $u\mapsto\alpha u+\beta$ of the pre-activation can be realized by changing the incoming weights and bias. If the resulting activation is $(\sigma(u)+s)/\lambda$, the transformation can be compensated by rescaling the outgoing weights and translating the biases in the next layer. The corresponding functional equation is
\begin{equation}\label{app-eq:affsym}
  \lambda\,\sigma(\alpha z+\beta)=\sigma(z)+s\qquad\text{for all }z\in\R .
\end{equation}

\begin{proposition}\label{app-prop:whyH}
Let $\sigma$ be $C^1$ and not constant, and let $\tau\mapsto(\alpha,\beta,\lambda,s)(\tau)$ be a $C^1$ curve through $(1,0,1,0)$ at $\tau=0$ along which \eqref{app-eq:affsym} holds, with derivative $(p,q,-r,s_0)$ at $\tau=0$, where $(p,q)\neq(0,0)$. Then
\begin{equation}\label{app-eq:affsym-inf}
  (p\,z+q)\,\sigma'(z)=r\,\sigma(z)+s_0 ,
\end{equation}
and for every hidden neuron $(\ell,k)$ the vector with the entries \eqref{app-eq:zeta} and with the entry $-s_0\,W_{\ell+1}[\,:\,,k]$ in $b_{\ell+1}$ lies in $\NN(\theta)$, for every $\theta$. This vector field is a gradient field if and only if $s_0=0$. In this case $r\neq0$, so $\sigma$ has property~\Hp, and the vector field is $\zeta_{\ell,k}=\nabla\Lambda_{\ell,k}$.
\end{proposition}

\begin{proof}
Differentiating \eqref{app-eq:affsym} at $\tau=0$ gives $-r\,\sigma(z)+(pz+q)\,\sigma'(z)=s_0$. The vector in question is the derivative at $\tau=0$ of the curve of parameters replacing $(W_\ell[k,:\,],b_{\ell,k})$ by $(\alpha W_\ell[k,:\,],\alpha b_{\ell,k}+\beta)$, $W_{\ell+1}[\,:\,,k]$ by $\lambda W_{\ell+1}[\,:\,,k]$, and $b_{\ell+1}$ by $b_{\ell+1}-s\,W_{\ell+1}[\,:\,,k]$. By \eqref{app-eq:affsym}, the network function is constant along this curve.

A vector field is a gradient field only if its Jacobian is symmetric. Here the derivative of the $b_{\ell+1,j}$-component with respect to $W_{\ell+1}[j,k]$ is $-s_0$, while the derivative of the $W_{\ell+1}[j,k]$-component with respect to $b_{\ell+1,j}$ is zero. Thus $s_0=0$ is necessary, and then the field is $\zeta_{\ell,k}$. If $s_0=0$ and $r=0$, then $(pz+q)\,\sigma'=0$, so $\sigma'$ vanishes except possibly at one point and $\sigma$ is constant.
\end{proof}

\begin{remark}[Symmetric activations without laws]\label{app-rem:const}
The nonconstant solutions of \eqref{app-eq:affsym-inf} with $s_0\neq0$ that are $C^1$ on $\R$ are the functions $\sigma_0-s_0/r$, where $\sigma_0$ has property~\Hp, and for $r=0$ the affine functions with slope $s_0/q$, which require $p=0$. Thus the activations with a neuron symmetry that do not have~\Hp{} are those of the form $\sigma_0+c_0$ with $c_0\neq0$, for instance $z^2+1$ and $e^z+1$ (an affine function has~\Hp{} itself). For them the kernel $\NN(\theta)$ is as large as for $\sigma_0$ in networks with biases, yet the symmetry generator is not a gradient and Theorem~\ref{app-thm:H} gives no law. If $\sigma_0$ is analytic and not affine, there is no nonconstant law by Theorem~\ref{app-thm:analytic}. Thus conservation laws are tied to the Euclidean metric of the parameters, and a reparametrization preserving the family of functions need not preserve them.
\end{remark}

\begin{remark}[Affine activations without biases]\label{app-rem:affine}
The function $\sigma(z)=z+c$ with $c\neq0$ has property~\Hp{} with $z_0=-c$ and not~\Hz. So Theorem~\ref{app-thm:H} applies to networks with biases only. Nevertheless, the network without biases has conservation laws. For the architecture $(d_0,m,1)$ with $m\geq2$, where $f_\theta(x)=\sum_ka_k(\langle w_k,x\rangle+c)$, the function
\[
  H_{u,v}(\theta)=\langle u,a\rangle\langle v,a\rangle-\langle W^\top u,W^\top v\rangle ,
\]
where $W$ is the matrix with rows $w_k$, is a conservation law for all $u,v\in\R^m$ with $\sum_ku_k=\sum_kv_k=0$. Indeed, its gradient is $\dot a=\langle v,a\rangle u+\langle u,a\rangle v$, $\dot W=-u\,(W^\top v)^\top-v\,(W^\top u)^\top$, and
\[
  \mathsf T_\theta(\dot a,\dot W)(x)=\langle\dot a,Wx+c\mathbf 1\rangle+\langle a,\dot Wx\rangle=c\,\langle\dot a,\mathbf 1\rangle=0.
\]
These laws come from the symmetries of the linear network $x\mapsto\langle a,Wx\rangle$ that preserve $\sum_ka_k$, and not from a symmetry of single neurons. By Theorem~\ref{app-thm:analytic}, affine functions are the only real-analytic activations besides the monomials that admit nonconstant conservation laws in networks without biases.
\end{remark}

\section{The Proof in Detail for Representative Cases}\label{sec:appendix-details}

This appendix carries out the plan of Section~\ref{sec:plan}. Table~\ref{tab:plan} lists the tools for each class of activations. Section~\ref{sec:separate} proves Step~1 for nonrational activations at arbitrary depth, which settles softplus, SiLU, GELU, $\tanh$, and the exponentials. Sections~\ref{sec:move}--\ref{sec:adding} give complete proofs of the remaining steps for one hidden layer in representative cases, and explain what changes with depth. The general arguments are in Appendices~\ref{sec:appendix-nolaw}, \ref{sec:appendix-monomial}, and~\ref{sec:appendix-analytic}.

For scalar output, write
\[
  \WW(\theta)=\spanof\{\grad f_\theta(x):x\in\R^{d_0}\},\qquad \NN(\theta)=\WW(\theta)^\perp,
\]
and include all output coordinate gradients when $d_h>1$. A vector lies in the \emph{tangent kernel} $\NN(\theta)$ precisely when perturbing $\theta$ along it preserves every prediction to first order. We call such a direction an \emph{infinitesimal symmetry}. By~\eqref{eq:law}, the gradient of every conservation law is an infinitesimal symmetry at every parameter.

\begin{table}[htbp]
\floatconts
{tab:plan}
{\caption{The two steps of the proof for non-affine activations and networks with biases. Here $\R(z)$ is the field of rational functions, and \emph{independent} means linearly independent over $\R(z)$. Without biases, exponentials and the powers with $z_0\neq0$ have no law, and the neuron laws of $z^n$ are complete if $d_0,\ldots,d_{h-2}\geq2$.}}
{\small
\begin{tabular}{@{}L{0.33\linewidth}L{0.16\linewidth}L{0.18\linewidth}L{0.24\linewidth}@{}}
\toprule
Activation & Tool for Step 1 & Step 2 & Conclusion\\
\midrule
$1,\sigma,\sigma'$ independent, such as softplus, SiLU, GELU, $\tanh$, $\sin$
 & dilations & not needed & $\NN(\theta)=0$, no law\\
\addlinespace[2pt]
$ce^{\gamma z}$
 & dilations & $\Delta=0$ & neuron laws complete\\
\addlinespace[2pt]
all other $\sigma$ that are not rational, such as $z/\sqrt{1+z^2}$, $z^2+e^z$
 & dilations & perturb one neuron if $R$ in~\eqref{na-eq:R} is affine & no law\\
\addlinespace[2pt]
rational, not polynomial
 & complex poles & not needed & $\NN(\theta)=0$, no law\\
\addlinespace[2pt]
$c(z-z_0)^n$, $n\geq2$
 & Lie brackets & $\Delta=0$ & neuron laws complete\\
\addlinespace[2pt]
all other polynomials
 & Lie brackets & perturb one layer & no law\\
\bottomrule
\end{tabular}}
\end{table}

For the activations in the first two rows, Step~1 applies to every infinitesimal symmetry and no property of gradients is needed. Theorem~\ref{app-thm:M} then gives the conservation laws. If the gradients of some laws span $\NN(\theta)$ on a dense set, then these laws are complete, and if $\NN(\theta)=0$ on a dense set, then every law is locally constant.

\subsection{Step 1: Separating the Neurons}\label{sec:separate}

Suppose that a perturbation of the parameters preserves the network function to first order, and consider one hidden neuron with the pre-activation $u$. In a network with one hidden layer, the perturbation changes its contribution to the output by
\[
  \alpha\,\sigma(u)+\beta\,\sigma'(u),
\]
where $\alpha$ is a number and $\beta$ is an affine function of the input. The other neurons have to cancel this change for every input. If we multiply the incoming weights of the neuron by $s$, then $u$ becomes $su$, while the finite-dimensional space that contains all other contributions stays the same. A fixed finite-dimensional space cannot absorb these dilated functions for more than exceptional values of $s$, unless $\sigma$ satisfies a linear relation with rational coefficients.

\begin{lemma}[Dilation]\label{an-dil}
Let $J$ be an open interval containing zero, and let $f_1,\ldots,f_n$ be real-analytic functions on $J$ that are linearly independent over $\R(z)$. Let $B\subseteq\R^N$ be open and connected, let $g$ be a nonconstant analytic function on $B$, and let $V$ be a finite-dimensional space of analytic functions on $B$. Let $I$ be an open interval containing zero with $s\,g(x)\in J$ for all $s\in I$ and $x\in B$. Then, for all $s\in I$ outside a discrete subset of $I$, a relation
\[
  \sum_{i=1}^nv_i\,f_i(sg)=0\quad\text{on }B\qquad\text{with }v_1,\ldots,v_n\in V
\]
implies $v_1=\cdots=v_n=0$.
\end{lemma}

\begin{proof}
Let $e_1,\ldots,e_m$ be a basis of $V$. Choose $mn$ points of $B$ and consider the determinant formed by the values of the $mn$ functions $e_kf_i(sg)$ at these points. It is analytic in $s\in I$. If one of these determinants does not vanish identically, the conclusion holds for every $s$ outside its zeros.

Suppose that all of them vanish identically. Then the functions $e_kf_i(sg)$ of $x$ are linearly dependent over the field of meromorphic germs at $s=0$. After multiplication by a power of $s$, there are convergent power series $c_{ki}(s)$, not all zero, with
\[
  \sum_{k,i}c_{ki}(s)\,e_k\,f_i(sg)=0.
\]
In the field of fractions of the analytic functions on $B$, choose functions $h_1,\ldots,h_l$ that are linearly independent over $\R(g)$ and polynomials $\rho_{kj}$ with $e_k=\sum_j\rho_{kj}(g)h_j$. The nonconstant function $g$ is transcendental over $\R$. Comparing the coefficients of each power of $s$ and of each $h_j$ therefore gives
\[
  \sum_iP_{ij}(s,X)\,f_i(sX)=0,\qquad P_{ij}(s,X)=\sum_kc_{ki}(s)\,\rho_{kj}(X),
\]
as an identity of power series in $s$ with coefficients in $\R[X]$, where $f_i$ stands for its Taylor series at zero. Some $P_{ij}$ is nonzero because $e_1,\ldots,e_m$ are linearly independent over $\R$. Fix such a $j$ and substitute $X=z/s$. Since the degrees of the $P_{ij}$ in $X$ are bounded, $P_{ij}(s,z/s)=\sum_\nu p_{i\nu}(z)\,s^\nu$ with polynomials $p_{i\nu}$, and only finitely many negative $\nu$ occur. The coefficient of $s^\nu$ gives $\sum_ip_{i\nu}(z)f_i(z)=0$ for every $\nu$. Not all $p_{i\nu}$ vanish, which contradicts the independence of $f_1,\ldots,f_n$ over $\R(z)$.
\end{proof}

Now let $\sigma$ be real-analytic on $\R$ and not rational. If $1,\sigma,\sigma'$ are linearly dependent over $\R(z)$, then either $\sigma'$ is rational, or there are unique rational functions $R\neq0$ and $Q$ with
\begin{equation}\label{na-eq:R}
  R\,\sigma'=\sigma-Q.
\end{equation}
For example, $R=1/\gamma$ and $Q=0$ for $\sigma(z)=ce^{\gamma z}$, while $R=z+z^3$ and $Q=0$ for $\sigma(z)=z/\sqrt{1+z^2}$, and $R=1$ and $Q=z^2-2z$ for $\sigma(z)=z^2+e^z$.

\begin{lemma}[Separation]\label{na-lem:sep}
Let $\sigma$ be real-analytic on $\R$ and not rational, and let $B$, $g$, and $V$ be as in Lemma~\ref{an-dil}. Then, for all $s\in\R$ outside a discrete set, a relation
\[
  \alpha\,\sigma(sg)+\beta\,\sigma'(sg)+\eta=0\quad\text{on }B\qquad\text{with }\alpha,\beta,\eta\in V
\]
has the following consequences.
\begin{runlist}{\textup{(\alph{runitem})}}
\item If $1,\sigma,\sigma'$ are linearly independent over $\R(z)$, then $\alpha=\beta=\eta=0$.
\item If $\sigma'$ is rational, then $\alpha=0$.
\item In case~\eqref{na-eq:R}, $\beta=-\alpha\,R(sg)$ and $\eta=-\alpha\,Q(sg)$.
\end{runlist}
\end{lemma}

\begin{proof}
Part~(a) is Lemma~\ref{an-dil} for the functions $1,\sigma,\sigma'$. For~(b) and~(c), insert the rational function $\sigma'$ or $\sigma'=(\sigma-Q)/R$ and multiply the relation by a common denominator of the rational functions of $sg$. The relation takes the form $A\,\sigma(sg)+C=0$, where $A$ and $C$ lie in the sum of finitely many spaces $g^kV$. This sum has finite dimension and does not depend on $s$. The functions $1$ and $\sigma$ are linearly independent over $\R(z)$, so Lemma~\ref{an-dil} gives $A=C=0$, which is the assertion.
\end{proof}

The lemma leads to the tangent kernel of networks of arbitrary depth. The proof goes through the neurons one after the other, once in the forward direction to choose a parameter and once backward to compute the kernel.

\begin{theorem}[Tangent kernel]\label{thm:kernel}
Let $\sigma$ be real-analytic and consider any fully connected architecture $d=(d_0,\ldots,d_h)$.
\begin{runlist}{\textup{(\roman{runitem})}}
\item If $1,\sigma,\sigma'$ are linearly independent over $\R(z)$, then $\NN(\theta)=0$ at a generic parameter, with and without biases. Every conservation law on a connected open set is constant.
\item If $\sigma(z)=ce^{\gamma z}$ with $c,\gamma\neq0$, then at a generic parameter $\NN(\theta)$ is spanned by the $S$ generators $\zeta_v(\theta)$ with biases, and $\NN(\theta)=0$ without biases.
\end{runlist}
\end{theorem}

\begin{proof}
It suffices to find one parameter $\theta$ of the network with biases, with all biases equal to zero, at which $\NN(\theta)$ is zero in~(i) and spanned by the generators in~(ii). First, one such parameter implies the same for generic parameters, because the rank of finitely many gradients attains its maximum outside a proper analytic subset (Lemma~\ref{app-s-lem:generic}). In~(ii) this uses that the generators are linearly independent elements of $\NN(\theta)$ by Proposition~\ref{thm:H}. Second, extending an infinitesimal symmetry of the network without biases by zero gives one of the network with biases at the same weights. In~(ii) the generator $\zeta_v$ has the entry $1$ at the bias $b_v$, so a combination of generators without entries at the biases is zero.

\par\textbf{Choice of the parameter.}
Order the hidden neurons such that each one comes after all neurons that feed into it, for example layer by layer. We choose the incoming weights of one neuron after the other. Let $v$ be a hidden neuron and suppose that the weights into the earlier neurons $j$ have been chosen and that their pre-activations $u_j$ are not constant. Start with the space spanned by $1$ and the input coordinates $x_1,\ldots,x_{d_0}$, and enlarge the space $V$ obtained so far to
\[
  V+\R\,\sigma(u_j)+\sigma'(u_j)V
\]
for each earlier hidden neuron $j$ in the given order. Let $V_v$ be the final space of functions of $x$. It is finite-dimensional and does not depend on the weights into $v$. For every choice of these weights, it contains $u_v$ and all first-order changes of $u_v$ under perturbations of the parameters.

Since not all signals entering $v$ are constant, there are weights into $v$, all different from zero, for which the pre-activation $g$ is not constant. We multiply these weights by a number $s\neq0$, so that $u_v=sg$. By Lemma~\ref{na-lem:sep} we can choose $s$ such that a relation
\begin{equation}\label{eq:separate}
  \alpha\,\sigma(u_v)+\beta\,\sigma'(u_v)+\eta=0\qquad\text{with }\alpha,\beta,\eta\in V_v
\end{equation}
implies $\alpha=\beta=\eta=0$ in case~(i), and $\alpha+\gamma\beta=0$ and $\eta=0$ in case~(ii). This completes the choice of the parameter. The weights into the outputs are arbitrary nonzero numbers.

\par\textbf{The kernel.}
Let $\dot\theta\in\NN(\theta)$, and write a dot for the first-order change of a quantity along $\dot\theta$. The pre-activation of a hidden neuron or an output $t$ changes by
\begin{equation}\label{eq:udot}
  \dot u_t=\dot b_t+\sum_i\dot w_{it}\,x_i+\sum_v\bigl(\dot w_{vt}\,\sigma(u_v)+w_{vt}\,\dot u_v\,\sigma'(u_v)\bigr),
\end{equation}
where $i$ runs through the inputs and $v$ through the hidden neurons that feed into $t$, and $w_{vt}$ is the weight from $v$ to $t$. We go through all $t$ backward, starting with the outputs, for which $\dot u_t=0$ because $\dot\theta\in\NN(\theta)$.

Consider case~(i). Suppose that $\dot u_t=0$, and let $v$ be the last hidden neuron feeding into $t$. All other terms in~\eqref{eq:udot} belong to $V_v$, and so does $\dot u_v$. Hence~\eqref{eq:separate} gives $\dot w_{vt}=0$ and $w_{vt}\dot u_v=0$, so $\dot u_v=0$. We remove the terms of $v$ from the sum and continue with the preceding neuron. At the end $\dot b_t+\sum_i\dot w_{it}x_i=0$, which gives $\dot b_t=0$ and $\dot w_{it}=0$. So $\dot\theta$ has no entries at the weights into $t$ and at its bias, and $\dot u_v=0$ for every hidden neuron $v$ feeding into $t$. Every hidden neuron feeds into another neuron or an output. We therefore reach all neurons, and $\dot\theta=0$.

In case~(ii) the same argument gives $\dot w_{vt}=-\gamma\,w_{vt}\,\dot u_v$, so $\dot u_v$ is a number $s_v$, and the terms of $v$ in~\eqref{eq:udot} cancel. Before we turn to the neurons feeding into $v$, we subtract $s_v\zeta_v$ from $\dot\theta$. The generator $\zeta_v$ has the entry $1$ at $b_v$ and the entries $-\gamma w_{vt}$ at the outgoing weights. After the subtraction, $\dot u_v=0$ and $\dot w_{vt}=0$ for all $t$, and $\dot u_t$ is unchanged for $t\neq v$. The argument continues as before, and in the end $\dot\theta-\sum_vs_v\zeta_v=0$.
\end{proof}

By Theorem~\ref{app-thm:M}, part~(ii) proves Theorem~\ref{thm:complete} for exponentials and the bias-free part of Theorem~\ref{thm:analytic} for them. An infinitesimal symmetry acts on the neuron $v$ through the single number $s_v$, as announced in Step~1. Part~(i) covers softplus, SiLU, Swish, Mish, GELU, $\tanh$, the sigmoid, and $\sin$, because these functions satisfy no first-order linear differential equation with rational coefficients (Corollary~\ref{app-s-cor:list}). The proof uses the layers only through the order of the neurons, so it applies to every directed acyclic graph.

For a rational activation that is not a polynomial, the complex poles of $\sigma$ take over the role of the dilations. The poles of all neurons have to cancel in~\eqref{eq:udot}. This forces the perturbation $\dot u$ of a pre-activation $u$ to be a multiple of $(u-\xi)(u-\bar\xi)$ for a pair of conjugate poles $\xi,\bar\xi$ of $\sigma$, and its derivatives with respect to $u$ at $\xi$ and at $\bar\xi$ to be equal. The derivatives of this polynomial at its two zeros are opposite, so $\dot u=0$, and again $\NN(\theta)=0$ (Theorem~\ref{app-thm:kernel}\textup{(d)}).

\subsection{Step 2: Perturbing a Neuron}\label{sec:move}

If $\sigma$ satisfies~\eqref{na-eq:R}, then $\NN(\theta)$ can contain infinitesimal symmetries that are not gradients of conservation laws, and we have to use that a law is a function. We carry out both steps for one hidden layer.

\begin{proposition}\label{prop:onelayer}
Let $\sigma$ be real-analytic, not rational, and a solution of~\eqref{na-eq:R}. If a network with one hidden layer, biases, and scalar output has a nonconstant conservation law on a connected open set of parameters, then $\sigma$ has property~\Hp.
\end{proposition}

\begin{proof}
Let $m$ be the width and write $f_\theta(x)=\sum_{k=1}^ma_k\,\sigma(u_k)+b_0$ with $u_k=\langle w_k,x\rangle+b_k$. For a law $H$, equation~\eqref{eq:law} becomes
\begin{equation}\label{eq:onelaw}
  \partial_{b_0}H+\sum_{k=1}^m\bigl(\sigma(u_k)\,\partial_{a_k}H+a_k\,\sigma'(u_k)\,F_k(x)\bigr)=0,\qquad
  F_k(x)=\langle\nabla_{w_k}H,x\rangle+\partial_{b_k}H.
\end{equation}

\emph{Step 1.} Fix $k$ and all parameters except $(w_k,b_k)$. The terms of the other neurons lie in the space spanned by $1$, the $x_i$, the $\sigma(u_j)$, the $\sigma'(u_j)$, and the $x_i\sigma'(u_j)$ with $j\neq k$, which does not depend on $(w_k,b_k)$. Lemma~\ref{na-lem:sep}(c) shows that
\[
  a_k\,F_k(x)=-R(u_k)\,\partial_{a_k}H
\]
for a dense set of $(w_k,b_k)$, and by continuity this holds at every parameter with $w_k\neq0$. The left side is affine in $x$. If $\partial_{a_k}H\neq0$ at some such parameter, then $R(u_k)$ is affine in $x$, and $R$ is affine. If $\partial_{a_k}H$ vanishes identically for every $k$, then so does $F_k$ wherever $a_k\neq0$, and~\eqref{eq:onelaw} gives $\partial_{b_0}H=0$. In this case $\nabla H=0$ on a dense open set, and $H$ is constant.

We may therefore assume that $R(z)=pz+q$. Where $a_k\neq0$, define $c_k$ by $\partial_{a_k}H=-c_ka_k$. Then $F_k=c_k\,(pu_k+q)$, and comparing the coefficients of $x$ gives
\[
  \nabla_{w_k}H=c_k\,p\,w_k,\qquad \partial_{b_k}H=c_k\,(pb_k+q),\qquad \partial_{a_k}H=-c_k\,a_k .
\]
This is~\eqref{eq:stepone} for the triple $(p,q,1)$, up to the output bias. The defect~\eqref{eq:defect} is $\Delta=R\sigma'-\sigma=-Q$, and~\eqref{eq:onelaw} becomes
\begin{equation}\label{eq:remainder}
  \partial_{b_0}H=\sum_{k=1}^mc_k\,a_k\,Q\bigl(u_k(x)\bigr)\qquad\text{for all }x .
\end{equation}

\emph{Step 2.} We work near a generic parameter, where $\Lambda_1,\ldots,\Lambda_m,b_0$ have linearly independent gradients. Since $\nabla H$ is a combination of these gradients, $H$ is a function of $\Lambda_1,\ldots,\Lambda_m,b_0$, and so are its partial derivatives $c_k$ and $\partial_{b_0}H$. Fix an input $x\neq0$ and one neuron $k$. We move $(w_k,b_k,a_k)$ such that $\Lambda_k$ and $u_k(x)$ remain constant, and leave all other parameters unchanged. In~\eqref{eq:remainder} only the factor $a_k$ can change. It does change under a suitable perturbation, because $\tfrac p2(\norm{w_k}^2+b_k^2)+qb_k$ is not constant on the hyperplane of all $(w_k,b_k)$ with the given value of $u_k(x)$. Hence $c_k\,Q(u_k(x))=0$. This holds for every $x\neq0$ and every $k$. If $Q\neq0$, then all $c_k$ vanish, and~\eqref{eq:remainder} gives $\partial_{b_0}H=0$. So $\nabla H=0$ at every generic parameter, and $H$ is constant. If $Q=0$, then $(pz+q)\sigma'=\sigma$, which is property~\Hp.
\end{proof}

\par\textbf{Depth.}
In a deeper network let $u_k$ be the pre-activations of the last hidden layer. The function $F_k$ in~\eqref{eq:onelaw} is now the derivative of $H$ along $\grad u_k(x)$ in the parameters of the lower layers. The identity $F_k=c_k\,R(u_k)$ of Step~1 leads to a function $\phi$ of these parameters with
\[
  \langle\nabla\phi,\grad u_k(x)\rangle=R\bigl(u_k(x)\bigr)\qquad\text{for all }x.
\]
For $R(z)=z$ and $R(z)=1$ the functions $\phi=\tfrac12(\norm{w_k}^2+b_k^2)$ and $\phi=b_k$ have this property. An induction on the depth shows that for a solution $\sigma$ of~\eqref{na-eq:R} that is not rational there is no $\phi$ unless $R$ is affine, and unless $R$ is a multiple of $z$ in networks without biases. After this, Step~2 is the argument above. The details are in Appendix~\ref{app-sec:laws}, which also treats the activations with rational $\sigma'$ and networks without biases.

\subsection{Step 1 with Lie Brackets}\label{sec:det-brackets}

If $\sigma$ is a polynomial of degree $r$, then $f_\theta$ is a polynomial of degree at most $r^{h-1}$ in the input. The dimension of $\WW(\theta)$ is bounded independently of the widths, and in a wide network most infinitesimal symmetries are unrelated to conservation laws. For the width-$100$ network with $\sigma(z)=z^2+z$ from the introduction, every change in the $200$ weights that fixes both $A$ and $B$ to first order lies in $\NN(\theta)$, so $\dim\NN(\theta)=198$ whenever $\nabla A$ and $\nabla B$ are independent.

The additional constraints on the gradient of a law come from brackets. Take two vector fields $X$ and $Y$ that annihilate a conserved function $H$. Flowing for time $t$ along $X$, then along $Y$, then backward along $X$, and finally backward along $Y$ leaves $H$ unchanged and displaces the parameter by $t^2[X,Y]+O(t^3)$, where
\[
  [X,Y]=DY\,X-DX\,Y
\]
is the \emph{Lie bracket} and $DX$ denotes the Jacobian matrix of $X$. Dividing by $t^2$ and letting $t\to 0$ yields $\langle\nabla H,[X,Y]\rangle=0$.

The radical network from panel~(b) of Figure~\ref{fig:one} shows this mechanism in three parameters. With two hidden layers of width one, no biases, weights $\theta=(u,v,w)$, and $\sigma(z)=z/\sqrt{1+z^2}$, the network computes
\begin{equation}\label{eq:radical}
  f_\theta(x)=w\sigma(v\sigma(ux))=\frac{Ax}{\sqrt{1+Bx^2}},
  \qquad A=uvw,\qquad B=u^2(1+v^2).
\end{equation}
Near $\theta_*=(1,1,1)$, the outputs at $x=1$ and $x=2$ determine both $A$ and $B$, so every conservation law is annihilated by $X=\nabla A$ and $Y=\nabla B$. At $\theta_*$,
\[
  X=(1,1,1),\qquad Y=(4,2,0),\qquad [X,Y]=(6,2,-6).
\]
These three vectors span $\R^3$. Although every training gradient lies in the plane spanned by $X$ and $Y$, their bracket supplies the missing third direction. By real-analyticity, the determinant remains nonzero on a dense open set, so every conservation law is locally constant.

In general, let $K(\theta)$ be the dimension of the span of the evaluation gradients and all iterated Lie brackets at $\theta$. Wherever $K(\theta)=K$ is locally constant, the exact number of independent local conservation laws is $D-K$ by \citet[Theorem~3.3]{MGP23}, a consequence of the Frobenius theorem \citep[Chapter~19]{Lee13} (Theorem~\ref{app-thm:MGP}). For real-analytic activations, finding $K$ independent directions at a single parameter guarantees at least $K$ independent directions on a dense open set.

In a wide network the brackets have to reach every neuron separately. They do so because different brackets depend on the weights of a neuron through different powers. The wide quadratic network from the introduction is the simplest instance.

\begin{proposition}\label{prop:wide}
Let $\sigma(z)=z^2+z$ and consider the network with scalar input and output and one hidden layer of arbitrary width $m$, without biases. Every conservation law on a connected open set is constant.
\end{proposition}

\begin{proof}
The network computes $Ax^2+Bx$ with $A=\sum_ka_kw_k^2$ and $B=\sum_ka_kw_k$. Put $X=\nabla A$, $Y=\nabla B$, and
\[
  Z=[X,Y]=-\sum_{k=1}^m\bigl(w_k^2+2a_k^2\bigr)\,\partial_{w_k}.
\]
Let $P_0=X$ and $P_{j+1}=[Z,P_j]$. By induction on $j$, the components of $P_j$ along $\partial_{a_k}$ and $\partial_{w_k}$ are, up to terms of order $a_k^2$,
\[
  A_jw_k^{j+2}\quad\text{and}\quad G_ja_kw_k^{j+1},\qquad A_{j+1}=-(j+2)A_j,\quad G_{j+1}=(1-j)G_j+4A_j,
\]
with $A_0=1$ and $G_0=2$. At a point with $a_1=\cdots=a_m=0$ this gives
\[
  P_j=A_j\sum_kw_k^{j+2}\,\partial_{a_k},\qquad [P_j,Y]=(A_j-G_j)\sum_kw_k^{j+2}\,\partial_{w_k}.
\]
The recursion gives $A_j=(-1)^j(j+1)!$ for all $j$, $G_0=2$, $G_1=6$, and $G_j=-\tfrac43A_j$ for $j\geq2$. So $A_j$ and $A_j-G_j$ are nonzero for all $j\geq0$. If $w_1,\ldots,w_m$ are distinct and nonzero, then the vectors $(w_k^{j+2})_k$ with $0\leq j<m$ are linearly independent, as columns of a Vandermonde matrix with rescaled rows. The brackets therefore span all $2m$ directions at this point, and hence on a dense open set.
\end{proof}

\subsection{Powers and the Remaining Polynomials}\label{sec:adding}

Consider monomials $\sigma(z)=z^r$ with $r\geq2$, no biases, and $d_0,\ldots,d_{h-2}\geq2$. The balances give $K\leq D-S$, and Step~1 amounts to constructing $D-S$ independent directions in the Lie algebra. When the activation degree is large compared with the widths, the parameter-to-function map is finitely identifiable up to rescalings and permutations, so $\WW(\theta)$ has dimension $D-S$ without any brackets \citep{UBDC25,NM26}. In wide networks this fails. For the architecture $(2,6,7,1)$ with $r=3$, there are $D=61$ weights and $S=13$ hidden neurons, yet the output is a binary form of degree $9$ with only $10$ coefficients. At least $38$ of the required $48$ directions must therefore arise from iterated brackets.

For one hidden layer the brackets can be computed for all widths at once, because they are homogeneous in the weights of each neuron.

\begin{proposition}\label{prop:onepower}
Let $\sigma(z)=z^r$ with an integer $r\geq2$, and consider the network with one hidden layer of arbitrary width $m\geq1$, input dimension $d_0\geq2$, and scalar output, without biases. The $m$ balances are complete near a generic parameter.
\end{proposition}

\begin{proof}
Let $\cP$ be the space of homogeneous polynomials $\varphi$ of degree $r$ on $\R^{d_0}$. The training gradient at the input $x$ has the components
\begin{equation}\label{eq:formfield}
  \dot a_k=\varphi(w_k),\qquad \dot w_k=a_k\nabla\varphi(w_k),\qquad 1\leq k\leq m,
\end{equation}
for $\varphi=\langle\,\cdot\,,x\rangle^r$. These powers span $\cP$, so the fields $X_\varphi$ given by~\eqref{eq:formfield} with arbitrary $\varphi\in\cP$ generate the same Lie algebra. In $X_\varphi$ the neurons do not interact, and each of them carries a copy of the same vector field in $(a,w)\in\R\times\R^{d_0}$, which is homogeneous of degree $r$. Hence a bracket of $l$ such fields also consists of $m$ copies of one field, which is homogeneous of degree $l(r-1)+1$.

Let $e_1\in\R^{d_0}$ be the first unit vector, let $a>0$, and choose distinct numbers $t_1,\ldots,t_m>0$. We evaluate the brackets at the parameter with $(a_k,w_k)=t_k\,(a,e_1)$. The component of a bracket of $l$ fields at the neuron $k$ is $t_k^{\,l(r-1)+1}$ times its value for a single neuron at $(a,e_1)$. We claim that \emph{for every odd $l\geq3$, the components in $w$ of the brackets of $l$ fields $X_\varphi$ at $(a,e_1)$ span $\R^{d_0}$ if $a$ is sufficiently large.} We use this for $l=3,5,\ldots,2m+1$. The matrix with the entries $t_k^{\,l(r-1)+1}$ is a Vandermonde matrix in the numbers $t_k^{2(r-1)}$ with rescaled rows, so it is invertible. Combinations of the brackets therefore have arbitrary components in $(w_1,\ldots,w_m)\in(\R^{d_0})^m$, and $K\geq md_0=D-m$. Since the $m$ balances give $K\leq D-m$, equality holds, and the balances are complete by \citet[Theorem~3.3]{MGP23}.

For the claim, consider the components of a bracket of $l$ fields $X_\varphi$ in $a$ and in $w$. By induction on $l$ they are polynomials in $a$ of degree at most $l-1$ and $l$, respectively, and the coefficient of $a^l$ in the second one is the same bracket of the gradient fields $\nabla\varphi$ on $\R^{d_0}$. It therefore suffices that the brackets of $l$ gradient fields span $\R^{d_0}$ at $e_1$. Denote the coordinates by $y,z_2,\ldots,z_{d_0}$ and put
\[
  G_1=\nabla\bigl(\tfrac1ry^r\bigr),\qquad G_j=\nabla\bigl(y^{r-1}z_j\bigr)\quad(2\leq j\leq d_0),\qquad G_{j,l}=(\ad G_1)^lG_j,
\]
where $(\ad G)Z=[G,Z]$. At $e_1$ the bracket $G_{j,l-1}$ of $l$ fields is a nonzero multiple of $\partial_{z_j}$ and, for odd $l\geq3$, the bracket $[G_j,G_{j,l-2}]$ of $l$ fields is a nonzero multiple of $\partial_y$. Both facts follow from a short recursion (Lemma~\ref{app-m-lem:words}).
\end{proof}

\par\textbf{Depth.}
For deeper networks we use induction on the depth. We start with a single neuron in the last hidden layer and add the others in singular coordinates. A new neuron has the incoming weights $w$ and the outgoing weight $a$ with
\[
  w=\varepsilon v,\qquad a=\varepsilon^{2-r}\kappa .
\]
If $s$ denotes the vector of signals that reach the neuron, then it contributes $a\langle w,s\rangle^r=\varepsilon^2\kappa\langle v,s\rangle^r$ to the output. For $\varepsilon\to0$ the old network evolves as if the new neuron were absent, whereas the new neuron keeps changing at a rate that does not depend on $\varepsilon$, namely
\[
  \dot v=\kappa\,\nabla\varphi(v),\qquad \varphi=\langle\,\cdot\,,s\rangle^r .
\]
This is the field~\eqref{eq:formfield} with a frozen outgoing weight $\kappa$, but the signal $s$ now depends on the old network. The main step shows that the old network can be moved along the level sets of its balances so freely that the brackets contain, for every form $\varphi\in\cP$, a direction that fixes the old network and changes $v$ by $\kappa\nabla\varphi(v)$ to first order in $\kappa$ (Lemmas~\ref{app-m-lem:free} and~\ref{app-m-lem:forms}). This freedom requires at least two incoming weights at every hidden neuron, which is the condition $d_0,\ldots,d_{h-2}\geq2$ of Theorem~\ref{thm:monomial}. The brackets of these directions separate several new neurons as in the proof of Proposition~\ref{prop:onepower}, with distinct values of $\kappa$ in place of the numbers $t_k$.

\par\textbf{Layers of width one.}
If the layer $q\geq1$ is the first one of width one and the output is scalar, then $f_\theta(x)=T(s)\,g_\vartheta(x)^{\mu}$, where $\vartheta$ collects the weights up to layer $q$, $g_\vartheta(x)$ is the pre-activation of the single neuron in layer $q$, $s$ collects the remaining weights, and $\mu=r^{h-q}$. The component in $s$ of every bracket is a multiple of $\nabla T(s)$. Together with the balance of layer $q$, this shows that the rank $K$ is that of the network computing $g_\vartheta$, and the number $D-K$ is the count~\eqref{eq:excess} (Theorem~\ref{app-thm:monomial}\textup{(B)}).

\par\textbf{Other polynomials without biases.}
For large inputs, $f_\theta(x)$ is dominated by a leading part, in which every layer after the first acts as if its activation were $z^r$. Every conservation law is also a law of the leading part. If no hidden layer before the last one has width one, then the balances are complete for the leading part, which is Step~1 with the triple $(1,0,r)$. Otherwise we split the network at a layer of width one and use induction on the depth. The defect $\Delta(z)=z\sigma'(z)-r\sigma(z)$ is a polynomial of degree less than $r$, and it vanishes only for monomials. In Step~2 we change the pre-activations of an entire layer along the level sets of the balances, and~\eqref{eq:steptwo} fails unless all $c_v$ vanish (Lemma~\ref{pt-insert}).

\par\textbf{Polynomials with biases.}
Here we choose small weights $w=\varepsilon v$ in the first layer and large inputs $x=t/\varepsilon$. In these coordinates the first layer moves faster than all other parameters by the factor $\varepsilon^{-2}$. Brackets of the fast changes return the first layer to its position and leave a displacement of the other parameters. A vector orthogonal to all these displacements acts on each neuron of the first layer through one number, as in Step~1, and this number vanishes unless $\sigma(z)=a(z-z_0)^r+c$. This reduces the depth by one, and an additional bracket excludes $c\neq0$ (Theorem~\ref{app-bias-thm}). The same argument proves Theorem~\ref{thm:complete} for shifted powers. A layer of width one creates no further laws with biases, because the bias is a second incoming parameter.

\section{Nonpolynomial Activations}\label{sec:appendix-nolaw}

We carry out the plan of Section~\ref{sec:plan} for activations that are not polynomials. Section~\ref{app-sec:kernel} determines the tangent kernel for four classes of activations, for which it is spanned by generators of neurons. Section~\ref{app-sec:laws} treats the remaining activations, whose kernel can be larger.

\subsection{The classification for analytic activations}\label{app-sec:conj}

The converse of Theorem~\ref{app-thm:H} holds for analytic activations, subject to the affine exception of Remark~\ref{app-rem:affine}. The following statement contains Theorem~\ref{thm:analytic}.

\begin{theorem}\label{app-thm:analytic}
Let $\sigma$ be real-analytic and not constant, and let $d$ be any architecture.
\begin{runlist}{\textup{(\alph{runitem})}}
\item \emph{With biases.} If the network has a nonconstant conservation law on some connected open set of parameters, then $\sigma$ has property~\Hp, that is, $\sigma(z)=c\,(z-z_0)^n$ with an integer $n\geq1$, or $\sigma(z)=c\,e^{\gamma z}$.
\item \emph{Without biases.} If the network has a nonconstant conservation law on some connected open set of parameters, then $\sigma$ has property~\Hz, that is, $\sigma(z)=c\,z^n$ with an integer $n\geq1$, or $\sigma$ is affine.
\end{runlist}
\end{theorem}

For nonpolynomial $\sigma$ this is Theorem~\ref{app-thm:nonpoly} below. The polynomial case is proved in Appendix~\ref{sec:appendix-analytic}.

By Theorem~\ref{app-thm:H}, conversely, every activation with~\Hp{} has conservation laws in every network with biases, and every activation with~\Hz{} in every network without biases. The restriction to real-analytic functions is necessary.

For an activation with kinks, a neuron of a deep network can stay on one piece of $\sigma$ for all inputs, for all parameters in an open set, and then only this piece matters. For example, ELU equals $z$ for $z>0$ and $e^z-1$ for $z<0$, so it is bounded below. In a network with biases, a neuron of a layer $\ell\geq2$ with positive incoming weights and a large bias has a positive pre-activation for all inputs. For such parameters, which form an open set, this neuron is linear, and the function $\lVert W_\ell[k,:\,]\rVert^2+b_{\ell,k}^2-\lVert W_{\ell+1}[\,:\,,k]\rVert^2$ of Theorem~\ref{app-thm:H} for the linear piece is a conservation law on this open set. For piecewise analytic activations, the relevant condition therefore depends on which pieces of $\sigma$ are attained on the parameter domain.

\subsection{The tangent kernel}\label{app-sec:kernel}

We extend Theorem~\ref{thm:kernel} to directed acyclic graphs, to noninteger powers, and to rational activations. We use the notation of Section~\ref{dag-sec:setting}. The vertices are the inputs, the hidden neurons, and the outputs, $w_{av}$ is the weight of the edge $a\to v$, and $\zeta_v=\nabla\Lambda_v$ is the generator~\eqref{app-eq:zeta} of the hidden neuron $v$. A layered network is a special case.

For $\sigma=c_\pm\lvert z-z_0\rvert^r$ of class~\textup{(P)}, let $U$ be the set of all $\theta$ for which there is an input $x$ such that every hidden neuron $v$ satisfies $u_v(x)>z_0$ and $c_+\neq0$, or $u_v(x)<z_0$ and $c_-\neq0$. This set is open. For its parameters, some input activates all hidden neurons at once.

\begin{theorem}[Kernel]\label{app-thm:kernel}
\begin{runlist}{\textup{(\alph{runitem})}}
\item Let $\sigma$ be real-analytic on $\R$ such that $1,\sigma,\sigma'$ are linearly independent over $\R(z)$. Then $\NN(\theta)=0$ for generic $\theta$, for every directed acyclic graph, with and without biases.
\item Let $\sigma(z)=c\,e^{\gamma z}$ with $c,\gamma\neq0$, on any directed acyclic graph. For generic $\theta$ we have $\NN(\theta)=\spn\{\zeta_v(\theta)\}$ with biases and $\NN(\theta)=0$ without biases.
\item Let $\sigma=c_\pm\lvert z-z_0\rvert^r$ be of class~\textup{(P)} with a degree $r>0$ that is not an integer, on a directed acyclic graph. Assume that there are biases, or that $z_0=0$ and every hidden neuron has at least two antecedents. Then $\NN(\theta)=\spn\{\zeta_v(\theta)\}$ for almost every $\theta\in U$. The set $U$ is not empty, and if $c_+c_-\neq0$ its complement is a null set.
\item Let $\sigma$ be rational, analytic on $\R$, and not a polynomial. Then $\NN(\theta)=0$ for generic $\theta$, for every layered network, with and without biases.
\end{runlist}
\end{theorem}

If $\NN(\theta)=0$ for generic $\theta$, then there is no nonconstant conservation law on any connected open set, by Lemma~\ref{app-s-lem:kernel}. In case~(b) with biases and in case~(c), the $S$ neuron laws $\Lambda_v$ are locally complete near generic parameters and on $U$, respectively, by Theorem~\ref{app-thm:M}. Their gradients are linearly independent on all of $U$ by Proposition~\ref{dag-prop:H}, because $u_v(x)\neq z_0$ for some $x$ implies that $(w_{av})_a$ and $b_v-z_0$ do not all vanish. In case~(b) with biases these gradients are independent at every parameter. Since the generic parameters are dense, the neuron laws are then complete near every parameter.

For layered networks without biases, the condition in~(c) is $d_0,\ldots,d_{h-2}\geq2$. The restriction to the set $U$ cannot be avoided if $c_-=0$. For $\sigma(z)=\max(0,z)^r$, a neuron of a layer $\ell\geq2$ with negative incoming weights and a negative bias is inactive for all inputs, for all parameters in an open set, and there the kernel is larger.

\begin{corollary}\label{app-s-cor:list}
For $\tanh$, the sigmoid, $\sin$, softplus $\log(1+e^z)$, SiLU $z/(1+e^{-z})$, Swish $z/(1+e^{-\beta z})$ with $\beta\neq0$, Mish $z\tanh(\log(1+e^z))$, and GELU $z\,\Phi(z)$ we have $\NN(\theta)=0$ for generic $\theta$, for every directed acyclic graph, with and without biases. There is no nonconstant conservation law on any connected open set.
\end{corollary}

Related earlier results include \citet{Zhang10} for one hidden layer whose pre-activations can be varied independently, \citet[Theorem~4.1]{TBL26} for conservation laws of two-layer networks with GELU or SiLU and without biases, and \citet[Theorem~1.3]{GrT26}, who determine all parameters with $\NN(\theta)=0$ for $\tanh$ and layered networks with biases. Section~\ref{sec:related} compares these results with ours.

\begin{proof}
We verify the hypothesis of Theorem~\ref{app-thm:kernel}(a). Write $E=e^z$ and $\varsigma=E/(1+E)$, and recall that $E$ is transcendental over $\C(z)$.

For $\tanh$, the sigmoid, and $\sin$, a relation would be a nontrivial polynomial equation over $\C(z)$ for $\tanh z$, $\varsigma$, or $e^{iz}$, since the derivatives are $1-\sigma^2$, $\sigma-\sigma^2$, and $\cos z$. For softplus, continuation around $z=i\pi$ adds a nonzero constant to $\sigma$ and fixes $\sigma'=\varsigma$. So $\sigma$ does not occur in a relation, and $\varsigma$ is not rational.

For Swish, $\sigma=z\,\varsigma(\beta z)$ and $\sigma'=\varsigma(\beta z)+\beta z\,\varsigma(\beta z)(1-\varsigma(\beta z))$ have degrees one and two in $\varsigma(\beta z)$. For Mish, $\sigma=zT$ and $\sigma'=T+zT'$ with $T=1-2/(E^2+2E+2)$. As functions of $E$ they have poles of order one and two at $E=-1\pm i$.

For GELU, $\sigma=z\Phi$ and $\sigma'=\Phi+z\varphi$ with $\varphi=\Phi'$. It suffices that $1,\Phi,\varphi$ are independent. Since $\varphi$ is transcendental over $\R(z)$, a relation has the form $\Phi=A+B\varphi$ with $A,B\in\R(z)$. Its derivative gives $B'-zB=1$. This equation has no rational solution, because a pole of $B$ would not cancel, and for a polynomial $B$ the degrees differ.
\end{proof}

\begin{proof}\textbf{of Theorem~\ref{app-thm:kernel}\textup{(a),(b)}}\enspace
The proof of Theorem~\ref{thm:kernel} applies to every directed acyclic graph. It uses only that the hidden neurons can be ordered such that each one comes after its antecedents, and that every hidden neuron has an antecedent and a successor.
\end{proof}

\begin{proof}\textbf{of Theorem~\ref{app-thm:kernel}\textup{(c)}}\enspace
The substitution of $b_v-z_0$ for the hidden biases $b_v$ is an isometry, so we may assume $z_0=0$. Let $\theta_0\in U$, and let $x_0$ be an input as in the definition of $U$. There are a connected neighborhood $\Omega\subseteq U$ of $\theta_0$ and a ball $B$ around $x_0$ such that no hidden pre-activation vanishes on $B$ for $\theta\in\Omega$. The evaluation gradients at inputs in $B$ are analytic functions of $\theta\in\Omega$. By their minors, as in Lemma~\ref{app-s-lem:generic}, it suffices to find one $\theta\in\Omega$ for which every vector orthogonal to these gradients is a linear combination of the $\zeta_v(\theta)$.

We follow the proof of Theorem~\ref{thm:kernel} with functions on $B$. The \emph{row} of a vertex consists of its incoming weights and its bias, if there are biases. We choose the rows of $\theta$ one after the other in the topological order, close to those of $\theta_0$ and with nonzero weights. The space $V_v$ is defined as before. All functions are analytic on $B$, so we may replace $B$ by a smaller ball where convenient.

\emph{Incoming functions.}
The incoming functions of $v$ are the functions $a_a$ with $a\in\ant(v)$ and, with biases, the constant $1$. We claim that the rows can be chosen such that every hidden neuron has two incoming functions that are not proportional. With biases it suffices that no hidden pre-activation is constant, which holds for a dense set of rows. Without biases we choose the rows such that the activations of any two inputs or hidden neurons are not proportional. If this holds for all vertices before $v$, then $u_v$ ranges over a space of dimension at least two. If $\lvert u_v\rvert^r$ is proportional to the activation of an earlier vertex, then $u_v$ is determined up to a factor. This excludes only finitely many proper subspaces of rows.

\emph{Separation.}
Let $u$ be the pre-activation of $v$ for a row close to that of $\theta_0$ with nonzero weights and outside the excluded subspaces. By the choice of the previous rows, $v$ has an incoming function $u'$ that is not proportional to $u$, so $g=u'/u$ is not constant. After shrinking $B$ we may assume that $g$ is bounded. We add $s$ to the entry of the row that belongs to $u'$, so that $u_v=u+su'=u\,(1+sg)$. We claim that for all small $s\neq0$ outside a discrete set, a relation
\begin{equation}\label{app-eq:sep}
  y\,\frac{\sigma(u_v)}{u_v}+\eta=0\qquad\text{with }y,\eta\in V_v
\end{equation}
implies $y=\eta=0$. Indeed, $\sigma(u_v)/u_v$ is a nonzero multiple of $\lvert u\rvert^{r-1}(1+sg)^{r-1}$. The functions $1$ and $(1+z)^{r-1}$ on $(-1,1)$ are linearly independent over $\R(z)$ because $r$ is not an integer. So the claim is Lemma~\ref{an-dil} for these two functions and the space $V_v+\lvert u\rvert^{r-1}V_v$. We choose the row of $v$ with such an $s$, which is so small that the weights remain nonzero and the row stays outside the excluded subspaces.

\emph{Descent.}
Since $\sigma'(z)=r\,\sigma(z)/z$, the contribution of $v$ to $\dot u_t$ in~\eqref{eq:udot} is
\[
  \bigl(\dot w_{vt}\,u_v+r\,w_{vt}\,\dot u_v\bigr)\,\frac{\sigma(u_v)}{u_v}.
\]
If $\dot u_t=0$ and $v$ is the last hidden antecedent of $t$, then~\eqref{app-eq:sep} gives $r\,w_{vt}\,\dot u_v=-\dot w_{vt}\,u_v$. Hence $\dot u_v=s_vu_v$ with a number $s_v$, and $\dot w_{vt}=-r\,s_v\,w_{vt}$ for all successors $t$ of $v$. Subtracting $s_v\zeta_v(\theta)$ from $\dot\theta$ makes $\dot u_v$ and all $\dot w_{vt}$ vanish and does not change $\dot u_t$ for $t\neq v$. As in case~(ii) of Theorem~\ref{thm:kernel}, we obtain $\dot\theta=\sum_vs_v\zeta_v(\theta)$. Conversely, the $\zeta_v(\theta)$ lie in $\NN(\theta)$ by Proposition~\ref{dag-prop:H}.

\emph{The set $U$.}
Let $c_+\neq0$. The other case follows by the substitution of $-z$ for $z$. Fix an input $x$ with positive entries. Following the topological order, we can choose the weights such that all terms $w_{av}a_a(x)$ are positive, and positive biases. Then all $u_v(x)$ are positive, and $U$ is not empty. If $c_+c_-\neq0$, then for almost every $\theta$ there is an input at which no hidden pre-activation vanishes. Indeed, following the topological order, no $a_a$ with $a\in\ant(v)$ vanishes identically on the open set of inputs found so far, hence neither does $u_v$ for almost every row of $v$.
\end{proof}

\begin{proof}\textbf{of Theorem~\ref{app-thm:kernel}\textup{(d)}}\enspace
We may assume scalar input $x$ and scalar output. Indeed, the part of a vector in $\NN(\theta)$ that belongs to the parameters used by one input axis and one output lies in the kernel of this scalar network, every parameter is used by one of these networks, and finitely many generic conditions can be imposed together. By Lemmas~\ref{app-s-lem:generic} and~\ref{app-s-lem:sub}(a) it suffices to find one parameter with all biases equal to zero at which the kernel of the network with biases vanishes. We consider all rational functions of $x$ on the Riemann sphere. Let $\mathcal P$ be the set of finite poles of $\sigma$. It is not empty, it contains no real number, and it is closed under conjugation.

\emph{Choice of the parameter.}
All weights into the neuron $i$ of a layer are equal to a number $\omega_i>0$, so that $u_i=\omega_ig$. In the first layer $g=x$, and in the other layers $g$ is the sum of the activations of the preceding layer. Suppose that $g$ is not constant. We choose the numbers $\omega_i$ of the layer one after the other such that $u_i$ takes the values in $\mathcal P$ with multiplicity one, and such that no two pre-activations of the layer take values in $\mathcal P$ at the same point. For each $i$ this excludes finitely many $\omega_i$, because $\xi/\omega_i$ must not be a critical value of $g$ and must differ from $\xi'/\omega_k$ for all $\xi,\xi'\in\mathcal P$ and all earlier $k$. The function $u_1$ takes a value in $\mathcal P$ at some point. There $\sigma(u_1)$ has a pole and the other activations of the layer are finite. So the sum of the activations is not constant, and we can continue with the next layer. All weights into the output are equal to one.

\emph{Orders of poles.}
Let $\dot u_i$ be the first-order change of $u_i$ along a vector $\dot\theta$. We claim that $\dot u_i$ is finite wherever $u_i$ is finite, and that $\dot u_i=O(u_i^2)$ at the poles of $u_i$. In the first layer $\dot u_i=\dot\omega_ix+\dot b_i$. Suppose that the claim holds for one layer, and let
\[
  u=\omega\sum_i\sigma(u_i),\qquad \dot u=\dot b+\sum_i\bigl(\dot w_i\,\sigma(u_i)+\omega\,\sigma'(u_i)\,\dot u_i\bigr)
\]
belong to a neuron of the next layer or to the output. At a point where some $u_i$ takes the value of a pole of $\sigma$ of order $\kappa$, the function $u$ has a pole of order $\kappa$ and $\sigma'(u_i)\dot u_i$ has a pole of order at most $\kappa+1\leq2\kappa$. At a pole of $g$, let $\sigma(z)$ grow like $z^\mu$ at infinity. If $\mu\geq1$, then $u$ grows like $g^\mu$ because the $\omega_i$ are positive, while $\sigma'(u_i)\dot u_i=O(g^{\mu+1})=O(u^2)$. If $\mu\leq0$, then $\sigma'(z)=O(z^{-2})$, and $u$ and $\dot u$ are finite. At all other points $u$ and $\dot u$ are finite. This proves the claim.

\emph{Descent.}
Let $\dot u=0$. Let $\xi\in\mathcal P$ have order $\kappa$ and put $s_i=\dot w_i/\omega$. At a point with $u_i=\xi$, the function $\dot w_i\sigma(u_i)+\omega\sigma'(u_i)\dot u_i$ is finite. Since $\sigma(z)/\sigma'(z)=-(z-\xi)/\kappa+O((z-\xi)^2)$, this gives
\[
  \dot u_i=\frac{s_i}{\kappa}\,(u_i-\xi)+O\bigl((u_i-\xi)^2\bigr).
\]
The same holds at $\bar\xi$, which has the same order. So $\dot u_i/\bigl((u_i-\xi)(u_i-\bar\xi)\bigr)$ is finite at the zeros of the denominator, which are simple, at all other points where $u_i$ is finite, and at the poles of $u_i$. It is therefore a constant $e$, and $\dot u_i=e\,(u_i-\xi)(u_i-\bar\xi)$. Comparison with the expansions at $\xi$ and $\bar\xi$ gives $e\,(\xi-\bar\xi)=s_i/\kappa=e\,(\bar\xi-\xi)$. So $e=0$ and $s_i=0$. Hence $\dot w_i=0$ and $\dot u_i=0$ for all $i$, and then $\dot b=0$. We descend in this way from the output, where the change vanishes, to the first layer, where $\dot u_i=0$ gives $\dot\omega_i=\dot b_i=0$.
\end{proof}

\subsection{Laws of nonpolynomial activations}\label{app-sec:laws}

\begin{theorem}\label{app-thm:nonpoly}
Let $\sigma$ be real-analytic on $\R$ and not a polynomial. In a network with biases assume that $\sigma$ is not of the form $c\,e^{\gamma z}$. Then every conservation law of a layered network on a connected open set is constant.
\end{theorem}

By Theorem~\ref{app-thm:kernel}(a),(d) it remains to consider the case in which $\sigma$ is not rational and $1,\sigma,\sigma'$ are linearly dependent over $\R(z)$. Then the kernel can be nonzero, as for the radical network~\eqref{eq:radical}. We generalize the proof of Proposition~\ref{prop:onelayer} and argue by induction on the depth. Lemma~\ref{na-lem:sep} provides one scalar for each neuron of the last hidden layer, and the lower layers enter through functions whose derivatives along the evaluation gradients are prescribed.

\subsubsection*{Scalar networks}
If we restrict a law to the parameters that enter one component of $f_\theta(xe_j)$, with all other parameters fixed, we obtain a law of a network with scalar input $x$ and scalar output. So it suffices to treat these \emph{scalar networks}. Their depth is the number $k$ of weight layers. We write $u$ for the output and $F^x=\nabla_\theta u(x)$, which we also regard as a derivation. The parameters of the last layer are $(\omega,b)$, so that $u=\sum_i\omega_ia_i+b$ if $k\ge2$ and $u=\omega x+b$ if $k=1$. In networks without biases we omit $b$.

Let $V_1=\spn\{x\}$ and $V_{k+1}=\spn\{a_i,\ \sigma'(u_i)V_k\}$, where $i$ runs through the neurons of layer $k$, and add the constant $1$ to all $V_k$ if there are biases. Then $V_k$ consists of analytic functions of $x$. It contains the pre-activations of layer $k$ and their first-order changes, and it depends only on the parameters of the layers before $k$, not on $(\omega,b)$.

We use the following remark. Let $g$ and $V$ be as in Lemma~\ref{an-dil} and let $f$ be meromorphic on $\R$ with $f(sg)\in V$ for all $s$ in an interval. Then \emph{$f$ is a Laurent polynomial, and $g^e\in V$ for every exponent $e$ of $f$}. Indeed, let $n=\dim V$. There are points $x_1,\ldots,x_n$ with $g(x_j)\neq0$ and functions $l_1,\ldots,l_n\in V$ such that $v=\sum_jv(x_j)\,l_j$ for all $v\in V$. The identities $f(sg)=\sum_jf(sg(x_j))\,l_j$ continue to small $s$, where we compare the Laurent coefficients at $s=0$. The powers of $g$ are linearly independent, so only finitely many exponents occur.

\subsubsection*{Exact functions}
We say that a pair $(A,B)$ of meromorphic functions on $\R$ is \emph{exact at depth $k$} if for some scalar network of depth $k$ there is a smooth function $\phi$ on an open set of parameters with
\[
 F^x\phi=A(u(x))+t\,B(u(x)),\qquad t=\tfrac12\lVert\omega\rVert^2,
\]
for all $x$ in an interval, and that $A$ is exact if $(A,0)$ is. Then $A(u)+tB(u)\in V_k$ on an open set of parameters. We have
\begin{equation}\label{na-eq:trivial}
\begin{aligned}
 F^x\bigl(\tfrac12(\lVert\omega\rVert^2+b^2)\bigr)&=u(x)\quad\text{and}\quad F^xb=1&&\text{with biases},\\
 F^xt&=u(x)\quad\text{and}\quad F^x\bigl(\tfrac12t^2\bigr)=t\,u(x)&&\text{without biases}.
\end{aligned}
\end{equation}
Accordingly we put $\cT=\spn\{1,z\}$ with biases and $\cT=\spn\{z\}$ without. The functions in $\cT$ are exact, and without biases so are the pairs $(A,B)$ with $A,B\in\cT$, which we call trivial. At depth one every exact function lies in $\cT$, since $V_1$ is spanned by $x$, and by $1$ with biases.

Without biases, $V_k$ does not change if we replace $\omega$ by $s\omega$, and the argument of the remark applies to $A(su)+s^2t\,B(su)$. With the Laurent coefficients $A_n,B_n$ of $A,B$ at zero this gives
\begin{equation}\label{na-eq:cn}
 A_nu^n+t\,B_{n-2}\,u^{n-2}\in V_k\qquad\text{for all }n\in\mathbb Z .
\end{equation}
It follows that \emph{the components of an exact pair are Laurent polynomials}. Indeed, for the numbers $n$ in one residue class modulo $3$, no power of $u$ occurs in two of these functions. So those that are not zero are linearly independent, and there are only finitely many of them, since $V_k$ is finite-dimensional.

\begin{lemma}[Lifting]\label{na-lem:lift}
Suppose that scalar networks of depth $k$ have only constant laws. Let $u_1,\ldots,u_d$ be the pre-activations of layer $k$ of a network with scalar input, let $\theta'$ be the parameters of the first $k$ layers and $F_i^x=\nabla_{\theta'}u_i(x)$. Assume \eqref{na-eq:R}, and let $\Phi(\theta',n)$, $n\in\R^d$, be a $C^1$ function on a connected open set with
\begin{equation}\label{na-eq:lift}
 F_i^x\Phi=-R(u_i(x))\,\partial_{n_i}\Phi\qquad\text{for all }i\text{ and }x .
\end{equation}
If $R$ is not exact at depth $k$, then $\Phi$ is constant. If $R\in\cT$ and $\phi_i$ is the function of the row $i$ with $F_i^x\phi_i=R(u_i(x))$ given by \eqref{na-eq:trivial}, then near generic points $\Phi$ is a function of $n_1-\phi_1,\ldots,n_d-\phi_d$.
\end{lemma}
\begin{proof}
Near a given point we use only inputs $x$ in an interval on which no $R(u_i(x))$ has a pole. Since $F_i^x$ is analytic in $x$, these $F_i^x$ have the same span as all of them. By assumption, a function annihilated by all $F_i^x$ is locally constant. So the fields $F_i^x$ have full generic Lie rank by Theorem~\ref{app-thm:MGP}. The function $\Phi$ is annihilated by the lifted fields $F_i^x+R(u_i(x))\partial_{n_i}$ and by the Lie algebra that they generate. We work near a point where this Lie algebra has locally constant rank. Its module over the analytic functions of $\theta'$ contains lifts $\partial_{\theta'_j}+c_j(\theta')\cdot\partial_n$ of the coordinate fields.

Let $E(\theta')\subseteq\R^d$ be the space of its vertical directions. For a section $c$ of $E$, the bracket of $\partial_{\theta'_j}+c_j\cdot\partial_n$ and $c\cdot\partial_n$ is $(\partial_{\theta'_j}c)\cdot\partial_n$, hence $E$ is constant. The bracket of two lifts shows that $\partial_{\theta'_i}c_j-\partial_{\theta'_j}c_i\in E$. So for $l\in E^\perp$ there is a function $\phi$ with $\partial_{\theta'_j}\phi=l\cdot c_j$ for all $j$, and $F_i^x\phi=l_iR(u_i(x))$. If $l_i\neq0$, then $R$ is exact at depth $k$ by means of $\phi/l_i$, with the other rows fixed.

If $R$ is not exact, then $E=\R^d$, which gives $\partial_n\Phi=0$, and $\Phi$ is constant. If $R\in\cT$, then the $n_i-\phi_i$ are $d$ independent functions annihilated by the lifted fields, whose Lie rank is at least $\dim\theta'$. So $\Phi$ is a function of them.
\end{proof}

The next two lemmas concern a layer $k-1$ with several neurons and with a single neuron.

\begin{lemma}\label{na-lem:several}
Assume \eqref{na-eq:R}, let $k\ge2$, and let layer $k-1$ have at least two neurons. If $P$ is a real polynomial with $P(a_1)a_2\in V_k$ on an open set of parameters, then $P(\sigma)$ is a polynomial.
\end{lemma}
\begin{proof}
We fix all parameters except the rows of $u_1$ and $u_2$, which we multiply by $s_1$ and $s_2$ near $1$. So $u_1=s_1g_1$ and $u_2=s_2g_2$, and we may assume that $g_1,g_2$ are not constant. Write
\[
  P(a_1)\,a_2=c+\sum_i\bigl(\alpha_ia_i+\sigma'(u_i)y_i\bigr)\qquad\text{with }y_i\in V_{k-1}.
\]
For fixed $s_1$ all terms without $u_2$ lie in a finite-dimensional space that does not depend on $s_2$. By Lemma~\ref{na-lem:sep}(c) we get
\begin{equation}\label{na-eq:several}
  \bigl(P(\sigma(s_1g_1))-\alpha_2\bigr)\,R(s_2g_2)=y_2\in V_{k-1}
\end{equation}
for all $s_2$ outside a discrete set, which depends on $s_1$. The union of these sets over a countable dense set $C$ of numbers $s_1$ is countable. So there is one $s_2$ for which \eqref{na-eq:several} holds for all $s_1\in C$. This means that $P(\sigma(s_1g_1))$ lies in the finite-dimensional space $\R+R(s_2g_2)^{-1}V_{k-1}$, on a small interval of inputs without zeros and poles of $R(s_2g_2)$. By continuity this holds for all $s_1$ near $1$. The remark at the beginning of this section shows that $P(\sigma)$ is a Laurent polynomial, and it is analytic at zero.
\end{proof}

\begin{lemma}\label{na-lem:single}
Suppose that scalar networks of depth $k\ge2$ have only constant laws, and consider a scalar network of depth $k$ whose layer $k-1$ consists of one neuron. \textup{(a)} With biases, $z^2$ is not exact for this network. \textup{(b)} Without biases, let $(A,B)$ be exact for this network, and suppose that the coefficient of $z^{-1}$ in the Laurent series of $B$ at zero vanishes. Then $A$ and $B$ are odd polynomials. If in addition \eqref{na-eq:R} holds with a polynomial $R$ of degree at least two, scalar networks of depth $k-1$ have only constant laws, and all pairs with this property that are exact at depth $k-1$ are trivial, then $(A,B)$ is trivial.
\end{lemma}
\begin{proof}
Let $u=\omega\sigma(u')+b$, where $u'$ is the output of the network of depth $k-1$ with parameter $\theta'$ and gradients $F'^x$. We use the coordinate $t=\omega^2/2$. Near a point with $\partial_x\sigma(u'(x))\neq0$ and $\omega\sigma(u'(x))\neq0$ we solve $\sigma(u'(x))=y$ for $x=x(y,\theta')$. Then
\[
 F^{x}=\omega y\,(\partial_t+G_y)+\partial_b\quad\text{at }x=x(y,\theta'),\qquad\text{where}\qquad G_y=\frac{\sigma'(u'(x))}{\sigma(u'(x))}\,F'^x\Big|_{x=x(y,\theta')}
\]
is a vector field that involves only $\theta'$. Suppose that $(\partial_t+G_y)\psi=h_y(t)$ for an analytic $\psi(t,\theta')$ and functions $h_y$ of $t$ alone. Then \emph{the functions $\partial_t^i(h_y-h_{y'})$, for all $i\geq0$ and all $y,y'$, lie in one finite-dimensional space}. Indeed, the fields $X_0=G_y-G_{y'}$ and $X_{i+1}=[\partial_t+G_{y'},X_i]$ involve only $\theta'$, and $X_i\psi=\partial_t^i(h_y-h_{y'})$ by induction, because $X_i$ annihilates functions of $t$. For fixed $\theta'$ all $X_i\psi$ lie in the span of the finitely many functions $\partial_{\theta'_l}\psi(\cdot,\theta')$.

For~(a) let $F^x\phi=u^2$. Since $\partial_b$ commutes with $F^x$, we have $F^x(\partial_b\phi-\omega^2-b^2)=0$ by \eqref{na-eq:trivial}. As there are only constant laws, $\partial_b\phi=\omega^2+b^2+\kappa$ with a constant $\kappa$, and $\phi=\omega^2b+b^3/3+\kappa b+\chi(\omega,\theta')$. We insert this into $F^x\phi=(\omega y+b)^2$ and get
\[
 (\partial_t+G_y)\chi=\omega y-\frac{\omega}{y}-\frac{\kappa}{\omega y},\qquad\omega=\pm\sqrt{2t}.
\]
For $y\neq y'$ with $yy'\neq-1$ the difference of the right sides is $\alpha t^{1/2}+\beta t^{-1/2}$ with $\alpha\neq0$, and its derivatives span an infinite-dimensional space. This is a contradiction.

For~(b) let $\phi$ belong to the pair $(A,B)$, whose components are Laurent polynomials. Then
\[
 (\partial_t+G_y)\phi=h_y(t)=\sum_e(A_e+tB_e)(\omega y)^{e-1}.
\]
Only finitely many $e$ occur, and the functions $y^{e-1}-y'^{\,e-1}$ of $(y,y')$ with $e\neq1$ are linearly independent. So the claim shows that for every $e\neq1$ the derivatives of $(A_e+tB_e)\,t^{(e-1)/2}$ of all orders lie in a finite-dimensional space, and this function is a polynomial in $t$. As $B_{-1}=0$, only odd positive $e$ occur in $A$ and $B$. This is the first assertion. We collect the powers of $t$ and get
\[
 h_y(t)=\sum_{i=0}^Mt^i\,p_i(y),\qquad p_i(y)=2^iA_{2i+1}\,y^{2i}+2^{i-1}B_{2i-1}\,y^{2i-2},
\]
where we may assume $p_M\neq0$. If $M=0$, then $A=A_1z$ and $B=0$. Let $M\ge1$. Since $F^x\partial_t^{M+1}\phi=0$, the function $\partial_t^{M+1}\phi$ is constant, so $\phi=\sum_{i=0}^{M+1}t^i\phi_i(\theta')$ with a constant $\phi_{M+1}$. We compare the coefficients of $t^i$ and insert the definition of $G_y$. This gives
\begin{equation}\label{na-eq:descent}
 F'^x\phi_i=\frac{\sigma}{\sigma'}\,\bigl(p_i(\sigma)-(i+1)\phi_{i+1}\bigr)\quad\text{at }u'(x),\qquad0\le i\le M .
\end{equation}

For $i=M$ the right side is a function of $u'(x)$ that is exact at depth $k-1$. By assumption it is $\kappa u'(x)$ with a constant $\kappa$, and $\phi_M=\kappa t'+\kappa_0$ by \eqref{na-eq:trivial}, where $t'$ is the function $t$ of the shorter network. For $i=M-1$ we obtain a pair that is exact at depth $k-1$ and has the second component $-M\kappa\,\sigma/\sigma'$.

Suppose that $\kappa\neq0$. Then $\sigma/\sigma'$ is a Laurent polynomial, and \eqref{na-eq:R} in the form $\sigma\,(1-R\sigma'/\sigma)=Q$ shows that $Q=0$ and $\sigma/\sigma'=R$, because $\sigma$ is not rational. As $R$ is a polynomial, the pair is trivial by assumption, and $R\in\cT$. This contradicts $\deg R\geq2$. So $\kappa=0$, and \eqref{na-eq:descent} for $i=M$ shows that $p_M(\sigma)$ is constant. Hence the polynomial $p_M$ is a nonzero constant, which is possible only for $M=1$ and $A_3=0$. So $A=A_1z$ and $B=B_1z$.
\end{proof}

\begin{proof}\textbf{of Theorem~\ref{app-thm:nonpoly}}\enspace
We use induction on the depth $h$ of scalar networks. For $h=1$ the gradients $(x,1)$, respectively $x$, span the parameter space. Let $h\ge2$, assume the theorem for smaller depths, and write $f=\sum_iv_i\sigma(u_i)+\beta$, where the $u_i$ are the pre-activations of layer $h-1$. Let $\Phi$ be a law on a connected open set. We may assume that $v_i\neq0$ there. With $F_i^x$ as in Lemma~\ref{na-lem:lift} we have
\begin{equation}\label{na-eq:law}
 \partial_\beta\Phi+\sum_i\bigl(\sigma(u_i)\,\partial_{v_i}\Phi+v_i\,\sigma'(u_i)\,F_i^x\Phi\bigr)=0 .
\end{equation}
As functions of $x$ the $F_i^x\Phi$ lie in $V_{h-1}$. Fix $i$. The constants, $V_{h-1}$, and the functions $\sigma(u_j)$ and $\sigma'(u_j)V_{h-1}$ with $j\neq i$ span a finite-dimensional space that does not depend on the row of $u_i$. So we can apply Lemma~\ref{na-lem:sep} to a dense set of these rows, and the resulting identities extend by continuity.

If $\sigma'$ is rational, we obtain $\partial_{v_i}\Phi=0$ for all $i$. So $\partial_\beta\Phi$ and $F_i^x\Phi$ do not depend on $v$, and since \eqref{na-eq:law} holds for all $v$ in an open set, $\partial_\beta\Phi=0$ and $F_i^x\Phi=0$. By induction $\Phi$ is constant.

From now on we assume \eqref{na-eq:R}. With $n_i=v_i^2/2$, Lemma~\ref{na-lem:sep} gives
\begin{equation}\label{na-eq:three}
 F_i^x\Phi=-R(u_i(x))\,\partial_{n_i}\Phi,\qquad \partial_\beta\Phi=-\sum_iv_i\,Q(u_i(x))\,\partial_{n_i}\Phi .
\end{equation}
If $R$ is not exact at depth $h-1$, then by Lemma~\ref{na-lem:lift} for fixed $\beta$ the function $\Phi$ depends only on $\beta$, and by the second identity it is constant. So it remains to consider the case $R\in\cT$, and to show that otherwise $R$ is not exact at any depth $k\le h-1$.

\par\textbf{The case $R\in\cT$.}\enspace
This is Step~2 of the plan. By Lemma~\ref{na-lem:lift}, near generic points $\Phi$ is a function of $\beta$ and of $\Lambda_i=n_i-\phi_i$. If $\Phi$ is not constant, the second identity in \eqref{na-eq:three} shows that $\partial_{\Lambda_i}\Phi\neq0$ for some $i$ on an open set. We fix $x$, $\beta$, all $\Lambda_j$ and all parameters of the first $h-1$ layers except the row of $u_i$. Then $v_iQ(u_i(x))$ does not change when this row varies, where $v_i^2=2(\Lambda_i+\phi_i)$.

If there are biases, or if the row has at least two weights, we vary the row with $u_i(x)$ fixed. Then $\phi_i$ and $v_i$ are not constant, so $Q(u_i(x))=0$ and therefore $Q=0$. In the remaining case $u_i=\omega y$ with one weight $\omega$ and $y=y(x)$, $R=\alpha z$ and $v_i^2=2\Lambda_i+\alpha\omega^2$. If $Q\neq0$, the logarithmic derivative in $\omega$ gives $-\alpha\omega^2/(2\Lambda_i+\alpha\omega^2)=(zQ'/Q)(\omega y)$. The left side depends only on $\omega$ and the right side only on $\omega y$. So both are constant, which is impossible for $\Lambda_i\neq0$. Hence $Q=0$ in all cases and $R\sigma'=\sigma$ with $R\in\cT$. By Proposition~\ref{app-prop:classH}, $\sigma$ is a polynomial, or it is an exponential and there are biases. Both are excluded.

\par\textbf{The case $R\notin\cT$ with biases.}\enspace
Suppose that $R$ is exact at depth $k\le h-1$ by means of $\phi$. Then $k\ge2$, and $R(u)\in V_k$ on an open set. Since $V_k$ does not depend on the bias $b$, we may differentiate in $b$ and obtain $R^{(j)}(u)\in V_k$ for all $j$. So $R$ solves a linear differential equation with constant coefficients, and since it is rational it is a polynomial, of degree $r\ge2$. As $\partial_b$ commutes with $F^x$, the function $R^{(r-2)}$ is exact by means of $\partial_b^{r-2}\phi$, and by \eqref{na-eq:trivial} so is $z^2$. If layer $k-1$ has one neuron, this contradicts Lemma~\ref{na-lem:single}(a). Otherwise $u^2=(\sum_i\omega_ia_i+b)^2$ lies in $V_k$, which does not depend on $\omega$, and hence $a_1a_2\in V_k$. By Lemma~\ref{na-lem:several} with $P=z$ the function $\sigma$ is a polynomial, which is excluded.

\par\textbf{The case $R\notin\cT$ without biases.}\enspace
Suppose that $R$ is exact at some depth, and let $k\le h-1$ be the least such depth, so $k\ge2$. We need four observations.

First, \emph{if a pair $(A_0,B_0)$ of constants is exact at depth $j\le k$, then $A_0=B_0=0$}. This holds for $j=1$ because $V_1=\spn\{x\}$. For $j\ge2$ let $\phi$ belong to the pair and let $u_i$ be the pre-activations of layer $j-1$. Lemma~\ref{na-lem:sep}, applied as after \eqref{na-eq:law}, gives $F_i^x\phi=-R(u_i(x))\,\partial_{\omega_i}\phi/\omega_i$, which is \eqref{na-eq:lift} with $n_i=\omega_i^2/2$. Since $R$ is not exact at depth $j-1$, the function $\phi$ is constant, and $A_0+tB_0=0$ for all $t$.

Second, \emph{if layer $j-1$ has at least two neurons, $2\leq j\leq k$, then the components of every exact pair $(A,B)$ at depth $j$ are polynomials}. For generic rows $a_1$ and $a_2$ are linearly independent, by Lemma~\ref{an-dil} for the functions $1,\sigma$ and the row of $u_2$. Let $n\leq1$ and let $\psi_\omega=A_nu^n+tB_{n-2}u^{n-2}$ be the function in \eqref{na-eq:cn}. As in the remark above, membership in $V_j$ means $\psi_\omega(x)=\sum_i\psi_\omega(x_i)\,l_i(x)$ for finitely many points $x_i$ and functions $l_i\in V_j$ that do not depend on $\omega$. We multiply by $u(x)^{2-n}\prod_iu(x_i)^{2-n}$. Both sides become polynomials in $\omega$, so the identity holds for all $\omega$. Since $a_1$ and $a_2$ are linearly independent, there are $\omega$ and $x$ with $u(x)=0$ and $u(x_i)\neq0$ for all $i$. There the identity reads $tB_{n-2}\prod_iu(x_i)^{2-n}=0$, so $B_{n-2}=0$. If $n<0$, we multiply by the powers with exponent $-n$ instead and get $A_n=0$.

Third, \emph{$R$ is a polynomial of degree at least two}. It is a polynomial by Lemma~\ref{na-lem:single}(b) if layer $k-1$ has one neuron, and by the second observation otherwise. If its degree were at most one, then a nonzero constant would be exact at depth $k$, because $z$ is exact and $R\notin\cT$. This contradicts the first observation.

Fourth, \emph{if $P$ is a polynomial and $P(\sigma)$ is a polynomial, then $P$ is constant}. Otherwise $\sigma$ is algebraic over $\R(z)$. As $\sigma$ is not rational, it has two different branches $\sigma_1,\sigma_2$. They satisfy \eqref{na-eq:R}, so $R\,(\sigma_1-\sigma_2)'=\sigma_1-\sigma_2$. The logarithmic derivative $1/R$ of the algebraic function $\sigma_1-\sigma_2$ has only simple poles, and its residues are the orders of $\sigma_1-\sigma_2$ at these points. The orders are nonnegative because $\sigma_1$ and $\sigma_2$, as roots of $P(\sigma)=T$ with a polynomial $T$, are bounded near every finite point. The sum of the residues is zero because $\deg R\ge2$. So $1/R$ has no poles, a contradiction.

We now show by induction on $j\le k$ that \emph{every exact pair $(A,B)$ at depth $j$ with $B_{-1}=0$ is trivial}. For $j=k$ this contradicts the assumption that $(R,0)$ is exact and finishes the proof. For $j=1$ we have $V_1=\spn\{x\}$ and $u=\omega x$. So $A(\omega x)+\tfrac12\omega^2B(\omega x)$ is a multiple of $x$ for all $\omega$ in an interval, and the coefficients of $x^n$ give $A_n=B_n=0$ for $n\neq1$.

Let $j\ge2$. If layer $j-1$ has one neuron, we use Lemma~\ref{na-lem:single}(b). Let it have several neurons. Then $A$ and $B$ are polynomials by the second observation. For $n\ge2$ the left side of \eqref{na-eq:cn} is a polynomial in $\omega$, and its coefficients lie in $V_j$. The coefficient of $\omega_1^{n-1}\omega_2$ is $P(a_1)a_2$ with
\[
  P=nA_nz^{n-1}+\tfrac{n-2}2B_{n-2}z^{n-3}.
\]
By Lemma~\ref{na-lem:several} and the fourth observation $P$ is constant. Hence $A_n=0$ for $n\ge2$ and $B_{n-2}=0$ for $n\ge4$. Subtracting trivial pairs we get an exact pair of constants, and it is zero by the first observation.
\end{proof}

\section{Powers: Completeness of the Balances}\label{sec:appendix-monomial}

We determine the number of conservation laws for $\sigma(z)=z^r$ without biases. By Theorem~\ref{app-thm:H} the balances are laws, and we have to show that there are no others if every hidden neuron has at least two incoming weights. The evaluation gradients of a network without biases span a space of dimension at most $d_h\binom{d_0-1+r^{h-1}}{d_0-1}$, which does not grow with the widths. So most directions come from Lie brackets. We build the network up from the input, one layer at a time.

The proof, which begins in Section~\ref{sec:appendix-proof}, covers a slightly larger class of networks. This class includes the leading parts of networks with an arbitrary polynomial activation. This is the first step for the polynomials in Appendix~\ref{sec:appendix-analytic}.

\subsection{Statements and notation}\label{app-sec:monosetup}

\subsubsection{The Lie algebra}
For two vector fields $A,B$ on an open subset of $\R^n$ we use the bracket $[A,B]=DB\cdot A-DA\cdot B$, where $DA$ is the Jacobian matrix of $A$. Let $\mathcal X$ be a family of analytic vector fields. The Lie algebra $\Lie(\mathcal X)$ is spanned by the \emph{words} $[X_1,[X_2,[\ldots,X_n]]]$ in the fields of $\mathcal X$. For a Lie algebra $\fL$ of vector fields we write $\ev_\theta(\fL)=\{Z(\theta):Z\in\fL\}$. The \emph{rank} of $\mathcal X$ is the maximal dimension of $\ev_\theta\Lie(\mathcal X)$. On a connected domain the dimension takes this value outside a proper analytic subset, that is, at a generic $\theta$, and the values at any single point give a lower bound for the rank. A \emph{law} of $\mathcal X$ is a $C^1$ function that is annihilated by all fields of $\mathcal X$, and hence by $\Lie(\mathcal X)$.

For an analytic activation let $\fL$ be the Lie algebra generated by the fields $X^i_x=\nabla_\theta f^i_\theta(x)$, for all inputs $x$ and all outputs $i$, and let $K=K(d)$ be its rank. The following is \citet[Theorem~3.3]{MGP23}. It is a consequence of the Frobenius theorem and holds for any family $\mathcal X$ in place of the $X^i_x$.

\begin{theorem}\label{app-thm:MGP}
Let $\theta_0\in\R^D$ be such that $\dim\ev_\theta(\fL)=K$ for all $\theta$ near $\theta_0$. Then there are a neighborhood
$U$ of $\theta_0$ and conservation laws $H_1,\ldots,H_{D-K}$ on $U$ with linearly independent gradients, such that
every conservation law on $U$ is a function of $H_1,\ldots,H_{D-K}$.
\end{theorem}

We will use three simple facts.

\emph{Multiplication by functions.} Let $\mathcal M$ be the set of finite sums $\sum_i\varphi_iZ_i$ with analytic functions $\varphi_i$ and $Z_i\in\Lie(\mathcal X)$. From
\begin{equation}\label{app-m-eq:module}
  [\varphi Z,\varphi'Z']=\varphi\varphi'\,[Z,Z']+\varphi\,(Z\varphi')\,Z'-\varphi'\,(Z'\varphi)\,Z
\end{equation}
we see that $\mathcal M$ is closed under brackets. We call $\mathcal M$ the \emph{module} of $\mathcal X$. At every point its elements take the same values as $\Lie(\mathcal X)$. The same holds with smooth functions $\varphi_i$.

\emph{Projections.} Let $\pi$ be a linear projection and let $\pi$ map the fields $X_i$ to fields $X_i'$ on the image, which means that $\pi X_i(\theta)=X'_i(\pi(\theta))$. Then $\pi$ maps each word in the $X_i$ to the same word in the $X_i'$, and it maps $\ev_\theta\Lie(X_i)$ onto $\ev_{\pi(\theta)}\Lie(X_i')$.

\emph{Flows.} Let the fields of $\mathcal X$ be polynomial and let $X\in\mathcal X$. \emph{The flow of $X$ does not change $\dim\ev_\theta\Lie(\mathcal X)$.} Indeed, the sums $\sum_i\varphi_iZ_i$ with polynomials $\varphi_i$ and $Z_i\in\Lie(\mathcal X)$ form a finitely generated module over the polynomials. Let $Y_1,\ldots,Y_n$ be generators. Then $[X,Y_i]=\sum_jc_{ij}Y_j$ with polynomials $c_{ij}$. So the vectors $Y_i$ along an integral curve of $X$, transported back to its starting point by the linearized flow, satisfy a homogeneous linear system of differential equations, and their span does not change.

\subsubsection{The theorems}
For $\sigma(z)=z^r$ without biases the \emph{balance} of the hidden neuron $(\ell,k)$ is
\begin{equation}\label{app-eq:balance}
  \delta_{\ell,k}(\theta)= r\,\lVert W_{\ell+1}[\,:\,,k]\rVert^2-\lVert W_\ell[k,:\,]\rVert^2=-2\Lambda_{\ell,k}(\theta).
\end{equation}

\begin{theorem}\label{app-thm:monomial}
Let $\sigma(z)=z^r$ with an integer $r\geq2$, without biases, and let $d=(d_0,\ldots,d_{h-1},1)$ be an architecture.
\begin{runlist}{\textup{(\Alph{runitem})}}
\item If $d_0,d_1,\ldots,d_{h-1}\geq2$, then $K=D-S$. Equivalently, near a generic parameter every conservation
law is a function of the balances \eqref{app-eq:balance}.
\item Otherwise, let $\ell_1\in\{0,\ldots,h-1\}$ be the smallest index with $d_{\ell_1}=1$. Then
\[
  K=1+\sum_{\ell=1}^{\ell_1}d_\ell\,(d_{\ell-1}-1).
\]
Equivalently, besides the $S$ balances there are exactly $\sum_{\ell>\ell_1}d_\ell d_{\ell-1}-\sum_{\ell_1<\ell<h}d_\ell-1$
further independent conservation laws.
\end{runlist}
\end{theorem}

\begin{theorem}\label{app-m-thm:ext}
Let $r\geq2$ be an integer.
\begin{runlist}{\textup{(\roman{runitem})}}
\item \emph{Several outputs.} Let $\sigma(z)=z^r$ and let $d=(d_0,\ldots,d_h)$ be an architecture without biases with $d_0,\ldots,d_{h-2}\geq2$. The widths $d_{h-1}$ and $d_h$ are arbitrary. Then $K=D-S$.
\item \emph{Biases.} Let $\sigma(z)=c\,(z-z_0)^r$ with $c\neq0$, and let $d=(d_0,\ldots,d_h)$ be \emph{any} architecture with biases. Then $K=D-S$.
\end{runlist}
In both cases, near a generic parameter every conservation law is a function of the $S$ laws $\Lambda_{\ell,k}$ of \eqref{app-eq:lawlist}.
\end{theorem}

With biases no condition on the widths is needed. A layer of width one creates no further laws, because the bias of a neuron is a second incoming parameter. Part (ii) is a special case of Theorem~\ref{app-bias-thm}, which treats all polynomials with biases. For several outputs and a layer of width one before the last hidden layer, without biases, we have no general statement. Conjecture~\ref{dag-conj:count} and its extension to several outputs are discussed in Section~\ref{dag-sec:modules}.

\subsubsection{Truncated power series as inputs}\label{app-sec:cases}
We prove part (i) together with a statement on the leading parts of other polynomial networks. For this purpose we evaluate networks at truncated power series. Let $\cA=\R[\delta]/(\delta^N)$, and write $a=a_0+a_1\delta+\cdots+a_{N-1}\delta^{N-1}$ for the elements of $\cA$ and of $\cA^n$. An element $a$ is invertible if and only if $a_0\neq0$. If $f$ depends on $\theta$ with values in $\cA$, then its \emph{coefficient fields} are the $N$ vector fields $\nabla_\theta f_j$. We often write them as one field $\nabla_\theta f$ with entries in $\cA$. The two cases are the following. In both cases the parameters are the weight matrices.

\emph{Case \textup{(M)}.} All hidden layers have the activation $z^r$. The inputs are all $x\in\cA^{d_0}$, where $N=r$, and we put $e=1$. The coefficients of $f_\theta(x_0+x_1\delta+\cdots)$ are linear combinations of values of $f_\theta$ at real inputs. So the coefficient fields of the $f^i_\theta(x)$ generate the Lie algebra $\fL$ of the network. The inputs with $x_0\neq0$ suffice for this, since $f_\theta(0)=0$. In this case we also allow $h=1$.

\emph{Case \textup{(S)}.} Let $\sigma(z)=\sum_{i\leq r}\sigma_iz^i$ be a polynomial of degree $r$ that is not a monomial, let $p<r$ be the second largest exponent with $\sigma_p\neq0$, and put $e=r-p$ and $N=re$. We assume that $d_0=d_h=1$ and $h\geq2$. The activations of the first layer are
\begin{equation}\label{app-m-eq:first-layer}
  a^1=\sum_{i\leq r}\sigma_i\,\delta^{r-i}\,W_1^{\,i}\in\cA^{d_1},
\end{equation}
with entrywise powers of $W_1\in\R^{d_1}$, and all other hidden layers have the activation $z^r$. There is no other input. We put $u^1=W_1$.

A hidden layer is \emph{homogeneous} if its activation is $z^r$. These are all hidden layers in case (M) and the hidden layers $\ell\geq2$ in case (S). Let $S'$ be the number of neurons in homogeneous layers. For such a neuron let $\Lambda_{\ell,k}=\frac12\lVert W_\ell[k,:\,]\rVert^2-\frac r2\lVert W_{\ell+1}[\,:\,,k]\rVert^2$. As in Theorem~\ref{app-thm:H} the $\Lambda_{\ell,k}$ are laws of the coefficient fields, and their gradients are linearly independent if no row $W_\ell[k,:\,]$ of a homogeneous layer vanishes. With
\begin{equation}\label{app-eq:upperbound}
  \cT_\theta=\bigcap_{\ell,k}\ker d\Lambda_{\ell,k}(\theta)
\end{equation}
we obtain that the values of the Lie algebra at $\theta$ lie in $\cT_\theta$, and that the rank is at most $D-S'$.

\begin{proposition}\label{app-m-prop:main}
Assume that $d_{\ell-1}\geq2$ for every homogeneous layer $\ell\leq h-1$. Then the rank of the coefficient fields is $D-S'$ in both cases, where $d_h$ is arbitrary in case \textup{(M)}. Near a generic parameter every law of these fields is a function of the $\Lambda_{\ell,k}$.
\end{proposition}

In case (M) this is Theorem~\ref{app-m-thm:ext}(i), and it contains Theorem~\ref{app-thm:monomial}(A). The second statement follows from the first by Theorem~\ref{app-thm:MGP}.

\subsection{Layers of width one}\label{app-sec:bottleneck}

\begin{lemma}\label{app-m-lem:factor}
Let $g(\vartheta)$ run through a family of polynomial functions with values in $\cA$, let $T(s)$ be a nonzero real polynomial and let $\mu\geq1$. The rank of the coefficient fields of the functions $T(s)\,g(\vartheta)^\mu$ in the variables $(\vartheta,s)$ is at least the rank of the coefficient fields of the functions $g$, if $g_0\neq0$ generically for all $g$ in the family.
\end{lemma}

\begin{proof}
Finitely many $g$ suffice to attain the second rank at a generic $\vartheta$. Where $T(s)$ and all these $g_0$ are nonzero, the field $Y=\nabla(Tg^\mu)/(\mu\,T\,g^{\mu-1})$ with entries in $\cA$ is defined, and its coefficients belong to the module of the coefficient fields of $Tg^\mu$. The component of $Y$ in $\vartheta$ is $\nabla_\vartheta g$, which does not depend on $s$. So the components in $\vartheta$ of the words in the $Y$ are the same words in the coefficient fields of the $g$.
\end{proof}

\begin{proof}\textbf{of Theorem~\ref{app-thm:monomial}\textup{(B)}}\enspace
If $\ell_1=0$, then $f_\theta(x)=T(\theta)\,x^{r^{h-1}}$ with a nonzero polynomial $T$. All fields $X_x$ are multiples of $\nabla T$ by constants, so their brackets vanish and $K=1$.

Let $\ell_1\geq1$. We write $\vartheta=(W_1,\ldots,W_{\ell_1})$ and $s=(W_{\ell_1+1},\ldots,W_h)$, and $g_\vartheta(x)=u^{\ell_1}(x)\in\R$. The layers after $\ell_1$ raise a scalar to powers, so $f_\theta(x)=T(s)\,g_\vartheta(x)^\mu$ with $\mu=r^{h-\ell_1}$, where the nonzero polynomial $T$ is homogeneous of degree $r^{h-\ell_1-1}$ in $W_{\ell_1+1}$. The function $g_\vartheta$ is computed by the network $(d_0,\ldots,d_{\ell_1-1},1)$, to which Proposition~\ref{app-m-prop:main} applies. Its rank is
\[
  K_g=\sum_{\ell=1}^{\ell_1}d_\ell d_{\ell-1}-\sum_{\ell=1}^{\ell_1-1}d_\ell=1+\sum_{\ell=1}^{\ell_1}d_\ell\,(d_{\ell-1}-1),
\]
since $d_{\ell_1}=1$. By Lemma~\ref{app-m-lem:factor}, applied to real inputs $x\neq0$, we have $K\geq K_g$.

For the converse we note that every $Z\in\fL$ has the form $(A,\varphi\,\nabla T)$, with the component $A$ in $\vartheta$ and the component $\varphi\,\nabla T(s)$ in $s$, for polynomials $A,\varphi$ in $(\vartheta,s)$. This holds for the $X_x$, and for two such fields the $s$-component of the bracket is $(Z\varphi'-Z'\varphi)\,\nabla T$, because the terms with second derivatives of $T$ cancel. Since $Z$ annihilates $\Lambda_{\ell_1,1}$, Euler's identity gives
\[
  0=\langle W_{\ell_1},A\rangle-r\,\varphi\,\langle W_{\ell_1+1},\nabla T\rangle=\langle W_{\ell_1},A\rangle-r^{h-\ell_1}\,\varphi\,T(s),
\]
where $\langle W_{\ell_1},A\rangle$ involves the entries of $A$ in $W_{\ell_1}$ only. So if $T(s)\neq0$, then $Z(\theta)$ is determined by $A(\theta)$. Since $Z$ also annihilates the laws $\Lambda_{\ell,k}$ with $\ell<\ell_1$, which are functions of $\vartheta$ with independent differentials at a generic $\vartheta$, the vectors $A(\theta)$ lie in a space of dimension $K_g$. Hence $K\leq K_g$. The number of further laws is $D-S-K$.
\end{proof}

\subsection{Changing the pre-activations}\label{sec:appendix-proof}

In the rest of this appendix we prove Proposition~\ref{app-m-prop:main}. The following lemma is our main tool. Along the level sets of the balances the pre-activations at a fixed input can be changed in all directions, in all hidden layers at once. We write $\partial_\tau$ for the derivative in the direction of $\tau\in\R^D$, and $u^\ell_0,a^\ell_0$ for the constant coefficients of $u^\ell,a^\ell\in\cA^{d_\ell}$. In case (S) we have $u^1_0=W_1$.

\begin{lemma}\label{app-m-lem:free}
Let $1\leq j\leq h-1$, and let $\theta$ and the input $x$ be such that the vectors $W_\ell[k,:\,]$ and $a^{\ell-1}_0$ are linearly independent for all homogeneous layers $\ell\leq j$ and all $k$. Then for all $p^1\in\R^{d_1},\ldots,p^j\in\R^{d_j}$ there is a vector $\tau\in\cT_\theta$, with zero entries at the matrices $W_{j+1},\ldots,W_h$, such that $\partial_\tau u^\ell_0=p^\ell$ for all $\ell\leq j$.

If $d_{\ell-1}\geq2$ for all homogeneous layers $\ell\leq j$, the assumption holds for generic $(\theta,x)$.
\end{lemma}

\begin{proof}
If the first statement fails, there are vectors $p^1,\ldots,p^j$, not all zero, such that the function $\varphi(\theta)=\sum_{\ell\leq j}\langle p^\ell,u^\ell_0\rangle$ satisfies $\partial_\tau\varphi=0$ for all $\tau\in\cT_\theta$ with zero entries at $W_{j+1},\ldots,W_h$. By linear algebra there are numbers $c_{\ell,k}$ such that $\nabla\varphi$ and $\sum_{\ell,k}c_{\ell,k}\nabla\Lambda_{\ell,k}$ have the same entries at $W_1,\ldots,W_j$. The function $\varphi$ depends on the row $W_\ell[k,:\,]$ through $u^\ell_{0,k}$ only. So the entries of $\nabla\varphi$ in this row form the vector $s_{\ell,k}\,a^{\ell-1}_0$ with a number $s_{\ell,k}$, where $a^0_0=1$ in case (S). In a row of a homogeneous layer the entries of $\sum c_{\ell,k}\nabla\Lambda_{\ell,k}$ are those of $c_{\ell,k}W_\ell[k,:\,]$ plus terms that contain a factor $c_{\ell-1,k'}$ of the preceding layer, if this layer is homogeneous. In the first layer of case (S) they vanish. By induction on $\ell$ and linear independence, all $s_{\ell,k}$ and $c_{\ell,k}$ with $\ell\leq j$ vanish. Now $s_{j,k}=p^j_k$, so $p^j=0$. Then $s_{j-1,k}=p^{j-1}_k$, and so on. All $p^\ell$ vanish, a contradiction.

The vector $a^{\ell-1}_0$ depends on the layers before $\ell$ only, and it is not zero for generic $(\theta,x)$. So the second statement holds because $W_\ell[k,:\,]$ has at least two entries.
\end{proof}

We also need the first two terms of the activations. For a hidden layer $\ell$, and for the input $x$ in case (M), we have
\begin{equation}\label{app-m-eq:two-terms}
  a^\ell=a^\ell_0+a^\ell_e\,\delta^e+O(\delta^{e+1}).
\end{equation}
\emph{If $d_\ell\geq2$ and $d_{i-1}\geq2$ for all homogeneous layers $i\leq\ell$, then $a^\ell_0$ and $a^\ell_e$ are linearly independent for generic $(\theta,x)$.} For $x$ this is the assumption $d_0\geq2$, and for the first layer of case (S) the two vectors are $\sigma_rW_1^{\,r}$ and $\sigma_pW_1^{\,p}$. In a homogeneous layer $a^\ell_0=(u_0^\ell)^r$ and $a^\ell_e=r\,(u_0^\ell)^{r-1}u^\ell_e$ with entrywise products, where $u^\ell_0=W_\ell a^{\ell-1}_0$ and $u^\ell_e=W_\ell a^{\ell-1}_e$. If $a^{\ell-1}_0$ and $a^{\ell-1}_e$ are linearly independent, the pairs of numbers $(u^\ell_{0,k},u^\ell_{e,k})$ are arbitrary for suitable $W_\ell$, and the claim follows by induction.

\subsection{Several outputs}

We first deduce the case of several outputs in case (M) from the case $d_h=1$. For $h=1$ the fields are constant and span $\R^D$. Let $h\geq2$ and $d_h\geq2$, and write $\theta=(\theta_1,\omega)$, where $\theta_1$ consists of $W_1,\ldots,W_{h-1}$ and of the first row of $W_h$, and $\omega$ consists of the other rows of $W_h$. We use real inputs. The field $X^1_x$ is $(X_x(\theta_1),0)$, where $X_x$ is the field of the network $(d_0,\ldots,d_{h-1},1)$. By the case of one output the values of the Lie algebra $\fL_1$ generated by the $X^1_x$ are $\cT_{\theta_1}\times0$ for generic $\theta_1$, a space of dimension $D-(d_h-1)d_{h-1}-S$. For $i\geq2$ the component of $X^i_x$ in $\omega$ has the row $a^{h-1}(x)$, which is a function of $\theta_1$, in the place of the output $i$, and no other entries. For $Z=(Z_1(\theta_1),0)\in\fL_1$ the component of $[Z,X^i_x]$ in $\omega$ is the derivative of this matrix in the direction $Z_1$. So the projection of $\ev_\theta(\fL)$ to $\omega$ contains all matrices whose only nonzero row is $\partial_\tau a^{h-1}(x)$ with $\tau\in\cT_{\theta_1}$. By Lemma~\ref{app-m-lem:free} with $j=h-1$, and because $u^{h-1}_k(x)\neq0$ for generic $(\theta,x)$, these vectors fill $\R^{d_{h-1}}$. Hence the projection is onto, and $K\geq D-S$.

\subsection{Adding neurons to the last hidden layer}

From now on $d_h=1$. We prove Proposition~\ref{app-m-prop:main} by induction on $h$. In case (M) we start with $h=1$, where the fields span $\R^D$. In case (S) we start with $h=2$.

\begin{lemma}\label{app-m-lem:start}
In case \textup{(S)} with $h=2$ the rank is $D=2d_1$.
\end{lemma}

\begin{proof}
The network function is $\sum_kv_k\sum_i\sigma_i\,w_k^i\,\delta^{r-i}$, where $w_k$ and $v_k$ are the entries of $W_1$ and $W_2$. We use only the coefficient fields with the indices $0$ and $e$. These are sums over $k$ of constant multiples of the copies of $A=\nabla(vw^r)$ and $B=\nabla(vw^p)$ in the variables $(v_k,w_k)$. Copies for different $k$ commute. So a word in the two fields is the sum over $k$ of a nonzero multiple, which does not depend on $k$, of the copies of the same word in $A$ and $B$. A word of odd length is odd under $v\mapsto-v$ and has the value $\alpha(w)\partial_v$ at $v=0$, and a word of even length has the value $\beta(w)\partial_w$ there. By homogeneity $\alpha$ and $\beta$ are multiples of powers of $w$. If nonzero $\alpha$ occur in infinitely many degrees, and likewise nonzero $\beta$, then we obtain $2d_1$ independent values at the points with $v=0$ and generic $w\in\R^{d_1}$, since distinct powers are linearly independent functions.

Let $p\geq1$. Then $Q:=[A,B]=(p-r)(w^{r+p-1}+rpv^2w^{r+p-3})\partial_w$, and $\partial_vQ=0$ at $v=0$. So $P_j:=(\ad Q)^jA$ has the value $\alpha_j\partial_v$ at $v=0$, where $\alpha_{j+1}=(p-r)w^{r+p-1}\alpha_j'$, and $\alpha_j$ is a nonzero multiple of $w^{r+j(r+p-2)}$. Write $P_j=\alpha_j\partial_v+\gamma_jv\,\partial_w+O(v^2)$. At $v=0$ the words $[P_j,A]$ and $[P_j,B]$ are $(rw^{r-1}\alpha_j-w^r\gamma_j)\partial_w$ and $(pw^{p-1}\alpha_j-w^p\gamma_j)\partial_w$. They do not both vanish, because $r\neq p$, and their degrees in $w$ are at least $p-1+\deg\alpha_j$. These numbers tend to infinity with $j$, so nonzero $\beta$ occur in infinitely many degrees.

Let $p=0$. Then $B=\partial_v$, $[B,A]=rw^{r-1}\partial_w$ and $[[B,A],A]=r^2w^{2r-2}\partial_v$. If $w^n\partial_v$ with $n\geq1$ is in the Lie algebra, then so are $P:=[w^n\partial_v,A]=rw^{n+r-1}\partial_w-rnvw^{n+r-2}\partial_v$ and $[P,w^n\partial_v]=2rn\,w^{2n+r-2}\partial_v$. Starting with $n=2r-2$ we obtain nonzero $\alpha$ and $\beta$ in infinitely many degrees.
\end{proof}

For the induction step let $L=h-1$ be a homogeneous layer with $n:=d_{h-2}\geq2$. We assume the proposition for the network $(d_0,\ldots,d_{h-2},1)$ and prove it for $(d_0,\ldots,d_{h-2},m+1,1)$ with $m\geq0$.

\subsubsection{The old network}
Consider first $(d_0,\ldots,d_{h-2},1,1)$, and write its parameter as $\theta=(\theta',w,o)\in\R^{D_0}$, where $\theta'$ denotes $W_1,\ldots,W_{h-2}$, $w\in\R^n$ is the row of the single neuron of layer $L$, and $o\in\R$ is the last weight. We write
\[
  a=a^{h-2}\in\cA^n,\qquad u=\langle w,a\rangle\in\cA,\qquad X=\nabla_\theta\bigl(o\,u^r\bigr).
\]
All these depend on $\theta$ and on the input $x$. In case (M) we use only inputs with $x_0\neq0$, which does not change the Lie algebra. The function $u$ is computed by the network $(d_0,\ldots,d_{h-2},1)$. Let $S_0$ be the number of homogeneous neurons of the old network. By the induction hypothesis and Lemma~\ref{app-m-lem:factor} with $T(o)=o$, the rank of the coefficient fields of $X$ is at least $(D_0-1)-(S_0-1)=D_0-S_0$. So it is equal to $D_0-S_0$, and for generic $\theta$ the values of the Lie algebra are the space $\cT_\theta\subseteq\R^{D_0}$.

\subsubsection{Small weights}
Now let the layer $L$ have $m$ further neurons with incoming weights $w_i\in\R^n$ and outgoing weights $o_i\in\R$. The network function is $o\,u^r+\sum_io_i\langle w_i,a\rangle^r$. For $\varepsilon\neq0$ we introduce coordinates $v_i\in\R^n$ and $\kappa_i\in\R$ by $w_i=\varepsilon\,v_i$ and $o_i=\varepsilon^{2-r}\kappa_i$. In the coordinates $(\theta,v,\kappa)$ the gradient field of the network function has the components
\[
  X+\varepsilon^2\sum_i\kappa_i\nabla_\theta\langle v_i,a\rangle^r,\qquad
  \kappa_i\nabla_{v_i}\langle v_i,a\rangle^r,\qquad \varepsilon^{2r-2}\,\langle v_i,a\rangle^r .
\]
These are polynomials in $\varepsilon$. For $\varepsilon=0$ we obtain the field
\begin{equation}\label{app-m-eq:limit}
  Z=\Bigl(X(\theta),\;\bigl(\kappa_i\nabla_{v_i}\langle v_i,a\rangle^r\bigr)_{i\leq m},\;0\Bigr).
\end{equation}
If some words in the coefficient fields of $Z$ are linearly independent at a point, then the same words for small $\varepsilon\neq0$ are linearly independent there. So the rank that we want to compute is at least the rank of the coefficient fields of $Z$. The new network has $D=D_0+m(n+1)$ parameters and $S'=S_0+m$ homogeneous neurons. Hence it suffices to find a point at which the values of the Lie algebra of the coefficient fields of $Z$ have dimension at least
\begin{equation}\label{app-m-eq:count}
  D-S'=(D_0-S_0)+mn .
\end{equation}

\subsubsection{First order in the coupling}
The $\kappa_i$ do not change under the fields $Z$. We fix numbers $0<t_1<\cdots<t_m$ and put $\kappa_i=\kappa\,t_i$ with a small parameter $\kappa$. Let $\cP$ be the space of forms of degree $r$ on $\R^n$, and consider on $\R^{D_0}\times\cP$ the field
\[
  T=\bigl(X(\theta),\;\psi(\theta)\bigr),\qquad \psi(\theta)=\langle\,\cdot\,,a\rangle^r\in\cP\otimes\cA,
\]
whose components depend on $\theta$ only. For a word $\mathbf w$ in coefficient fields, belonging to various inputs and coefficients, we write $Z_{\mathbf w}$ and $T_{\mathbf w}=(X_{\mathbf w},\psi_{\mathbf w})$ for the corresponding words in the fields $Z$ and $T$. Then
\begin{equation}\label{app-m-eq:first}
  Z_{\mathbf w}=\Bigl(X_{\mathbf w}(\theta),\;\bigl(\kappa\,t_i\,\nabla\psi_{\mathbf w}(\theta)(v_i)+O(\kappa^2)\bigr)_{i\leq m},\;0\Bigr),
\end{equation}
where $O(\kappa^2)$ stands for $\kappa^2$ times a polynomial. This holds for words of length one. In the bracket of $Z_\chi$ and $Z_{\mathbf w}$ with a single letter $\chi$, the derivatives in the directions $v_i$ contribute terms of order $\kappa^2$ to the components $v_i$. So these components are $\kappa\,t_i\nabla\bigl(X_\chi\psi_{\mathbf w}-X_{\mathbf w}\psi_\chi\bigr)(v_i)+O(\kappa^2)$, and $X_\chi\psi_{\mathbf w}-X_{\mathbf w}\psi_\chi$ is the last component of $[T_\chi,T_{\mathbf w}]$.

Let $\cQ(\theta)$ be the space of all $\phi\in\cP$ for which $(0,\phi)$ is the value at $\theta$ of an element of the Lie algebra generated by the coefficient fields of $T$. The next lemma says that the old network, moved along its balances and brought back, can act on a new neuron by the gradient of any form of degree $r$.

\begin{lemma}\label{app-m-lem:forms}
For generic $\theta$ we have $\cQ(\theta)=\cP$.
\end{lemma}

\begin{proof}
Let $\mathcal U\subseteq\R^{D_0}$ be the set of all $\theta$ at which the Lie algebras of the coefficient fields of $X$ and of $T$ have values of maximal dimension. It is a nonempty Zariski open set on which $\dim\cQ(\theta)$ is constant. So it suffices to find one $\theta_*\in\mathcal U$ with $\cQ(\theta_*)=\cP$.

\emph{Choice of $\theta_*$.} We fix the input $x$, which is generic in case (M). We look for a point of $\mathcal U$ with $u_0=0$. For $(\theta',w_*,o)\in\R^{D_0}$ put $w=\lVert a_0\rVert^2w_*-\langle w_*,a_0\rangle a_0$. This defines a polynomial map $\Pi\colon(\theta',w_*,o)\mapsto(\theta',w,o)$, and $u_0=\langle w,a_0\rangle=0$ holds on its image.

We claim that generic points are mapped into $\mathcal U$. Otherwise the image lies in the complement of $\mathcal U$, which is the union of two proper algebraic sets, belonging to $X$ and to $T$. Since $\R^{D_0}$ is irreducible, the image lies in one of them, and this set is invariant under the flows of the coefficient fields of $X$. For the set belonging to $X$ we have seen this in Section~\ref{app-sec:monosetup}. For the other one we apply the same statement to $T$, whose values have a dimension that depends on $\theta$ only, and whose flows project to those of $X$. At a generic point of the image, $a_0$ and $a_e$ are linearly independent by \eqref{app-m-eq:two-terms}, and $u=u_e\delta^e+O(\delta^{e+1})$ with $u_e=\langle w,a_e\rangle\neq0$. As $N=re$, we have $u^r=0$ in $\cA$, and
\[
  X=r\,o\,u^{r-1}\,\nabla_\theta u=r\,o\,u_e^{r-1}\,\delta^{(r-1)e}\,\nabla_\theta u_0+O(\delta^{(r-1)e+1}).
\]
So the coefficient field of $X$ with the index $(r-1)e$ is a nonzero multiple of $\nabla_\theta u_0$ at this point. It is transversal to the hypersurface $u_0=0$, which near this point is the image of $\Pi$. Hence the flow of this field maps the image of $\Pi$ onto a set with interior points. This is impossible in a proper algebraic set, and the claim is proved.

Let $\theta_*=(\theta',w,o)$ be the image of a generic point. Then $\theta_*\in\mathcal U$ and $u_0=0$ at $\theta_*$. The assumption of Lemma~\ref{app-m-lem:free} holds for the old network with $j=h-1$, since $w$ and $a_0$ are orthogonal and not zero. If $h\geq3$, no entry of $u^{h-2}_0$ vanishes.

\emph{The functionals on $\cQ$.} Let $\Sigma$ be the intersection of the level set of the balances through $\theta_*$ with a small ball around $\theta_*$. It is a connected submanifold with the tangent spaces $\cT_\theta$, which are spanned by the values $X_{\mathbf w}(\theta)$. Let $\lambda$ be a linear functional on $\cP$ that vanishes on $\cQ(\theta_*)$. Then $\lambda$ vanishes on $\cQ(\theta)$ for all $\theta\in\Sigma$. Indeed, near $\theta_*$ the space $\cQ(\theta)$ has a basis $\phi_1(\theta),\ldots,\phi_n(\theta)$ that is analytic in $\theta$, and the fields $(0,\phi_j)$ belong to the module of the coefficient fields of $T$, since the dimensions are constant. The bracket of $T_{\mathbf w}$ and $(0,\phi_j)$ is $(0,X_{\mathbf w}\phi_j)$. So $X_{\mathbf w}\phi_j(\theta)$ lies in $\cQ(\theta)$ and is a combination of the $\phi_i(\theta)$ with analytic coefficients. Along every curve in $\Sigma$ that starts at $\theta_*$ the functions $\lambda(\phi_1),\ldots,\lambda(\phi_n)$ therefore satisfy a homogeneous linear system of differential equations with zero initial values, and they vanish.

If $\theta\in\Sigma$ and $u_0=0$ at $(\theta,x)$, then the constant coefficient $\nabla_\theta(o\,u_0^r)$ of $X$ vanishes at $\theta$. So the constant coefficient $\langle\,\cdot\,,a_0\rangle^r$ of $\psi$ lies in $\cQ(\theta)$, and
\begin{equation}\label{app-m-eq:zero}
  \lambda\bigl(\langle\,\cdot\,,a_0\rangle^r\bigr)=0\qquad\text{whenever }\theta\in\Sigma\text{ and }u_0=0 .
\end{equation}
This holds for every input. We claim that the vectors $a_0$ in \eqref{app-m-eq:zero} cover an open subset of $\R^n$. If $h\geq3$, Lemma~\ref{app-m-lem:free} shows that the map $\theta\mapsto(u^{h-2}_0,u_0)$ on $\Sigma$ has a surjective differential at $\theta_*$. So its values cover a neighborhood of $(u^{h-2}_0(\theta_*),0)$, and $a_0$ is a constant multiple of the entrywise power $(u^{h-2}_0)^r$, whose differential is invertible. If $h=2$, we are in case (M) and $a_0=x_0$. By the same lemma the differential of $\theta\mapsto u_0$ on $\Sigma$ does not vanish at $\theta_*$. By the implicit function theorem, for every input $x'$ near $x$ there is $\theta\in\Sigma$ with $u_0=0$ at $(\theta,x')$.

The left hand side of \eqref{app-m-eq:zero} is a polynomial in $a_0$, so it vanishes for all $a_0\in\R^n$. The powers $\langle\,\cdot\,,a_0\rangle^r$ span $\cP$. Hence $\lambda=0$, and $\cQ(\theta_*)=\cP$.
\end{proof}

\subsubsection{Brackets of gradients of forms}
We denote by $y$ the first and by $z_2,\ldots,z_n$ the other coordinates of $\R^n$, and put
\[
  \phi_1=\tfrac1r\,y^r,\qquad \phi_j=y^{r-1}z_j\quad(2\leq j\leq n),\qquad G_j=\nabla\phi_j .
\]

\begin{lemma}\label{app-m-lem:words}
Let $v_*=(1,0,\ldots,0)\in\R^n$, and let $2\leq j\leq n$ and $l\geq0$. At $v_*$ the iterated bracket $G_{j,l}=(\ad G_1)^lG_j$ is a nonzero multiple of $\partial_{z_j}$. If $l$ is odd, then $[G_j,G_{j,l}]$ is a nonzero multiple of $\partial_y$ at $v_*$.
\end{lemma}

\begin{proof}
We have $G_1=y^{r-1}\partial_y$ and $G_j=(r-1)\,y^{r-2}z_j\,\partial_y+y^{r-1}\partial_{z_j}$. By induction on $l$,
\[
  G_{j,l}=\alpha_l\,y^{(l+1)(r-2)}z_j\,\partial_y+\beta_l\,y^{(l+1)(r-2)+1}\,\partial_{z_j},
\]
where $\alpha_0=r-1$, $\beta_0=1$ and
\[
  \alpha_{l+1}=\bigl(l(r-2)-1\bigr)\alpha_l,\qquad \beta_{l+1}=\bigl((l+1)(r-2)+1\bigr)\beta_l .
\]
So $\beta_l>0$ for all $l$, and the value of $G_{j,l}$ at $v_*$ is $\beta_l\,\partial_{z_j}$. The value of $[G_j,G_{j,l}]$ at $v_*$ is $\bigl(\alpha_l-(r-1)\beta_l\bigr)\partial_y$. For $r=2$ we have $\alpha_l=(-1)^l$. For $r\geq3$ we have $\alpha_1=-(r-1)$, and the later factors $l(r-2)-1$ are nonnegative. In both cases $\alpha_l\leq0$ for odd $l$, and $\alpha_l-(r-1)\beta_l<0$.
\end{proof}

\subsubsection{End of the proof}
\begin{proof}\textbf{of Proposition~\ref{app-m-prop:main}}\enspace
We evaluate at a generic $\theta_*$, at $v_1=\cdots=v_m=v_*$, and at $\kappa_i=\kappa\,t_i$ with a small $\kappa>0$. By Lemma~\ref{app-m-lem:forms}, and since the values of the Lie algebra of the coefficient fields of $T$ have constant dimension near $\theta_*$, there are finitely many words $\mathbf w$ and analytic functions $c_{\mathbf w}(\theta)$ with $(0,\phi_j)=\sum_{\mathbf w}c_{\mathbf w}T_{\mathbf w}$ near $\theta_*$. By \eqref{app-m-eq:first} the module of the coefficient fields of $Z$ contains
\[
  F_j=\sum_{\mathbf w}c_{\mathbf w}Z_{\mathbf w}=\Bigl(0,\;\bigl(\kappa\,t_i\,G_j(v_i)+O(\kappa^2)\bigr)_{i\leq m},\;0\Bigr),\qquad 1\leq j\leq n .
\]
A bracket of $l$ fields $F_j$ has the components $\kappa^lt_i^l\,G(v_i)+O(\kappa^{l+1})$ in $v_i$, where $G$ is the same bracket of the fields $G_j$, and no other components.

For $l=1,3,\ldots,2m-1$ we take the brackets $(\ad F_1)^lF_j$ and $[F_j,(\ad F_1)^lF_j]$ with $2\leq j\leq n$. We divide them by $\kappa^{l+1}$ and by $\kappa^{l+2}$, respectively. By Lemma~\ref{app-m-lem:words}, as $\kappa\to0$ the components in $(\R^n)^m$ converge at our point to nonzero multiples of
\[
  \bigl(t_i^{\,l+1}\,\partial_{z_j}\bigr)_{i\leq m}\quad(2\leq j\leq n)\qquad\text{and}\qquad\bigl(t_i^{\,l+2}\,\partial_y\bigr)_{i\leq m} .
\]
The matrices $(t_i^{\,l+1})_{i,l}$ and $(t_i^{\,l+2})_{i,l}$ of size $m$ are invertible, since they are products of invertible diagonal matrices and the Vandermonde matrix of the distinct numbers $t_i^2$. So these vectors span $(\R^n)^m$. For small $\kappa>0$ the values of the Lie algebra of the coefficient fields of $Z$ therefore contain all vectors with arbitrary components in $v$ and zero components otherwise, a space of dimension $mn$. The components in $\theta$ of the values fill $\cT_{\theta_*}$, which has dimension $D_0-S_0$. The sum of these dimensions is \eqref{app-m-eq:count}. This proves Proposition~\ref{app-m-prop:main}, and with it Theorem~\ref{app-thm:monomial} and part (i) of Theorem~\ref{app-m-thm:ext}.
\end{proof}

\section{Polynomial Activations}\label{sec:appendix-analytic}

We prove Theorem~\ref{app-thm:analytic} for polynomials. Let $\sigma$ be a real polynomial of degree $r$. Affine functions have property \Hp, and they are excluded without biases. So we may assume that $r\geq2$. With biases we rescale the first layer and use induction on the depth. The powers are included, and this proves part (ii) of Theorem~\ref{app-m-thm:ext}. Without biases we use the leading part of $f_\theta(x)$ for large $x$, to which Proposition~\ref{app-m-prop:main} applies.

\subsection{Networks with biases}\label{app-bias-sec}

In this section all networks have biases, and $K$ is the generic dimension of the Lie algebra $\fL$ generated by the fields $X^i_x=\nabla_\theta f^i_\theta(x)$.

\begin{theorem}\label{app-bias-thm}
Let $d=(d_0,\ldots,d_h)$, $h\geq1$, be any architecture with biases, and let $\sigma$ be a polynomial of degree $r\geq2$. If $\sigma(z)=a\,(z-z_0)^r$, then $K=D-S$, and near a generic parameter every conservation law is a function of the $S$ laws $\Lambda_{\ell,k}$ of \eqref{app-eq:lawlist}. For every other $\sigma$ we have $K=D$, and every conservation law on a connected open set is constant.
\end{theorem}

We take small weights in the first layer and large inputs. Then the first layer moves fast and in all directions. The motions of the other parameters that are possible while the first layer returns to its position are given by a linear condition, which we solve.

\begin{lemma}[Fast and slow variables]\label{app-bias-lem:freeze}
Let $P_t(v,y)\in\R^m$ and $Q_t(v,y)\in\R^M$, $t\in\R$, be polynomials in $(v,y)\in\R^m\times\R^M$. For fixed $y$ let $\fL_y$ be the Lie algebra generated by the fields $(P_t(\cdot,y),Q_t(\cdot,y))$ on $\R^m\times\R^M$, which do not depend on the second coordinate. Assume that there are linear combinations $V_i=(\partial_{v_i},g_i)$, $1\leq i\leq m$, of words in these fields, whose coefficients are rational functions of $y$, with $g_i$ polynomial in $v$. Then for generic $y$:
\begin{runlist}{\textup{(\alph{runitem})}}
\item The space $E(y):=\{q\in\R^M:(0,q)\in\ev_v(\fL_y)\}$ does not depend on $v$.
\item If $\lambda\in\R^M$ is orthogonal to $E(y)$, then $\langle\lambda,Q_t\rangle=\sum_i(P_t)_i\langle\lambda,g_i\rangle$ for all $t$, and $\partial_{v_i}\langle\lambda,g_{j}\rangle=\partial_{v_{j}}\langle\lambda,g_i\rangle$ for all $i,j$.
\item Let $Y_1,\ldots,Y_s$ be smooth vector fields on an open subset of $\R^M$ with values $Y_l(y)\in E(y)$, and let the Lie algebra that they generate have dimension $\varrho$ at some point. Then for all small $\varepsilon>0$ the rank of the fields $(P_t,\varepsilon^2Q_t)$ on $\R^m\times\R^M$ is at least $m+\varrho$.
\end{runlist}
\end{lemma}

\begin{proof}
Let $(P_j,Q_j)$ be the words in the given fields for fixed $y$. They are polynomials in $(v,y)$. Put $q_j:=Q_j-\sum_i(P_j)_i\,g_i$. The values of $\fL_y$ at $v$ are spanned by those of the $V_i$ and of the vertical fields $(0,q_j)=(P_j,Q_j)-\sum_i(P_j)_iV_i$, so that $\{q:(0,q)\in\ev_v(\fL_y)\}$ is the span of the $q_j(v,y)$.

Let $\mathcal M$ be the set of all combinations of elements of $\fL_y$ whose coefficients are polynomials in $v$. By \eqref{app-m-eq:module} it is closed under brackets, and it has the same values as $\fL_y$. If $(0,q)\in\mathcal M$, then $[V_i,(0,q)]=(0,\partial_{v_i}q)\in\mathcal M$. So at every $v$ the values of $q_j$ and of all its derivatives lie in the span above, and by Taylor's formula so does $q_j(v',y)$ for every $v'$. This proves (a). For (b) note that $(0,q)\in\mathcal M$ implies $\langle\lambda,q\rangle=0$, and apply this to $(P_t,Q_t)-\sum_i(P_t)_iV_i$ and to $[V_i,V_j]=(0,\partial_{v_i}g_j-\partial_{v_j}g_i)$.

(c) The dimension is at least $\varrho$ on an open set. So we can choose $y_0$ such that $\varrho$ words in the $Y_l$ are independent at $y_0$, that $\dim E(y)$ is constant near $y_0$, and that the coefficients of the $V_i$ have no pole at $y_0$. Let $v_0\in\R^m$. Near $(v_0,y_0)$ some of the $q_j$ form a basis of $E(y)$, and $Y_l(y)=\sum_jf_{lj}(v,y)\,q_j(v,y)$ with smooth $f_{lj}$. For fields on $\R^m\times\R^M$ of the form $(A,\varepsilon^2B)$ and $(A',\varepsilon^2B')$ we have
\[
 [(A,\varepsilon^2B),(A',\varepsilon^2B')]=\bigl(D_vA'\,A-D_vA\,A'+O(\varepsilon^2),\ \varepsilon^2(D_vB'\,A-D_vB\,A'+O(\varepsilon^2))\bigr),
\]
where $O(\varepsilon^2)$ is $\varepsilon^2$ times a smooth function of $(v,y,\varepsilon)$. Hence the words in the fields $(P_t,\varepsilon^2Q_t)$ are $Z^\varepsilon_j=(P_j+O(\varepsilon^2),\varepsilon^2(Q_j+O(\varepsilon^2)))$, and the combinations of them that correspond to $V_i$ are $V^\varepsilon_i=(\partial_{v_i}+O(\varepsilon^2),\varepsilon^2(g_i+O(\varepsilon^2)))$. For small $\varepsilon$ the first components of the $V_i^\varepsilon$ are a basis of $\R^m$ near $(v_0,y_0)$. So there are coefficients $c^\varepsilon_{ji}$, smooth in $(v,y,\varepsilon)$ and equal to $(P_j)_i$ for $\varepsilon=0$, such that $Z^\varepsilon_j-\sum_ic^\varepsilon_{ji}V^\varepsilon_i=\varepsilon^2(0,q^\varepsilon_j)$, where $q^\varepsilon_j$ is smooth in $(v,y,\varepsilon)$ and $q^0_j=q_j$. For $\varepsilon\neq0$ the fields $Y^\varepsilon_l:=(0,\sum_jf_{lj}q^\varepsilon_j)$ are combinations of the $Z^\varepsilon_j$ with smooth coefficients. For $\varepsilon\to0$ the words in them converge at $(v_0,y_0)$ to those in the fields $(0,Y_l)$. So for small $\varepsilon$ there are $\varrho$ of them with independent values, all with first component zero. Together with $V^\varepsilon_1,\ldots,V^\varepsilon_m$ they give $m+\varrho$ independent values of the module of the fields $(P_t,\varepsilon^2Q_t)$ at $(v_0,y_0)$.
\end{proof}

\subsubsection*{Networks with one input and one output}
Let $f$ be such a network with $h$ layers, let $m:=d_1$, let $w,b\in\R^m$ be the weights and the biases of the first layer, and let $y$ be the vector of all parameters other than $w$. Then $f(x)=F(xw;y)$ with a polynomial $F(z;y)$, $z\in\R^m$. For $h=1$ this is $F(z;y)=z+b$. For $h\geq2$ we have $y=(b,\theta)$ and
\begin{equation}\label{app-bias-eq:tail}
  F(z;y)=G(A;\theta),\qquad A_i=\sigma(z_i+b_i)\quad(1\leq i\leq m),
\end{equation}
where $G$ is the network of the layers $2,\ldots,h$, with input $A\in\R^m$ and parameter $\theta$. In the coordinates $v=w/\varepsilon$ and with $x=t/\varepsilon$ the field $X_x$ is
\begin{equation}\label{app-bias-eq:fast}
  \varepsilon^{-2}\,(P_t,\varepsilon^2Q_t),\qquad P_t=t\,\nabla_zF(tv;y),\quad Q_t=\nabla_yF(tv;y).
\end{equation}

\begin{lemma}\label{app-bias-lem:krylov}
For the fields \eqref{app-bias-eq:fast} there are fields $V_i=(\partial_{v_i},g_i)$, $1\leq i\leq m$, as in Lemma~\ref{app-bias-lem:freeze}, with $g_i$ linear in $v$. Moreover $\nabla_zF(0;y)\neq0$ for generic $y$.
\end{lemma}

\begin{proof}
Put $\eta:=\nabla_zF(0;y)$ and $N:=\nabla_z^2F(0;y)$. The coefficients of $t$ and $t^2$ in $(P_t,Q_t)$ belong to $\fL_y$. They are $T_1:=(\eta,\nabla_y\langle\eta,v\rangle)$ and $T':=(Nv,\tfrac12\nabla_y\langle v,Nv\rangle)$. Put $T_{j+1}:=[T_j,T']$. By induction $T_j=(N^{j-1}\eta,Q)$ with $Q$ linear in $v$, since the second component of $T_{j+1}$ is the derivative of $\tfrac12\nabla_y\langle v,Nv\rangle$ in the direction $N^{j-1}\eta$ minus that of $Q$ in the direction $Nv$. The entries of $\eta$ and $N$ are polynomials in $y$. So it remains to show that $\eta,N\eta,\ldots,N^{m-1}\eta$ are independent for generic $y$, and one $y$ suffices for this.

For $h=1$ we have $\eta=1$. For $h\geq2$ let the first row of $W_2$ be $(\alpha_1,\ldots,\alpha_m)$ with distinct $\alpha_i>0$, let the first entry of $b_2$ be $s$, let $W_\ell$ for $\ell\geq3$ have the entry $1$ at the place $(1,1)$, and let all other parameters of the layers $2,\ldots,h$ be zero. Then
\begin{equation}\label{app-bias-eq:chain}
  G(A;\theta)=H(\alpha_1A_1+\cdots+\alpha_mA_m+s),
\end{equation}
where $H$ is a composition of $h-2$ copies of $\sigma$ and thus not constant. Let all $b_i$ be equal to a number $b_0$ with $\sigma'(b_0)\sigma''(b_0)\neq0$, and choose $s$ such that $H'\neq0$ at $z=0$. Then $\eta_i=H'\sigma'(b_0)\alpha_i$ and $N=\Delta+(H''/H'^2)\,\eta\eta^\top$ with $\Delta=H'\sigma''(b_0)\operatorname{diag}(\alpha_i)$. By induction on $j$ the spaces $\spn\{\eta,\ldots,N^j\eta\}$ and $\spn\{\eta,\ldots,\Delta^j\eta\}$ agree. The second one is $\R^m$ for $j=m-1$, because $\Delta$ has distinct eigenvalues and all $\eta_i$ are nonzero.
\end{proof}

So Lemma~\ref{app-bias-lem:freeze} applies to \eqref{app-bias-eq:fast}. We write $E_F(y)$ for the space in its part~(a). The rank of the fields $X_x$ does not depend on $\varepsilon$, and part~(c) gives
\begin{equation}\label{app-bias-eq:lower}
  K\geq m+\varrho,
\end{equation}
whenever finitely many smooth fields with values in $E_F$ generate a Lie algebra of dimension $\varrho$ at some point.

The next lemma is the first step of our plan. A vector orthogonal to $E_F$ involves the neuron $i$ of the first layer through one scalar $\mu_i$.

\begin{lemma}\label{app-bias-lem:E}
Let $h\geq2$, let $y=(b,\theta)$ be generic and let $\lambda=(\beta,\kappa)$ be orthogonal to $E_F(y)$. If $\sigma$ is not of the form $a(z-z_0)^r+c$, then $\beta=0$ and $\langle\kappa,\nabla_\theta G(A;\theta)\rangle=0$ for all $A\in\R^m$. If $\sigma(z)=az^r+c$, then there are numbers $\mu_1,\ldots,\mu_m$ with $\beta_i=\mu_ib_i$ and
\begin{equation}\label{app-bias-eq:E}
  r\sum_{i=1}^m\mu_i(A_i-c)\,\partial_{A_i}G(A;\theta)+\langle\kappa,\nabla_\theta G(A;\theta)\rangle=0\qquad\text{for all }A\in\R^m .
\end{equation}
\end{lemma}

\begin{proof}
By Lemma~\ref{app-bias-lem:krylov} and Lemma~\ref{app-bias-lem:freeze}(b) there is a symmetric matrix $M$ with $\langle\lambda,g_i(v)\rangle=-(Mv)_i$ and $\langle\lambda,Q_t\rangle=-\langle P_t,Mv\rangle$. For $t=1$, $v=z$ and with $G_i:=\partial_{A_i}G(A;\theta)$ the last equation reads
\begin{equation}\label{app-bias-eq:id}
  \sum_{i=1}^mG_i\,\sigma'(z_i+b_i)\bigl((Mz)_i+\beta_i\bigr)+\langle\kappa,\nabla_\theta G(A;\theta)\rangle=0\qquad\text{for all }z\in\R^m .
\end{equation}
As $A_i$ has degree $r$ in $z_i$, the ring $\R[z_1,\ldots,z_m]$ is a free module over $\R[A_1,\ldots,A_m]$ with the basis $z_1^{j_1}\cdots z_m^{j_m}$, $0\leq j_i<r$. We compare coefficients with respect to this basis. Let $a$ be the leading coefficient of $\sigma$ and let $i\neq j$. The coefficient of $z_i^{r-1}z_j$ in \eqref{app-bias-eq:id} is $ra\,M_{ij}G_i$ if $r\geq3$, and $2a\,M_{ij}(G_i+G_j)$ if $r=2$. For generic $\theta$ neither $G_i$ nor $G_i+G_j$ is the zero polynomial in $A$, since for the parameter in \eqref{app-bias-eq:chain} they are $\alpha_iH'$ and $(\alpha_i+\alpha_j)H'$. Hence $M_{ij}=0$, and $M$ is diagonal with entries $\mu_i$. Now
\[
  \sigma'(z_i+b_i)(\mu_iz_i+\beta_i)=r\mu_iA_i+\rho_i(z_i)
\]
with a polynomial $\rho_i$ of degree less than $r$, and the coefficients of $z_i,\ldots,z_i^{r-1}$ in \eqref{app-bias-eq:id} show that $\rho_i$ is constant.

If $\mu_i=0$, then $\beta_i\sigma'$ is constant, so $\beta_i=0$ and $\rho_i=0$. If $\mu_i\neq0$, put $z_0:=b_i-\beta_i/\mu_i$ and $c:=-\rho_i/(r\mu_i)$. Then $(u-z_0)\sigma'(u)=r(\sigma(u)-c)$, which means that $\sigma(u)=a(u-z_0)^r+c$. So if $\sigma$ is not of this form, then all $\mu_i$, $\beta_i$ and $\rho_i$ are zero, and \eqref{app-bias-eq:id} is the first claim for all $A$ in the image of $z\mapsto(\sigma(z_i+b_i))_i$. This image contains an open set, and the claim is polynomial in $A$, so it holds for all $A\in\R^m$. If $\sigma(z)=az^r+c$, then $z_0=0$, so $\beta_i=\mu_ib_i$ and $\rho_i=-r\mu_ic$ for all $i$, and \eqref{app-bias-eq:id} becomes \eqref{app-bias-eq:E} in the same way.
\end{proof}

\begin{proof}\textbf{of Theorem~\ref{app-bias-thm}}\enspace
The substitution of $b_{\ell,k}-z_0$ for the hidden biases $b_{\ell,k}$ is an isometry. So if $\sigma$ has the form $a(z-z_0)^r+c$, we may assume that $z_0=0$. We call $\sigma$ \emph{pure} if it has this form with $c=0$. In the pure case we have $K\leq D-S$ by Theorem~\ref{app-thm:H}. The statements on conservation laws follow from the values of $K$ by Theorem~\ref{app-thm:MGP}. It remains to prove $K\geq D-S$ in the pure case and $K\geq D$ otherwise.

\emph{Reduction to one input and one output.} Assume that this holds for all networks with $h$ layers, one input and one output. Let $f$ be any network with $h$ layers, let $\theta$ be generic and let $\xi$ be orthogonal to $\ev_\theta(\fL)$. For an input $i$ and an output $j$ the fields $X^j_x$ with $x\in\R e_i$ are, up to zero components, the fields of a subnetwork with one input and one output, in which the other parameters do not occur. So the part $\xi'$ of $\xi$ in the parameters of the subnetwork is orthogonal to the values of its Lie algebra. If $\sigma$ is not pure, then $\xi'=0$ for all these subnetworks, and $\xi=0$. If $\sigma$ is pure, then $\xi'=\sum c'_{\ell,k}\nabla\Lambda'_{\ell,k}$ with the laws $\Lambda'_{\ell,k}$ of the subnetwork. The bias $b_{\ell,k}$ occurs in the law of the neuron $(\ell,k)$ only, so $c'_{\ell,k}=\xi_{b_{\ell,k}}/b_{\ell,k}$ is the same number $c_{\ell,k}$ for all subnetworks. Every parameter belongs to such a subnetwork, so $\xi=\sum c_{\ell,k}\nabla\Lambda_{\ell,k}$. This proves the claim for $f$.

\emph{Induction.} Let now $f$ have one input and one output, with $m$, $F$ and $y$ as above. If $\sigma$ is not pure, we prove more, namely that
\begin{equation}\label{app-bias-eq:claim}
\begin{minipage}{0.8\textwidth}
finitely many smooth fields with values in $E_F$ generate a Lie algebra of dimension $\dim y$ at some point.
\end{minipage}
\end{equation}
By \eqref{app-bias-eq:lower} this implies $K\geq m+\dim y=D$. For $h=1$ we have $y=b\in\R$ and $(P_0,Q_0)=(0,1)$. So $E_F=\R$, which gives \eqref{app-bias-eq:claim} and $K=D=2$, and there are no hidden neurons. Let $h\geq2$ and assume that the theorem and \eqref{app-bias-eq:claim} hold for networks with $h-1$ layers. In particular the theorem gives the rank $K_G$ of the network $G$ in \eqref{app-bias-eq:tail}. Let $D_G:=\dim\theta$, so that $\dim y=m+D_G$ and $D=2m+D_G$.

If $\sigma$ is not of the form $az^r+c$, then by Lemma~\ref{app-bias-lem:E} the constant fields $\partial_{b_i}$ and the fields $\nabla_\theta G(A;\theta)$, $A\in\R^m$, have values in $E_F$. They generate a Lie algebra of rank $m+K_G=m+D_G$, and \eqref{app-bias-eq:claim} holds.

Let $\sigma(z)=az^r+c$. By Lemma~\ref{app-bias-lem:E} the fields
\begin{equation}\label{app-bias-eq:Y}
  \dot\theta=\nabla_\theta G(A;\theta),\qquad \dot b_i=\frac{r(A_i-c)\,\partial_{A_i}G(A;\theta)}{b_i}\quad(1\leq i\leq m),\qquad A\in\R^m,
\end{equation}
have values in $E_F$, since their inner product with $\lambda=(\beta,\kappa)$ is the left side of \eqref{app-bias-eq:E}. If $c=0$, we project to $\theta$ and see that they generate a Lie algebra of rank at least $K_G=D_G-(S-m)$. So $K\geq m+D_G-(S-m)=D-S$ by \eqref{app-bias-eq:lower}.

Let $c\neq0$. We prove \eqref{app-bias-eq:claim} by showing that the fields \eqref{app-bias-eq:Y} generate the full rank $m+D_G$. The network of the layers $2,\ldots,h$ with one input has the function $F'(xw';y')$, where $w'\in\R^{d_2}$ and $y'$ is the vector of all parameters of $G$ other than $W_2$. So $G(A;\theta)=F'(W_2A;y')$. Let $w_i$ be the column $i$ of $W_2$. Then $\nabla_{w_i}G=A_i\nabla_{z'}F'$ and $\partial_{A_i}G=\langle w_i,\nabla_{z'}F'\rangle=\langle w_i,\nabla_{b_2}F'\rangle$, where the derivatives of $F'$ are taken at $(W_2A;y')$. We replace $b_i$ by the coordinate $\tau_i:=\tfrac12b_i^2-\tfrac r2\lVert w_i\rVert^2$, for which \eqref{app-bias-eq:Y} gives
\[
  \dot\tau_i=r(A_i-c)\,\partial_{A_i}G-rA_i\,\partial_{A_i}G=-rc\,\langle w_i,\nabla_{z'}F'\rangle=-rc\,\langle w_i,\dot b_2\rangle ,
\]
because $\langle w_i,\nabla_{w_i}G\rangle=A_i\,\partial_{A_i}G$.

Fix $i$ and use only the fields with $A=xe_i$, $x\in\R$, where $e_i$ is a unit vector. They fix the columns $w_j$ with $j\neq i$, and hence also the functions $\tau_j+rc\langle w_j,b_2\rangle$. The other coordinates move by
\begin{equation}\label{app-bias-eq:s}
  \dot w_i=x\nabla_{z'}F'(xw_i;y'),\quad \dot y'=\nabla_{y'}F'(xw_i;y'),\quad \dot\tau_i=-rc\,\langle w_i,\nabla_{z'}F'(xw_i;y')\rangle .
\end{equation}
These fields are polynomial, and they depend on $(w_i,y')$ only. We claim that they generate the full rank on the space of $(w_i,y',\tau_i)$. Then the values of their Lie algebra are the whole space at every point for which $(w_i,y')$ lies outside a proper algebraic subset. We choose a point with $b_i\neq0$ and such a pair $(w_i,y')$ for every $i$. At this point the values of the Lie algebra of \eqref{app-bias-eq:Y} contain the directions of $w_i$ and $\tau_i$ for every $i$, since for $j\neq i$ the component $\dot\tau_j=-rc\langle w_j,\dot b_2\rangle$ is zero if $\dot y'=0$. Modulo these vectors they contain the directions of $y'$. So the rank is $m+D_G$.

For the claim put $w_i=\varepsilon v$, $x=t/\varepsilon$ and $\tau_i=\varepsilon s$. The fields \eqref{app-bias-eq:s} become $\varepsilon^{-2}(P_t,\varepsilon^2Q_t)$ with
\[
  P_t=t\,\nabla_{z'}F'(tv;y'),\qquad Q_t=\bigl(\nabla_{y'}F'(tv;y'),\ -rc\,\langle v,\nabla_{z'}F'(tv;y')\rangle\bigr),
\]
where the components of $Q_t$ are $\dot y'$ and $\dot s$. Up to the additional component $\dot s$, these are the fields \eqref{app-bias-eq:fast} of $F'$. We form the same combinations of brackets as in the proof of Lemma~\ref{app-bias-lem:krylov} for $F'$. Their first components are again the $\partial_{v_k}$, because these do not involve $Q_t$, and their components $\dot s$ are polynomials in $v$. So Lemma~\ref{app-bias-lem:freeze} applies with $(y',s)$ in place of $y$. Let $E'(y')$ be the space in its part~(a). As $P_0=0$, it contains $Q_0=(\nabla_{y'}F'(0;y'),-rc\langle v,\nabla_{z'}F'(0;y')\rangle)$ for every $v$. Since $\nabla_{z'}F'(0;y')\neq0$ and $c\neq0$, the difference of two such vectors shows that $(0,1)\in E'(y')$. The projection of $E'(y')$ to the first component is $E_{F'}(y')$, and thus $E'(y')=E_{F'}(y')\times\R$. By \eqref{app-bias-eq:claim} for $h-1$ layers there are smooth fields with values in $E'$ that generate a Lie algebra of dimension $\dim y'+1$ at some point. Lemma~\ref{app-bias-lem:freeze}(c) proves the claim, and with it the theorem.
\end{proof}

\subsection{Networks without biases}\label{pt-sec}

Now let $\sigma(z)=\sum_{i\leq r}\sigma_iz^i$ be a polynomial of degree $r\geq2$ that is not a monomial, and let $p<r$ be the second largest exponent with $\sigma_p\neq0$. We put $e=r-p$. In this section there are no biases. We show that every law on a connected open set is constant. As in Section~\ref{app-sec:laws} it suffices to treat networks with $d_0=d_h=1$.

\subsubsection*{The leading part}
We put $\delta=1/x$ and expand $f_\theta(x)$ for large $x$. In the layers $\ell\geq2$ the terms of $\sigma$ of degree less than $r$ change the activations by a relative error $O(\delta^{er^{\ell-1}})$. Hence, up to a nonzero constant factor,
\begin{equation}\label{pt-top}
 x^{-r^{h-1}}f_\theta(x)\equiv\hat f_\theta(\delta)\pmod{\delta^{re}},
\end{equation}
where $\hat f_\theta\in\R[\delta]/(\delta^{re})$ is the function of case (S) in Section~\ref{app-sec:cases}. So every law of the network is a law of the coefficient fields of $\hat f_\theta$. For the hidden neurons in the layers $\ell\geq2$ let $\Lambda_{\ell,k}=\frac12\lVert W_\ell[k,:\,]\rVert^2-\frac r2\lVert W_{\ell+1}[\,:\,,k]\rVert^2$ and $\zeta_{\ell,k}=\nabla\Lambda_{\ell,k}$. If $d_1,\ldots,d_{h-2}\geq2$, then by Proposition~\ref{app-m-prop:main} every law near a generic parameter is a function of the $\Lambda_{\ell,k}$. This is the first step of our plan. For the second step we use the polynomial
\[
  \Delta(z)=z\,\sigma'(z)-r\,\sigma(z),
\]
which has degree $p$ and the leading coefficient $(p-r)\sigma_p$. This is the defect in \eqref{eq:defect} for the triple $(1,0,r)$, so
\begin{equation}\label{pt-defect}
 \langle\zeta_{\ell,k},\nabla_\theta f_\theta(x)\rangle=\frac{\partial f_\theta}{\partial a^\ell_k}(x)\,\Delta\bigl(u^\ell_k(x)\bigr).
\end{equation}

\begin{lemma}\label{pt-insert}
Let $d_0=d_h=1$ and $d_1,\ldots,d_{h-2}\geq2$. On an open set of parameters let $\eta$ and $t_{\ell,k}$, $2\leq\ell\leq h-1$, be continuous functions such that the $t_{\ell,k}$ are functions of the $\Lambda_{i,j}$ with $2\leq i\leq h-1$, and such that
\[
 \sum_{\ell,k}t_{\ell,k}\,\frac{\partial f_\theta}{\partial a^\ell_k}(x)\,\Delta\bigl(u^\ell_k(x)\bigr)=\eta\qquad\text{for all }x .
\]
If $\eta=0$ or $p\geq1$, then all $t_{\ell,k}$ vanish.
\end{lemma}

\begin{proof}
The terms of layer $\ell$ have degree at most $r^{h-1}-e\,r^{\ell-1}$ in $x$. This number decreases strictly with $\ell$, and it is positive if $p\geq1$. Suppose that not all $t_{\ell,k}$ vanish identically. Let $\ell$ be the smallest layer with a nonzero $t_{\ell,k}$, write $t_k=t_{\ell,k}$, and consider a generic $\theta$ at which one of the $t_k$ is not zero. Let $\tau=(W_{\ell+1},\ldots,W_h)$, and let $G_\tau(a)$ be the output of the layers above $\ell$ with the activation $z^r$, as a function of the activations $a\in\R^{d_\ell}$ of layer $\ell$. The coefficient of $x^{r^{h-1}-er^{\ell-1}}$ gives
\begin{equation}\label{pt-iso}
 \sum_kt_k\,\frac{\partial G_\tau}{\partial a_k}(u^r)\,u_k^p=0,\qquad u=u^\ell_0,
\end{equation}
where $u^r$ is the entrywise power and $u^\ell_0$ is as in Lemma~\ref{app-m-lem:free}. Write $\theta=(\vartheta,\tau)$ with $\vartheta=(W_1,\ldots,W_\ell)$. We show that \eqref{pt-iso} holds with the same numbers $t_k$ for all $u$ and all $\tau$.

The functions $\Lambda_{i,j}$ with $i>\ell$ depend on $\tau$ only. For fixed $\tau$ consider the map $\vartheta\mapsto\bigl(u^\ell_0,(\Lambda_{i,j})_{2\leq i\leq\ell}\bigr)$. Its differential at $\theta$ is onto. Indeed, the differentials of the $\Lambda_{i,j}$ in the variables $\vartheta$ are linearly independent, as in the proof of Theorem~\ref{app-thm:H}(iii), and by Lemma~\ref{app-m-lem:free} the vector $u^\ell_0$ moves in every direction while all $\Lambda_{i,j}$ and $\tau$ are fixed. That lemma applies in case (S), where it has no condition on the first layer. By the implicit function theorem, for all $u'$ near $u$ and $\tau'$ near $\tau$ there is $\vartheta'$ near $\vartheta$ such that $u^\ell_0=u'$ at $(\vartheta',\tau')$ and the $\Lambda_{i,j}$ with $2\leq i\leq\ell$ have the same values at $(\vartheta',\tau')$ as at $\theta$. If the $\Lambda_{i,j}$ with $i>\ell$ also have the same values at $\tau'$ as at $\tau$, then the $t_k$ are the same at $(\vartheta',\tau')$ as at $\theta$, and \eqref{pt-iso} holds for $(u',\tau')$. As \eqref{pt-iso} is a polynomial in $u$, it then holds for this $\tau'$ and all $u\in\R^{d_\ell}$.

It remains to remove the condition on $\tau'$. For a neuron of a layer above $\ell$ we may multiply its row by $\varrho>0$ and its column by $\varrho^{-r}$ without changing $G_\tau$. So \eqref{pt-iso} remains valid under these rescalings of $\tau$ with the same $t_k$. The tangent vectors of the rescalings at $\tau$ are the gradients of the functions $\Lambda_{i,j}$ with $i>\ell$. They are linearly independent, since no row of $W_{\ell+1},\ldots,W_{h-1}$ is zero. Therefore every $\tau''$ near $\tau$ is a rescaling of some $\tau'$ near $\tau$ at which these functions have the same values as at $\tau$. So \eqref{pt-iso} holds with the same $t_k$ for all $\tau''$ near $\tau$ and all $u$, and then for all $\tau''$, since it is polynomial.

For fixed $k$ choose $\tau$ such that $G_\tau(a)=a_k^M$ with $M=r^{h-1-\ell}$, by keeping one neuron in each higher layer. Then \eqref{pt-iso} is $t_kMu_k^{r(M-1)+p}=0$. So $t_k=0$ for all $k$, a contradiction.
\end{proof}

\begin{proof}\textbf{of Theorem~\ref{app-thm:analytic} for polynomials without biases}\enspace
We use induction on $h$, with $d_0=d_h=1$. It suffices to show that the laws $H$ on small open sets of generic parameters have zero gradient. For $h=1$ this holds because $f_\theta(x)=W_1x$.

\par\textbf{No inner layer of width one.}\enspace
Let $h\geq2$ and $d_1,\ldots,d_{h-2}\geq2$. We have seen that $H$ is a function of the $\Lambda_{\ell,k}$. So $\nabla H=\sum t_{\ell,k}\,\zeta_{\ell,k}$ with functions $t_{\ell,k}$ of the $\Lambda_{i,j}$. By \eqref{pt-defect} and Lemma~\ref{pt-insert} with $\eta=0$ we get $\nabla H=0$.

\par\textbf{Splitting at a layer of width one.}\enspace
Otherwise let $\ell_1\in\{1,\ldots,h-2\}$ be the smallest index with $d_{\ell_1}=1$. Write $\theta=(\vartheta,s)$ with $\vartheta=(W_1,\ldots,W_{\ell_1})$. Let $z=z_\vartheta(x)=u^{\ell_1}$, a polynomial of degree $r^{\ell_1-1}$ in $x$, and let $F(\,\cdot\,;s)$ be the network of depth $h-\ell_1$ with scalar input and parameters $s$. Then $f_\theta(x)=F(\sigma(z_\vartheta(x));s)$. Put $\pi=\nabla_\vartheta H$ and $\nu=\nabla_sH$. The equation of the law is
\[
 F'(\sigma(z);s)\,\sigma'(z)\,\langle\pi,\nabla_\vartheta z_\vartheta(x)\rangle+\langle\nu,\nabla_sF(\sigma(z);s)\rangle=0,\qquad z=z_\vartheta(x).
\]
We consider only generic $\theta$, for which $z_\vartheta(x)$ is not constant in $x$ and $F'(\sigma(z);s)\,\sigma'(z)$ is not the zero polynomial in $z$. Thus the polynomial $\langle\pi,\nabla_\vartheta z_\vartheta(x)\rangle$ is a rational function of $z_\vartheta(x)$. This function has no poles, since $z_\vartheta\colon\C\to\C$ is onto. The degree in $x$ is at most $r^{\ell_1-1}$, so $\langle\pi,\nabla_\vartheta z_\vartheta(x)\rangle=\alpha+\beta z_\vartheta(x)$ with numbers $\alpha,\beta$ that depend on $\theta$. Now $(\alpha+\beta z)\sigma'(z)$ is a rational function of $\sigma(z)$. For the same reasons it equals $\gamma\sigma(z)+\gamma'$. The set of all $\theta$ with $\langle\pi,\nabla_\vartheta z_\vartheta(x)\rangle\neq0$ for some $x$ is open. If it is empty, then $H(\,\cdot\,,s)$ is a law of the network with output $z_\vartheta(x)$, which has depth $\ell_1<h$, and $H(\vartheta,\,\cdot\,)$ is a law of $F$. By induction $\pi=0$ and $\nu=0$. It remains to show that the set is empty.

Suppose that it is not empty, and consider only $\theta$ in this set. Then $(\alpha,\beta)\neq0$, and even $\beta\neq0$, since $\alpha\sigma'=\gamma\sigma+\gamma'$ is impossible for $\alpha\neq0$ and $r\geq2$. Comparing coefficients in $(\alpha+\beta z)\sigma'=\gamma\sigma+\gamma'$ gives $\gamma=r\beta$ and $\sigma(z)=a(z-z_0)^r+c$ with $z_0=-\alpha/\beta$. Hence
\begin{equation}\label{pt-ab}
 \langle\pi,\nabla_\vartheta z_\vartheta(x)\rangle=\beta\,(z_\vartheta(x)-z_0),\qquad
 \langle\nu,\nabla_sF(\xi;s)\rangle=-r\beta\,(\xi-c)\,F'(\xi;s).
\end{equation}

Let $z_0=0$. Then $c\neq0$, since $\sigma$ is not a monomial. As $\ell_1+1\leq h-1$, the function $F(\xi;s)$ is a polynomial in $\xi^r$, of degree $M=r^{h-1-\ell_1}\geq r$ in $\xi$. The coefficient of $\xi^{M-1}$ in the second equation is zero on the left side and a nonzero multiple of $\beta c$ on the right side, a contradiction.

Let $z_0\neq0$. If $\ell_1=1$, then $z_\vartheta(x)=W_1x$, and $x=0$ in the first equation gives $\beta z_0=0$. Let $\ell_1\geq2$. Now $p=r-1\geq1$ and $e=1$. We remove the factor $\sigma(z_\vartheta)$ between the two parts of the network by moving $s$ together with $\lVert W_{\ell_1}\rVert^2$. Fix $\theta_0=(\vartheta_0,s_0)$ with generic $\vartheta_0$, and a number $\xi_1\neq c$ with $F'(\xi_1;s_0)\neq0$. Let $s(\mu)$ be the integral curve with $s(0)=s_0$ of the field
\[
  w(s)=\frac{\nabla_sF(\xi_1;s)}{r\,(\xi_1-c)\,F'(\xi_1;s)}.
\]
The second equation of \eqref{pt-ab} at $\xi=\xi_1$ gives $\langle\nu,w(s)\rangle=-\beta$. So the function
\[
  J(\vartheta)=H\bigl(\vartheta,s(\mu(\vartheta))\bigr),\qquad \mu(\vartheta)=\tfrac12\lVert W_{\ell_1}\rVert^2-\tfrac12\lVert W_{\ell_1}(\vartheta_0)\rVert^2,
\]
which is defined near $\vartheta_0$, has the gradient $\pi-\beta\,W_{\ell_1}$, where $\pi$ and $\beta$ are taken at $(\vartheta,s(\mu(\vartheta)))$. Since $z_\vartheta$ is linear in $W_{\ell_1}$, the first equation of \eqref{pt-ab} gives
\begin{equation}\label{pt-K}
  \langle\nabla J,\nabla_\vartheta z_\vartheta(x)\rangle=\beta\,(z_\vartheta(x)-z_0)-\beta\,z_\vartheta(x)=-\beta z_0\qquad\text{for all }x .
\end{equation}
Let $\hat z_\vartheta\in\R[\delta]/(\delta^r)$ be the leading part \eqref{pt-top} of $z_\vartheta$. Its coefficients belong to the powers $x^{r^{\ell_1-1}-j}$ with $0\leq j<r$, which are not constant because $\ell_1\geq2$. So by \eqref{pt-K}, $J$ is a law of the coefficient fields of $\hat z_\vartheta$. By Proposition~\ref{app-m-prop:main}, $\nabla J=\sum t_{\ell,k}\,\zeta_{\ell,k}$ near $\vartheta_0$, where the sum is over the neurons of the layers $2,\ldots,\ell_1-1$ and the $t_{\ell,k}$ are functions of the $\Lambda_{\ell,k}$ of these neurons. We insert this into \eqref{pt-K} and use \eqref{pt-defect} for $z_\vartheta$. Since $p\geq1$, Lemma~\ref{pt-insert} for the network with output $z_\vartheta$ gives $t_{\ell,k}=0$ for all $\ell,k$. So $\beta z_0=0$, a contradiction. This completes the proof of Theorem~\ref{app-thm:analytic}.
\end{proof}

\section{Recurrent, Convolutional, and Composite Networks}\label{sec:appendix-arch}

We prove the results of Sections~\ref{sec:other} and~\ref{sec:extensions} on networks that are not fully connected. Section~\ref{arch-sec:shared} computes the derivative of a network function along the generator of a hidden unit that is used at several places. This gives all neuron laws and the drift formula at once. Sections~\ref{arch-sec:rnn} and~\ref{arch-sec:cnn} prove completeness for one recurrent layer and for deep convolutional networks by reduction to fully connected networks. Section~\ref{arch-sec:glue} treats compositions of different blocks, and Section~\ref{app-sec:finite} finite training sets. The definition of a conservation law is~\eqref{eq:law}, with the parameters and the inputs of the respective network.

\subsection{Units with shared weights and the drift formula}\label{arch-sec:shared}

A hidden \emph{unit} $v$ has incoming weights $w_v$, a bias $b_v$, and outgoing weights $a_v$, and it is evaluated at finitely many places $s$. At each place its pre-activation is $u_v(s)=\langle w_v,y_v(s)\rangle+b_v$, where the vector $y_v(s)$ does not contain $w_v$, $b_v$, or $a_v$ except through the activations of other places or units. The activation $\sigma(u_v(s))$ enters all later computations linearly, multiplied by entries of $a_v$, and each entry of $a_v$ is used only in this way. A neuron of a fully connected network has one place. The places of a channel of a convolutional network are the positions, $w_v$ is the kernel into the channel, and $a_v$ is the kernel out of it. Fixed linear operations that act on each channel separately, such as striding, average pooling, and padding with zeros, are allowed between $\sigma(u_v)$ and the multiplication with $a_v$. The places of a hidden unit of a recurrent layer are the times $t$. Its incoming weights are a row of $W$ and a row of $U$, and its outgoing weights are a column of $W$ and a column of $V$.

Let $(p,q)\neq(0,0)$ and $r$ be real numbers and let
\[
  \Lambda_v=\tfrac p2\bigl(\norm{w_v}^2+b_v^2\bigr)+q\,b_v-\tfrac r2\norm{a_v}^2,\qquad \zeta_v=\nabla\Lambda_v,\qquad \Delta(z)=(pz+q)\sigma'(z)-r\sigma(z).
\]
In a recurrent layer, the weight from a unit to itself is an entry of $w_v$ and of $a_v$, and it occurs in both norms.

\begin{lemma}\label{arch-lem:shared}
Let $\sigma$ be $C^1$ and let $g$ be a $C^1$ function of the outputs of the network. Then
\[
  \langle\zeta_v,\nabla_\theta g\rangle=\sum_s\frac{\partial g}{\partial\sigma(u_v(s))}\,\Delta\bigl(u_v(s)\bigr),
\]
where the partial derivative is the total derivative with respect to the activation of $v$ at the place $s$, including its effect on all later computations. The same holds without biases if $q=0$.
\end{lemma}

\begin{proof}
By the chain rule, the derivative of $g$ along $\zeta_v$ is the sum of the contributions of all places at which a changed parameter is used. As an incoming parameter of $v$ at the place $s$, the changes $pw_v$ and $pb_v+q$ alter $u_v(s)$ by $pu_v(s)+q$ when $y_v(s)$ is fixed. The contribution is $\frac{\partial g}{\partial\sigma(u_v(s))}\,\sigma'(u_v(s))\,(pu_v(s)+q)$. As outgoing weights, the entries of $a_v$ change by $-ra_v$. Since they multiply $\sigma(u_v(s))$ and occur only in such products, this has the same effect as changing $\sigma(u_v(s))$ by $-r\sigma(u_v(s))$ in these products, and it contributes $-r\,\sigma(u_v(s))\,\frac{\partial g}{\partial\sigma(u_v(s))}$ for each $s$. An entry that is both incoming and outgoing contributes in both ways.
\end{proof}

If $\sigma$ has property~\Hp{} with the triple $(p,q,r)$, then $\Delta=0$, and $\Lambda_v$ is a conservation law for every network with units of this kind. This contains Proposition~\ref{thm:H} and the laws in Theorems~\ref{thm:recurrent} and~\ref{thm:conv}. In the other cases we obtain the drift.

\begin{proof}\textbf{of Proposition~\ref{prop:drift}}\enspace
Apply Lemma~\ref{arch-lem:shared} to the loss $L$ in place of $g$. Along gradient flow, $\frac{d}{dt}\Lambda_v=-\langle\zeta_v,\nabla L\rangle$, which is~\eqref{eq:drift}. For the softplus function $\sigma_\beta(z)=\beta^{-1}\log(1+e^{\beta z})$ put $\varsigma=\sigma_\beta'(z)=1/(1+e^{-\beta z})\in(0,1)$. Then $\beta z=\log\varsigma-\log(1-\varsigma)$ and $\log(1+e^{\beta z})=-\log(1-\varsigma)$, so
\[
  \Delta(z)=z\varsigma-\sigma_\beta(z)=\frac1\beta\bigl(\varsigma\log\varsigma+(1-\varsigma)\log(1-\varsigma)\bigr).
\]
The bracket is the negative entropy of a Bernoulli variable with mean $\varsigma$ and lies in $[-\log2,0)$. This gives $\lvert\Delta\rvert\leq(\log2)/\beta$, and~\eqref{eq:softplus} follows by integration.
\end{proof}

For the triple $(1,0,1)$, the defects of GELU and SiLU are $z^2\varphi(z)$ with the standard normal density $\varphi$ and $z^2\varsigma(1-\varsigma)$ with the sigmoid $\varsigma=\varsigma(z)$. Their maxima are $\sqrt{2/\pi}\,e^{-1}\approx0.294$ and approximately $0.439$. For the rescaled functions $\beta^{-1}\sigma(\beta z)$ and the same triple the defect is $\beta^{-1}\Delta(\beta z)$, and the maxima are divided by $\beta$.

\subsection{One recurrent layer}\label{arch-sec:rnn}

\begin{proof}\textbf{of Theorem~\ref{thm:recurrent}}\enspace
Write $\eta=(U,b,V,c)$, let $u_t$ be the pre-activation at time $t$, and let $m$ be the number of hidden units. Without biases omit $b$ and $c$. The functions~\eqref{eq:rnnlaw} are laws by Lemma~\ref{arch-lem:shared}. They are independent if every column $V_{:,k}$ is nonzero, because $\zeta_k=\nabla\Lambda_k$ is the only generator with entries at $V_{:,k}$, namely $-rV_{:,k}$.

\emph{The first output.}
Let $H$ be a conservation law on a connected open set. The output $y_1=V\sigma(Ux_1+b)+c$ does not involve $W$. It is a fully connected network with one hidden layer and the parameters $\eta$. For fixed $W$, the function $H$ is a law of this network. If $\sigma$ does not satisfy~\Hp{} (or~\Hz{} without biases), then $H$ depends only on $W$ by Theorem~\ref{app-thm:analytic}. Otherwise the neuron laws $L_1,\ldots,L_m$ of this network are complete near a generic parameter, by Theorem~\ref{thm:complete} and, without biases, by Theorem~\ref{thm:monomial} for $d\geq2$. In both cases, near a generic parameter,
\[
  H=G(L_1,\ldots,L_m,W)
\]
with a $C^1$ function $G$, which does not depend on the $L_k$ in the first case. The $\eta$-part of $\zeta_k$ is $\nabla_\eta L_k$. With $g_k=\partial G/\partial L_k$ we therefore have
\begin{equation}\label{arch-eq:M}
  \nabla H=\sum_kg_k\,\zeta_k+(0,M),
\end{equation}
where $(0,M)$ has entries only at $W$, and the $m\times m$ matrix $M$ depends only on $L_1,\ldots,L_m$ and $W$. If~\Hp{} fails, then all $g_k$ vanish.

\emph{The second output.}
The vector $\nabla H$ is orthogonal to all gradients of $y_2$, and so are the $\zeta_k$ if they occur in~\eqref{arch-eq:M}. Hence the change $M$ of $W$ does not alter $y_2$ to first order. With $h_1=\sigma(Ux_1+b)$ this reads
\[
  \sum_kV_{ik}\,\sigma'(u_{2,k})\,(Mh_1)_k=0\qquad\text{for all }i,x_1,x_2 .
\]
Take $x_1=x_2=x\neq0$ and fix $k$. We perturb the row $(U_{k,:},b_k)$ and the column $V_{:,k}$ such that $U_{k,:}x+b_k$ and $L_k$ stay fixed and $V_{:,k}$ is multiplied by a factor. This is possible as in the proof of Proposition~\ref{prop:onelayer}, because $\tfrac p2(\norm{U_{k,:}}^2+b_k^2)+qb_k$ is not constant on the hyperplane of all rows with the given value $U_{k,:}x+b_k$. Without biases this uses $d\geq2$. If~\Hp{} fails, then $H$ does not depend on $L_k$, and we rescale $V_{:,k}$ alone. The vectors $h_1$ and $u_2=Wh_1+Ux+b$ and the matrix $M$ do not change, and only the $k$-th term of the sum does. So $V_{ik}\,\sigma'(u_{2,k})\,(Mh_1)_k=0$ for every $k$ and $i$. Since $\sigma'$ has isolated zeros, $(Mh_1)_k=0$ for a dense set of parameters, and by continuity for all parameters considered.

\emph{Conclusion.}
Fix $L_1,\ldots,L_m$ and $W$, and thereby $M$. The parameters $(U,b)$ can still move in an open set if $V$ is adapted. The numbers $U_{k,:}x+b_k$ then vary independently in intervals. Since $\sigma$ is analytic and not affine, it is not constant on any interval, so the vectors $h_1=\sigma(Ux+b)$ affinely span $\R^m$. Therefore $M=0$. By~\eqref{arch-eq:M}, the gradient of $H$ is a combination of $\zeta_1,\ldots,\zeta_m$ at generic parameters. If~\Hp{} fails, then $\nabla H=0$ on a dense set and $H$ is constant. If~\Hp{} holds, then the laws $\Lambda_k$ are complete by the argument in the proof of Theorem~\ref{app-thm:M}.
\end{proof}

For $d=1$ without biases, the proof shows that there is no nonconstant law if~\Hz{} fails. For monomials it breaks down at the first output, which has additional laws by Theorem~\ref{thm:monomial}.

\subsection{Deep convolutional networks}\label{arch-sec:cnn}

We fix the notation for Theorem~\ref{thm:conv}. Positions are vectors $\pi$ of nonnegative integers, with one entry for each spatial dimension. Layer $\ell$ has $d_\ell$ channels, a stride $\rho_\ell\geq1$ that is the same in all spatial dimensions, and a finite window $J_\ell$ of offsets, which are vectors of nonnegative integers and include $0$. Since there is no padding, a kernel whose window is a box takes this form after a shift of the positions, also if it is usually centered at~$0$. For $1\leq\ell<h$,
\[
  u^\ell_c(\pi)=b^\ell_c+\sum_{c'}\sum_{j\in J_\ell}K^\ell_{cc'}[j]\,a^{\ell-1}_{c'}(\rho_\ell\pi+j),\qquad a^\ell_c=\sigma(u^\ell_c),\quad a^0=x,
\]
at all positions $\pi$ for which the window fits into the preceding layer. The positions of the input form a finite box, every layer has at least one position, and all channel numbers are positive. The output is either $f_i=c_i+\sum_{c,\pi}V_{ic}(\pi)\,a^{h-1}_c(\pi)$ with separate weights for every position, or the same expression with $V_{ic}(\pi)=V_{ic}$ (global pooling, up to a constant factor).

\begin{proof}\textbf{of Theorem~\ref{thm:conv}}\enspace
Part~(a) follows from Lemma~\ref{arch-lem:shared}. The laws are independent if all outgoing kernels are nonzero and, for $p\neq0$, all incoming kernels as well, by the argument of Proposition~\ref{thm:H}.

For~(b) and~(c) we compare the network with the fully connected network $\hat f$ that has the widths $(d_0,\ldots,d_{h-1},d_h)$, where $d_h$ is the number of outputs. In case~(b), there is a parameter of $\hat f$ with nonzero weights and all biases equal to zero at which the tangent kernel of $\hat f$, as a network with biases, vanishes. In case~(c) there is such a parameter at which this kernel is spanned by the $S$ generators. For nonrational $\sigma$ both statements are part of the proof of Theorem~\ref{thm:kernel}. For rational $\sigma$, the proof of Theorem~\ref{app-thm:kernel}\textup{(d)} gives such a parameter for scalar input and scalar output. Among the parameters with zero biases, the kernel of the network with biases then vanishes at generic weights. For a general network $\hat f$, one input coordinate and one output define a scalar network, every parameter belongs to one of these finitely many networks, and generic weights satisfy the condition for all of them. Write $\hat u^\ell_c$ for the pre-activations of $\hat f$ at this parameter.

\emph{Choice of the parameter.}
Let $\theta$ be the parameter of the convolutional network for which $K^\ell[0]$ are the weight matrices of $\hat f$, all $K^\ell[j]$ with $j\neq0$ and all biases are zero, and $V(\pi)$ is the last weight matrix of $\hat f$ for every $\pi$. With $\rho=\rho_1\cdots\rho_\ell$ we have $u^\ell_c(\pi)=\hat u^\ell_c(x(\rho\pi))$, so the units at different positions read different entries of the input.

\emph{The position $0$.}
Let $\dot\theta\in\NN(\theta)$ and let a dot denote first-order changes along $\dot\theta$. We fix the inputs at all positions except $0$ and regard all functions as functions of $x(0)$. Since $\rho_\ell\pi+j=0$ only for $\pi=0$ and $j=0$, neither $u^\ell(\pi)$ nor $\dot u^\ell(\pi)$ depends on $x(0)$ if $\pi\neq0$. At the position $0$ we obtain
\begin{equation}\label{arch-eq:conv}
  \dot u^\ell_c(0)=\beta^\ell_c+\sum_{c'}\Bigl(\dot K^\ell_{cc'}[0]\,\sigma\bigl(u^{\ell-1}_{c'}(0)\bigr)+K^\ell_{cc'}[0]\,\sigma'\bigl(u^{\ell-1}_{c'}(0)\bigr)\,\dot u^{\ell-1}_{c'}(0)\Bigr),
\end{equation}
\[
  \beta^\ell_c=\dot b^\ell_c+\sum_{c'}\sum_{j\neq0}\dot K^\ell_{cc'}[j]\,a^{\ell-1}_{c'}(j),
\]
where for $\ell=1$ the activations are replaced by the input and the last term is absent. The terms $K^\ell[j]\,\dot a^{\ell-1}(j)$ with $j\neq0$ are absent because $K^\ell[j]=0$. In the same way, all terms of $\dot f$ that belong to positions $\pi\neq0$ are constant in $x(0)$. By~\eqref{arch-eq:conv}, the equation $\dot f=0$ says that the change of the weights of $\hat f$ by $\dot K^\ell[0]$ and $\dot V(0)$, and of its biases by $\beta^\ell$ and a constant $\beta^h$, lies in the tangent kernel of $\hat f$.

\emph{Case~(b).}
The tangent kernel of $\hat f$ is zero. So $\dot K^\ell[0]=0$, $\dot V(0)=0$, and $\beta^\ell=0$ for all inputs at the other positions. The functions $1$ and $\sigma(\hat u^{\ell-1}_{c'})$, $1\leq c'\leq d_{\ell-1}$, are linearly independent, since a relation would be an element of the tangent kernel of $\hat f$ with entries only at the weights and the bias of one neuron or output. The same holds for $1$ and the input coordinates. The terms of $\beta^\ell_c$ with different $j$ depend on different entries of the input. Therefore $\beta^\ell=0$ implies $\dot b^\ell=0$ and $\dot K^\ell[j]=0$ for all $j$. All parameters of the hidden layers are unchanged, and $\dot f=0$ becomes $\dot c_i+\sum_{c,\pi}\dot V_{ic}(\pi)\,\sigma(\hat u^{h-1}_c(x(\rho\pi)))=0$. The same independence gives $\dot c=0$ and $\dot V=0$. Hence $\NN(\theta)=0$. With biases kept at zero, the kernel of the network without biases vanishes as well.

\emph{Case~(c).}
Now the element of the tangent kernel of $\hat f$ is a combination of generators with coefficients $s^\ell_c$, which may depend on the inputs at the other positions. The generator of the neuron $c$ of layer $\ell$ has the entry $1$ at its bias and the entries $-\gamma K^{\ell+1}_{tc}[0]$ at its outgoing weights, with $K^h[0]=V(0)$. Hence $\beta^\ell_c=s^\ell_c$ and $\dot K^{\ell+1}_{tc}[0]=-\gamma\,s^\ell_c\,K^{\ell+1}_{tc}[0]$. The second equation shows that $s^\ell_c$ is a constant, because the weights of $\hat f$ are nonzero. The functions $1$ and $\sigma(\hat u^{\ell-1}_{c'})$ are again linearly independent. A relation between them, used as a change of the incoming weights and the bias of a single neuron, would be a combination of generators with at most one nonzero coefficient. This coefficient vanishes, since the generator has nonzero entries at the outgoing weights, and so does the relation. For an output, no hidden bias changes, and all coefficients vanish. Then $\beta^\ell_c$ is constant, which gives $\dot K^\ell[j]=0$ for $j\neq0$ and $\dot b^\ell_c=s^\ell_c$ by this independence. We subtract from $\dot\theta$ the combination $\sum s^\ell_c\,\nabla\Lambda_{\ell,c}$ of the generators of the channels, which lies in $\NN(\theta)$ by~(a). After this, all changes in the hidden layers vanish, and as in case~(b) so do $\dot V$ and $\dot c$. Hence $\NN(\theta)$ is spanned by the $S=d_1+\cdots+d_{h-1}$ generators of the channels. They are linearly independent, and a combination without entries at the biases is zero. So the kernel vanishes for the network without biases.

By the argument of Lemma~\ref{app-s-lem:generic}, which applies to every family of functions that is analytic in the parameters, the dimension of the kernel at a generic parameter is at most the one found at $\theta$. In case~(b) and in case~(c) without biases, every law is constant by Lemma~\ref{app-s-lem:kernel}(a). In case~(c) with biases the channel laws are complete by Theorem~\ref{app-thm:M}.
\end{proof}

The proof uses only the tangent kernel. For powers and for the activations with~\eqref{na-eq:R}, the kernel of a wide network can be larger than the span of the generators, and we do not know whether the channel laws are complete.

\subsection{Compositions of blocks}\label{arch-sec:glue}

\begin{proof}\textbf{of Proposition~\ref{prop:glue}}\enspace
\emph{\textup{(a)}} Let $H$ be a law of the block $F_\ell$. For an input $x$ let $y$ be the input that the block $F_\ell$ receives. By the chain rule, the gradient of an output coordinate with respect to $\theta_\ell$ is a linear combination of the vectors $\nabla_{\theta_\ell}F^j_\ell(\theta_\ell,y)$. All of them are orthogonal to $\nabla H$.

\emph{\textup{(b)}} Let $S$ be a symmetric matrix of the size of $A^\top A$. The gradient of $\tfrac12\tr\bigl(S(A^\top A-BB^\top)\bigr)$ has the entries $AS$ at $A$ and $-SB$ at $B$. The change of $AB$ along this vector is $ASB-ASB=0$. The network depends on $A$ and $B$ only through $AB$, so the function is a law, and the matrices $S$ give all entries of $A^\top A-BB^\top$.

\emph{\textup{(c)}} Let $\alpha$ denote the parameters of $F_1,\ldots,F_{L-1}$ and let $h(\alpha,x)$ be the input of $F_L$. Let $(B,b)$ be the first linear layer of $F_L$, and let $\NN^{\rm tr}(\alpha,B)$ be the tangent kernel of the truncated network $x\mapsto Bh(\alpha,x)+b$, which does not depend on $b$. Its elements, extended by zero, lie in $\NN(\theta)$, since they do not change the pre-activations of the first layer of $F_L$. We show the equality $\NN(\theta)=\NN^{\rm tr}(\alpha,B)$ for generic $\theta$.

Let $\alpha$ be such that $h(\alpha,\cdot)$ is not constant. We follow the proof of Theorem~\ref{thm:kernel}(i) with the functions $h_i(\alpha,\cdot)$ in place of the input coordinates. The initial space is spanned by $1$, the functions $h_i(\alpha,\cdot)$, and their derivatives with respect to the entries of $\alpha$. It has finite dimension, and it contains the first-order changes of all pre-activations in the first layer of $F_L$. The biases of $F_L$ are zero. The rows of the weight matrices of $F_L$ are chosen one after the other, and each may be any row with nonzero entries for which the pre-activation is not constant, multiplied by a number outside a discrete set. The numbers can be chosen one after the other and arbitrarily close to $1$, so the admissible pairs $(\alpha,B)$ are dense. The backward part of the proof shows for $\dot\theta\in\NN(\theta)$ that all entries of $\dot\theta$ at the later layers of $F_L$ vanish, and that $\dot u_t=0$ for every neuron $t$ in the first layer of $F_L$. The second statement means that the remaining entries of $\dot\theta$ lie in $\NN^{\rm tr}(\alpha,B)$. So the equality holds at this parameter.

The dimension of $\NN^{\rm tr}$ takes its minimum outside a proper analytic subset. Since the admissible pairs are dense, there is a parameter at which $\dim\NN(\theta)=\dim\NN^{\rm tr}(\alpha,B)$ equals this minimum. The dimension of $\NN(\theta)$ at a generic parameter is at most this number, and it is at least this number because $\NN^{\rm tr}(\alpha,B)\subseteq\NN(\theta)$. This proves the equality for generic $\theta$.

Let $H$ be a law of the composition. By continuity, its derivatives with respect to the parameters of the later layers of $F_L$ vanish everywhere, so $H$ is locally a function of $(\alpha,B,b)$. Its gradient lies in $\NN^{\rm tr}(\alpha,B)$ on a dense set and hence everywhere, so $H$ is a law of the truncated network.
\end{proof}

Part~(c) holds for networks with and without biases. In a numerical check with one attention head followed by a network with two hidden layers and $\sigma=\tanh$, the kernel of the full network with $47$ parameters and that of the truncated network both had dimension $12$ at a random parameter.

\subsection{Finite training sets}\label{app-sec:finite}

The following statement makes Remark~\ref{rem:finite} precise. It applies to all networks of this paper with an analytic activation.

\begin{proposition}\label{arch-prop:finite}
Let $f_\theta(x)$ be a family of functions that is analytic in $\theta\in\R^D$, and let $K$ be the largest dimension, over all $\theta$, of the span of the gradients $\grad f^i_\theta(x)$ and their iterated Lie brackets at $\theta$. There is a finite set $X_0$ of inputs with the following property. If a $C^1$ function $H$ on an open set $U$ satisfies $\langle\nabla H,\grad f^i_\theta(x)\rangle=0$ on $U$ for all $x\in X_0$ and all $i$, then $H$ is a conservation law of the family on $U$. In particular, $H$ is constant on every connected component of $U$ if $K=D$.
\end{proposition}

\begin{proof}
Choose a parameter $\theta_0$ and $K$ iterated brackets, including the gradients themselves, whose values at $\theta_0$ are linearly independent. Each of them involves finitely many inputs. Let $X_0$ be the set of all these inputs. A minor of size $K$ of the matrix of the $K$ fields is an analytic function of $\theta$ that is nonzero at $\theta_0$. So at a generic parameter the brackets of the gradients for $x\in X_0$ span a space of dimension $K$, which is the span of all brackets by the choice of $K$. A function $H$ as in the statement is annihilated by these brackets (Section~\ref{app-sec:setting}). Hence $\nabla H$ is orthogonal to $\grad f^i_\theta(x)$ for all $x$ on a dense subset of $U$, and by continuity on $U$. If $K=D$, then $\nabla H=0$ on a dense subset and hence on $U$.
\end{proof}

If every conservation law of a network is constant, then $K=D$ by Theorem~\ref{app-thm:MGP}, so finitely many inputs exclude all laws. If the neuron laws are complete, then the same finite set of inputs excludes all further laws.

\subsection{Details of the experiment}\label{app-sec:experiment}

\emph{Architecture.} Images of size $28\times28$ pass through convolutions with $16$, $32$, and $32$ channels, of which the first two have kernels of size $3\times3$, stride $2$, and padding, and are followed by the activation, and the third has kernels of size $1\times1$. The resulting $49$ tokens in $\R^{32}$ receive a trained positional embedding and pass through two blocks $x\mapsto x+\mathrm{att}(\mathrm{norm}(x))$, $x\mapsto x+\mathrm{mlp}(\mathrm{norm}(x))$ with two attention heads and $64$ hidden neurons. The head applies layer normalization, the average over all tokens, and an MLP with $64$ hidden neurons and $10$ outputs. The network has $27{,}082$ parameters, $48$ hidden channels, of which $16$ in the first and $32$ in the second layer, and $192$ hidden neurons. The activation of the channels and neurons is ReLU, GELU, or softplus $\beta^{-1}\log(1+e^{\beta z})$. The softmax and the layer normalizations are the same in all runs.

\emph{Laws.} The network is a unit network in the sense of Lemma~\ref{arch-lem:shared}. The places of a neuron in a transformer block are the tokens, and those of a channel are the positions. The lemma allows padding, skip connections, layer normalization, and attention between the units, since it only requires that the incoming and outgoing weights enter linearly. So for ReLU the functions $\Lambda=\frac12(\norm w^2+b^2-\norm a^2)$ of all channels and neurons are conserved. For each head, $QQ^\top-KK^\top$ and $VV^\top-OO^\top$ are conserved for every activation by Proposition~\ref{prop:glue}(a) and~(b), since the attention scores depend on $Q$ and $K$ only through $QK^\top$. We record the root mean square of $\Lambda(t)-\Lambda(0)$ over all neurons, and of the entries of $\frac12(QQ^\top-KK^\top)$ and $\frac12(VV^\top-OO^\top)$.

\emph{Training.} The loss is the cross entropy on minibatches of $64$ images. The initialization, the order of the minibatches, and the number of images seen at each time are the same for all activations. For gradient flow, the minibatch changes at every multiple of $0.1$, and the flow in between is integrated with the stabilized Runge--Kutta--Chebyshev method of \citet{SSV98} in double precision and with an error tolerance for the Euclidean norm of the parameters in each step. The tolerance is $10^{-5}$ for ReLU and $10^{-4}$ for the other activations. For stochastic gradient descent with step size $\eta$, time is $\eta$ times the number of steps.

\emph{Results.} All numbers are root mean squares at time $80$, averaged over three seeds. Under gradient flow with ReLU, the laws drift by $1.7\cdot10^{-7}$ for the neurons of the MLPs, $4.5\cdot10^{-6}$ for the channels, and $1.2\cdot10^{-7}$ for attention, while the two terms of the neuron laws change by $0.12$. This drift comes from the numerical integration. With the tolerance $10^{-3}$, which is $100$ times larger, all three numbers are $80$ to $110$ times larger. For the other activations the tolerance has almost no influence on the drift of the neurons. A tolerance of $10^{-3}$ instead of $10^{-4}$ changes it by at most $9\%$ in every run. The neurons drift by $6.2\cdot10^{-3}$ for GELU, and by $1.4\cdot10^{-2}$, $6.8\cdot10^{-3}$, $1.4\cdot10^{-3}$, and $1.9\cdot10^{-4}$ for softplus with $\beta=1,4,16,64$. The attention laws drift by at most $1.5\cdot10^{-5}$ in all these runs. With SGD and the step sizes $0.0125$, $0.025$, $0.05$, and $0.1$, the drift of the neurons is $2.3\cdot10^{-3}$, $4.3\cdot10^{-3}$, $8.9\cdot10^{-3}$, and $1.5\cdot10^{-2}$ for ReLU, and $5.9\cdot10^{-3}$, $6.0\cdot10^{-3}$, $7.9\cdot10^{-3}$, and $1.1\cdot10^{-2}$ for GELU, where it approaches the value of the gradient flow. The laws of the channels are more sensitive to the step size. For ReLU they drift by $0.12$ at step size $0.1$ and still by $0.08$ at step size $0.0125$, so these steps are too large to see the limit. The attention laws drift by $1.1\cdot10^{-2}$ and $5.5\cdot10^{-3}$ at these two step sizes. At time $100$ and with step size $0.0125$, the test accuracy is between $95.0\%$ and $95.9\%$ for ReLU and between $94.1\%$ and $95.8\%$ for GELU. For gradient flow, which we integrate until time $80$, it is between $81\%$ and $90\%$, except for one run with softplus and $\beta=1$, which reaches $57\%$.

\section{Two-Layer Networks with Kinks}\label{sec:appendix-other}

The proofs in Appendices~\ref{sec:appendix-nolaw}--\ref{sec:appendix-analytic} use analyticity, on all of $\R$ or, for noninteger powers, near the values that are attained. For an integer degree, a kink cannot be detected in this way. In a two-layer network we can move the input across the hyperplane on which a single neuron changes its piece, and this separates the neurons. At the end we list the cases that remain open.

\subsection{Powers with kinks}\label{app-sec:two-count}

In this subsection, consider
\[
  f_\theta(x)=\sum_{k=1}^ma_k\,\sigma\bigl(\langle w_k,x\rangle+b_k\bigr)+b_0,\qquad x\in\R^{d_0},
\]
with $w_k\in\R^{d_0}$ and $a_k\in\R^n$, either with biases $b_k\in\R$ and $b_0\in\R^n$ or with $b_k=0$ and $b_0=0$. The generator $\zeta_k(\theta)$ of neuron $k$ has entries $w_k$, $b_k-z_0$, and $-r\,a_k$ in the places of $w_k$, $b_k$, and $a_k$, and the laws are
\[
  \Lambda_k=\frac{1}{2}\Bigl(\lVert w_k\rVert^2+(b_k-z_0)^2\Bigr)-\frac{r}{2}\,\lVert a_k\rVert^2.
\]

\begin{theorem}\label{app-thm:two-count}
Let $\sigma=c_\pm\lvert z-z_0\rvert^r$ be a non-polynomial function of class~\textup{(P)}, that is, $r$ is not an integer, or $r$ is an integer and $c_-\neq(-1)^rc_+$.
\begin{runlist}{\textup{(\alph{runitem})}}

\item With biases, for every $d_0\geq1$: $\NN(\theta)=\spn\{\zeta_1(\theta),\ldots,\zeta_m(\theta)\}$ at every parameter such that $a_k\neq0$ and $w_k\neq0$ for all $k$ and the affine functions $x\mapsto\langle w_k,x\rangle+b_k-z_0$ are pairwise non-proportional.

\item Without biases, for $z_0=0$ and $d_0\geq2$: $\NN(\theta)=\spn\{\zeta_1(\theta),\ldots,\zeta_m(\theta)\}$ at every parameter such that $a_k\neq0$ and $w_k\neq0$ for all $k$ and the $w_k$ are pairwise linearly independent.
\end{runlist}
Consequently, on the open dense set of these parameters every conservation law is locally a function of $\Lambda_1,\ldots,\Lambda_m$, and there are exactly $m$ independent conservation laws.
\end{theorem}

This covers ReLU, leaky ReLU with a slope $\alpha\neq1$, the absolute value, the rectified powers $\max(0,z)^n$ with $n\geq1$, and the non-integer powers. For ReLU the statement on conservation laws is due to \citet{MGP23}, with the corresponding parameter symmetries and local identifiability studied in \citet{PTS20,SG23}.

\begin{proof}
Let $v_k(x)=\langle w_k,x\rangle+b_k-z_0$ (with $b_k=z_0=0$ in case~(b)) and $s(v)=\sigma(z_0+v)$, so that $s(v)=c_+v^r$ for $v>0$, $s(v)=c_-\lvert v\rvert^r$ for $v<0$, and $s'(v)=r\,s(v)/v$ for $v\neq0$. Let $H_k=\{x:v_k(x)=0\}$, which by assumption are $m$ pairwise distinct hyperplanes (points if $d_0=1$).

Let $\dot\theta=(\dot a_k,\dot w_k,\dot b_k,\dot b_0)$ belong to $\NN(\theta)$ and put $\dot v_k(x)=\langle\dot w_k,x\rangle+\dot b_k$. Then
\begin{equation}\label{app-eq:two-rel}
  \sum_{k=1}^m\Bigl[\dot a_k\,s\bigl(v_k(x)\bigr)+a_k\,s'\bigl(v_k(x)\bigr)\,\dot v_k(x)\Bigr]+\dot b_0=0
  \qquad\text{for all }x\notin H_1\cup\cdots\cup H_m .
\end{equation}
For $\dot\theta=\zeta_k(\theta)$ we have $\dot v_k=v_k$. We claim that for every $k$ there is $t_k\in\R$ with
\begin{equation}\label{app-eq:two-claim}
  \dot v_k=t_k\,v_k\qquad\text{and}\qquad\dot a_k=-r\,t_k\,a_k .
\end{equation}
Then all components of $\dot\theta-\sum_kt_k\zeta_k(\theta)$ vanish except possibly $\dot b_0$, and \eqref{app-eq:two-rel} for this vector forces $\dot b_0=0$, proving~(a) and~(b).

To prove the claim, fix $k$, a point $x^*\in H_k$ lying on no other $H_j$, and a vector $e$ with $\alpha=\langle w_k,e\rangle>0$. Such points $x^*$ are dense in $H_k$, using $d_0\geq2$ in case~(b). Restrict \eqref{app-eq:two-rel} to $x^*+te$ for small $t\neq0$. The terms with $j\neq k$ are real-analytic near $t=0$ because $v_j(x^*)\neq0$.

For the $k$-th term, we have $v_k(x^*+te)=\alpha t$ and $\dot v_k(x^*+te)=\beta+\varepsilon t$, where $\beta=\dot v_k(x^*)$ and $\varepsilon=\langle\dot w_k,e\rangle$. Using $s'(v)=r\,s(v)/v$, the $k$-th term equals
\[
  \kappa(t)\,\lvert t\rvert^{r-1}\,P(t),\qquad P(t)=r\,\beta\,a_k+\bigl(\alpha\,\dot a_k+r\,\varepsilon\,a_k\bigr)\,t ,
\]
where $\kappa(t)=c_+\alpha^{r-1}$ for $t>0$ and $\kappa(t)=-c_-\alpha^{r-1}$ for $t<0$. By \eqref{app-eq:two-rel}, this function coincides for small $t\neq0$ with a function $g$ real-analytic near $0$.

We show that $P=0$. If $r$ is not an integer, pick a side where $\kappa\neq0$ (say $t>0$). If $P\neq0$, then $\kappa\,t^{r-1}P(t)$ is asymptotic to a nonzero multiple of $t^{r-1}$ or $t^r$ as $t\to0^+$, whereas $g$ is either zero or asymptotic to a nonzero multiple of an integer power of $t$.

If $r=n$ is an integer, then for small $t\neq0$,
\[
  g(t)=\begin{cases}
    c_+\alpha^{n-1}t^{n-1}P(t) & (t>0),\\
    (-1)^nc_-\alpha^{n-1}t^{n-1}P(t) & (t<0).
  \end{cases}
\]
By analyticity these two polynomials must coincide, and $c_+\neq(-1)^nc_-$ yields $P=0$.

From $P=0$ and $a_k\neq0$ we get $\beta=\dot v_k(x^*)=0$ and $\alpha\,\dot a_k=-r\,\varepsilon\,a_k$. Thus the affine function $\dot v_k$ vanishes on a dense subset of $H_k$, hence on $H_k$. Since $v_k$ is nonconstant, $\dot v_k=t_kv_k$ for some $t_k\in\R$, which yields $\varepsilon=t_k\alpha$ and $\dot a_k=-r\,t_k\,a_k$, proving \eqref{app-eq:two-claim}.

The parameters in~(a), respectively~(b), form an open dense set $U$ on which the vectors $\zeta_k=\nabla\Lambda_k$ are linearly independent (Theorem~\ref{app-thm:H}(iii)). The final claim therefore follows from Theorem~\ref{app-thm:M}.
\end{proof}

\begin{remark}\label{app-rem:two-count}
First, the non-polynomial hypothesis cannot be dropped. For $\sigma=c\,(z-z_0)^n$, the function $f_\theta$ is a polynomial of degree $n$ in $x$, and for wide networks $\NN(\theta)$ is strictly larger than the span of the generators. For $n\geq2$ this is the setting of Appendix~\ref{sec:appendix-monomial}, where the laws are still complete near generic parameters with biases, and without biases for $d_0\geq2$, by Theorem~\ref{app-m-thm:ext}.

Second, in case~(b) the hypothesis $d_0\geq2$ cannot be dropped either. For $d_0=1$, the function $f_\theta$ is determined by two vectors in $\R^n$ (the coefficients of $\max(x,0)^r$ and $\max(-x,0)^r$), so the kernel has dimension at least $m(n+1)-2n$, which exceeds $m$ for $m\geq3$.
\end{remark}

\subsection{Other activations with kinks}\label{app-app:nosym}

In this subsection, consider scalar-output networks $f_\theta(x)=\sum_{k=1}^ma_k\,\sigma(w_k^\top x+c_k)+c_0$ with $x\in\R^{d_0}$ and $a_k,c_k,c_0\in\R$, either with the biases $c_k,c_0$ as parameters or with $c_k=c_0=0$. Let $\mathcal A$ be the set of continuous functions on $\R$ that are real-analytic on $(-\infty,0)$ and on $(0,\infty)$. It contains the real-analytic functions and the usual activations with a kink at $0$.

\begin{definition}\label{app-s-def:res}
A function $\sigma\in\mathcal A$ is \emph{resonant} if there are $(\alpha,\beta)\neq(0,0)$ and a polynomial $q$ with $\alpha\,\sigma(z)+\beta\,z\,\sigma'(z)=q(z)$ for all $z\neq0$. It is \emph{resonant with biases} if there are $(\alpha,\beta,\gamma)\neq0$ and a polynomial $q$ with $\alpha\,\sigma(z)+(\beta z+\gamma)\,\sigma'(z)=q(z)$ for all $z\neq0$.
\end{definition}

For property~\Hp{} the right-hand side of the resonance equation is zero. Allowing an arbitrary polynomial on the right makes a difference. For instance, one can add a polynomial to an exponential and still obtain a resonant activation with biases. The following lemma characterizes precisely this possibility for analytic activations.

\begin{lemma}\label{app-s-lem:analytic}
Let $\sigma$ be real-analytic on $\R$. Then $\sigma$ is resonant if and only if it is a polynomial, and resonant with biases if and only if $\sigma(z)=p(z)+c\,e^{\lambda z}$ with a polynomial $p$.
\end{lemma}

\begin{proof}
Suppose $\alpha\sigma+(\beta z+\gamma)\sigma'=q$. If $\beta\neq0$, expand $\sigma=\sum_ns_n(z-z_0)^n$ at $z_0=-\gamma/\beta$. The coefficient of $(z-z_0)^n$ gives $(\alpha+n\beta)s_n=q_n$, so $s_n=0$ for all $n>\deg q$ with at most one exception. Hence $\sigma$ is a polynomial near $z_0$, and therefore on $\R$.

If $\beta=0\neq\gamma$, then $\sigma'=\lambda\sigma+q/\gamma$ with $\lambda=-\alpha/\gamma$, whose solutions are $p+c\,e^{\lambda z}$. If $\beta=\gamma=0$, then $\sigma=q/\alpha$.
\end{proof}

\begin{theorem}\label{app-s-thm:two}
Let $d_0\geq2$, $d_2=1$, and let $\sigma\in\mathcal A$ be such that $\sigma$ is not a polynomial on at least one of the two half-lines.
\begin{runlist}{\textup{(\roman{runitem})}}

\item Without biases, if $\sigma$ is not resonant, then $\NN(\theta)=0$ for every $\theta$ with all $a_k\neq0$, all $w_k\ne0$, and $w_1,\ldots,w_m$ pairwise non-parallel. With biases the same holds if $\sigma$ is not resonant with biases. Consequently, for such $\sigma$ no two-layer network has a nonconstant conservation law on any connected open set.

\item If $\sigma$ is resonant (without biases) or resonant with biases (with biases), with a polynomial $q$ of degree at most $p$, then $\NN(\theta)\neq0$ for all $\theta$ as soon as $m>\binom{d_0+p}{p}$.
\end{runlist}
\end{theorem}

\begin{proof}
For~(i), we treat the case with biases, and obtain the bias-free case by setting $c_k=\gamma_k=\gamma_0=0$ below. Let $(\alpha_k,\omega_k,\gamma_k,\gamma_0)$ lie in $\NN(\theta)$, with $\alpha_k$ the component of $a_k$, $\omega_k\in\R^{d_0}$ that of $w_k$, and $\gamma_k$ that of $c_k$. Putting $z_k=w_k^\top x+c_k$ and $\ell_k(x)=\omega_k^\top x+\gamma_k$, we have
\begin{equation}\label{app-s-eq:rel2}
  \sum_{k=1}^m\Bigl[\alpha_k\,\sigma(z_k)+a_k\,\sigma'(z_k)\,\ell_k(x)\Bigr]+\gamma_0=0
\end{equation}
for all $x$ outside the hyperplanes $H_k=\{z_k=0\}$.

Fix $k$. For each $j\neq k$, pick $v_j\perp w_j$ with $v_j^\top w_k\neq0$. The operator $\partial_{v_j}^2$ annihilates the $j$-th term of \eqref{app-s-eq:rel2}, since $\partial_{v_j}[\sigma'(z_j)\ell_j]=\sigma'(z_j)\,\omega_j^\top v_j$. Apply $P=\prod_{j\neq k}\partial_{v_j}^2$, which consists of $N=2m-2$ derivatives along vectors $u_1,\ldots,u_N$. Writing $\pi=\prod_i u_i^\top w_k\neq0$, we get on every connected component of the complement of the hyperplanes, when $m\geq2$,
\begin{equation}\label{app-s-eq:afterP}
  \alpha_k\,\sigma^{(N)}(z_k)+a_k\,\sigma^{(N+1)}(z_k)\,\ell_k(x)+a_k\,\sigma^{(N)}(z_k)\sum_{i=1}^N\frac{\omega_k^\top u_i}{u_i^\top w_k}=0.
\end{equation}
For $m=1$, the same identity holds with $N=0$ and right-hand side $-\gamma_0$.

Write $\omega_k=\beta w_k+\omega^\perp$ with $\omega^\perp\perp w_k$, so that $\ell_k=\beta(z_k-c_k)+\gamma_k+\omega^{\perp\top}x$. Choose a component on which the sign of $z_k$ is such that $\sigma$ is not a polynomial on the corresponding half-line. If $\omega^\perp\neq0$, then for fixed $z_k$ the value $\omega^{\perp\top}x$ takes an interval of values on this component, and \eqref{app-s-eq:afterP} gives $\sigma^{(N+1)}=0$ on an interval, making $\sigma$ a polynomial on this half-line.

Hence $\omega^\perp=0$, the sum in \eqref{app-s-eq:afterP} equals $N\beta$, and \eqref{app-s-eq:afterP} says that $g_k^{(N)}=0$ for $m\geq2$ (and $g_k=-\gamma_0$ for $m=1$), where
\[
  g_k(z)=\alpha_k\,\sigma(z)+a_k\bigl(\beta_kz+\gamma_k'\bigr)\sigma'(z),\qquad\beta_k=\beta,\quad\gamma_k'=\gamma_k-\beta c_k .
\]
This holds on components on both sides of $H_k$, so $g_k$ coincides with a polynomial $q_k^+$ on $(0,\infty)$ and with a polynomial $q_k^-$ on $(-\infty,0)$.

This holds for every $k$, and \eqref{app-s-eq:rel2} reads $\sum_kg_k(z_k)+\gamma_0=0$. Near a point of $H_k$ lying on no other hyperplane, the terms $j\neq k$ and $\gamma_0$ sum to a single polynomial $-Q(x)$.

Hence $q_k^+(w_k^\top x+c_k)=Q(x)$ on one open set and $q_k^-(w_k^\top x+c_k)=Q(x)$ on another, so $q_k^+=q_k^-$. Thus $\alpha_k\sigma+a_k(\beta_kz+\gamma_k')\sigma'$ is a polynomial on $\R\setminus\{0\}$. Because $\sigma$ is not resonant (with biases) and $a_k\neq0$, we get $\alpha_k=\beta_k=\gamma_k'=0$, hence $\alpha_k=0$, $\omega_k=0$, and $\gamma_k=0$. Finally $\gamma_0=0$. The set of admissible $\theta$ is dense, so Lemma~\ref{app-s-lem:kernel}(a) applies.

For~(ii), let $\alpha\sigma+(\beta z+\gamma)\sigma'=q$. For $t\in\R^m$ the direction $\dot a_k=t_k\alpha a_k$, $\dot w_k=t_k\beta w_k$, $\dot c_k=t_k(\beta c_k+\gamma)$ satisfies
\[
  \mathsf T_\theta(\cdot)(x)=\sum_{k=1}^m t_k a_k\,q(w_k^\top x+c_k).
\]
These are $m$ polynomials of degree at most $p$ in $d_0$ variables, so for $m>\binom{d_0+p}{p}$ there is $t\neq0$ for which the sum vanishes. If some $a_k=0$, varying $w_k$ alone gives a nonzero vector in $\NN(\theta)$.

If some $w_k=0$ and $c_k\neq0$ (with biases), setting $\dot c_k=1$ and $\dot c_0=-a_k\sigma'(c_k)$ gives one. If some $w_k=0$ and $c_k=0$ at a point where $\sigma$ is not differentiable, no input is admissible and $\NN(\theta)=\R^D$.

Otherwise, pick $k$ with $t_k\neq0$: we have $a_k\neq0$, and if $w_k=c_k=0$ then $\sigma$ is differentiable at $0$, forcing $(\alpha,\gamma)\neq(0,0)$ (otherwise $\beta z\sigma'=q$ implies $q(0)=0$ and makes $\sigma$ a polynomial on both half-lines by continuity). Hence the direction $(\dot a,\dot w,\dot c)$ above is nonzero in every case, so $\NN(\theta)\neq0$.
\end{proof}

For $d_2\geq2$ outputs, part~(i) holds unchanged by applying the scalar-output argument to each coordinate (requiring $a_k\in\R^{d_2}\setminus\{0\}$: a vanishing coordinate $a_{k,o}=0$ gives $\alpha_{k,o}=0$ because $\sigma$ is not a polynomial on one half-line, and a nonzero coordinate forces $\omega_k=\gamma_k=0$), while part~(ii) holds with the threshold $m>d_2\binom{d_0+p}{p}$.

\begin{corollary}\label{app-s-cor:twolist}
For $d_0\geq2$ and every width, two-layer networks with or without biases have $\NN(\theta)=0$ at almost every parameter and no nonconstant conservation law for $\tanh$, the sigmoid, softplus, GELU, SiLU, Mish, ELU, and $\sin$. The same holds for $e^z$ without biases, and for every real-analytic $\sigma$ that is not a polynomial (without biases), or not a polynomial plus an exponential (with biases).
\end{corollary}

\begin{proof}
The real-analytic cases follow from Lemma~\ref{app-s-lem:analytic} and Theorem~\ref{app-s-thm:two}(i). For ELU, $\sigma(z)=z$ on $(0,\infty)$ and $e^z-1$ on $(-\infty,0)$. If $\alpha\sigma+(\beta z+\gamma)\sigma'=q$ on both sides, the negative side gives $\beta=0$, $\gamma=-\alpha$, and $q=-\alpha$. Then the positive side gives $\alpha z-\alpha=-\alpha$, so $\alpha=0$.
\end{proof}

\subsection{Sums of homogeneous activations}

By Theorem~\ref{app-s-thm:two}(ii) the kernel is nonzero for wide networks with a resonant activation, so Lemma~\ref{app-s-lem:kernel}(a) says nothing. The mechanism is visible for $\sigma(z)=z^2+1$ without biases:
\[
  f_\theta(x)=\sum_k a_k(w_k^\top x)^2+\sum_k a_k.
\]
Rescaling the $k$-th neuron of the quadratic network by $t_k$ changes $\sum_ka_k$ by $-2\sum_kt_ka_k$, so $\NN(\theta)$ contains the $m-1$ combinations of rescalings with $\sum_kt_ka_k=0$. However, the coefficients $t_k$ must depend on $a$, and no such combination is a gradient. The plan of Appendix~\ref{sec:appendix-nolaw} turns this into a short proof for all sums of homogeneous functions.

\begin{proposition}\label{app-prop:polyres}
Let $d_0\geq2$ and let $\sigma=\sigma_1+\cdots+\sigma_s$ with $s\geq2$, where the $\sigma_i\neq0$ are continuous and positively homogeneous of pairwise distinct degrees $r_i\geq0$. Assume that one of the $\sigma_i$ is a monomial $c\,z^n$ with $n\geq2$, or a non-polynomial function of class~\textup{(P)} with $z_0=0$. Then the network $(d_0,m,1)$ without biases with activation $\sigma$ has no nonconstant conservation law on any connected open set of parameters.
\end{proposition}

So there is no nonconstant law for $z^2+z$, $z^2+1$, $z^3+z^2$, $\mathrm{ReLU}+1$, $\mathrm{ReLU}+z^2$, and similar activation functions under the hypotheses of Proposition~\ref{app-prop:polyres}. For the polynomial examples the kernel is nonzero for sufficiently large width.

\begin{proof}
Let $H$ be a conservation law on a connected open set $U$. The gradient of $f_\theta(\lambda x)$ is $\sum_i\lambda^{r_i}\nabla_\theta f^{\sigma_i}_\theta(x)$ for $\lambda>0$, where $f^{\sigma_i}_\theta$ is the network with the activation $\sigma_i$. The degrees $r_i$ are distinct, so $H$ is a law for each $\sigma_i$.

Let $\sigma_j$ be the distinguished summand and $\varrho=r_j$. By Theorem~\ref{app-m-thm:ext}(i), respectively by Theorem~\ref{app-thm:two-count}, near every point of a dense open subset $U'$ of $U$ the function $H$ depends only on the numbers $\Lambda_k=\frac12\lVert w_k\rVert^2-\frac\varrho2a_k^2$. We may assume that all $a_k$ and $w_k$ are nonzero on $U'$. Let $c_k$ be the derivative of $H$ with respect to $\Lambda_k$. For $i\neq j$ Euler's identity gives
\[
  0=\langle\nabla H,\nabla_\theta f^{\sigma_i}_\theta(x)\rangle=(r_i-\varrho)\sum_kc_k\,a_k\,\sigma_i\bigl(\langle w_k,x\rangle\bigr).
\]

We change $(a_k,w_k)$ for one $k$ such that $\Lambda_k$ is constant, and keep the other neurons fixed. Then the $c$'s do not change, so $c_k\,a_k\,\sigma_i(\langle w_k,x\rangle)$ is constant for every $x$. Suppose that $c_k\neq0$. The admissible directions are those with $\langle w_k,\dot w\rangle=\varrho\,a_k\dot a$. For $\dot a=0$ and $\dot w\perp w_k$, $\dot w\neq0$, which exists because $d_0\geq2$, we get $a_k\,\sigma_i'(\langle w_k,x\rangle)\langle\dot w,x\rangle=0$ for all $x$. So $\sigma_i$ is constant on each half-line. For $\dot a=1$ and $\dot w=\varrho\,a_kw_k/\lVert w_k\rVert^2$ we then get $\sigma_i(\langle w_k,x\rangle)=0$, so $\sigma_i=0$, a contradiction. Hence all $c_k$ vanish, and $\nabla H=0$ on $U'$ and on $U$.
\end{proof}

\subsection{Limitations of the count}\label{app-sec:open}

The preceding results leave several cases of property~\Hp{} open.

\subsubsection*{Kinked powers of integer degree in deep networks}
For ReLU, leaky ReLU, the absolute value, and the rectified powers $\max(0,z)^n$, Theorem~\ref{app-thm:two-count} gives exactly $S$ laws in two-layer networks under its hypotheses on the input dimension and parameters. For three or more layers we have no proof. The argument of Theorem~\ref{app-thm:kernel}(c) breaks down, because for an integer degree $n$ the function $(1+z)^{n-1}$ is rational.

One must also specify the parameter region. Consider the ReLU network $(d,m,2,1)$ without biases,
\[
  f_\theta(x)=c_1\,\sigma\bigl(\langle V_1,\sigma(Wx)\rangle\bigr)+c_2\,\sigma\bigl(\langle V_2,\sigma(Wx)\rangle\bigr),
\]
on the open set where all entries of $V_1,V_2\in\R^m$ are positive. There $f_\theta(x)=\langle c_1V_1+c_2V_2,\sigma(Wx)\rangle$, so the last two layers form a linear network, and the off-diagonal entry $c_1c_2-\langle V_1,V_2\rangle$ of its matrix-valued conservation law \citep{ACH18,DHL18} is a conservation law on this open set. At a generic point of this open set its gradient does not lie in the span of the $\zeta_{\ell,k}$, so it is not a function of the balances. Thus for ReLU networks with at least three layers, the balances are not complete on every open set. Local identifiability results \citep{BMB22,BBM23,GM26} construct open parameter regions where $\NN(\theta)$ is spanned by the rescalings (in particular \citet{GM26} for biased deep ReLU architectures with input and hidden widths at least two), combining with Theorem~\ref{app-thm:M} to give local completeness on those regions. Hidden symmetries beyond rescalings are analyzed in \citet{GLR23}, while \citet{GGM26} classify generic fibers and local conservation laws for three-layer bottleneck ReLU networks. General bias-free architectures and higher integer rectified powers remain open.

\subsubsection*{Monomials with several outputs and layers of width one}
Let $n\geq2$. For $\sigma=c\,(z-z_0)^n$ with biases the $S$ laws are complete for every architecture, and for $\sigma=z^n$ without biases and several outputs they are complete when $d_0,\ldots,d_{h-2}\geq2$ (Theorem~\ref{app-m-thm:ext}, with the identifiable biased case also stated in \citet[Proposition~19]{NM26}). Without biases, with several outputs, and with a layer of width one before the last hidden layer, we do not know the count in general. A conjecture appears in Section~\ref{dag-sec:modules}.

\subsubsection*{Noninteger powers with inactive neurons}
If $c_+c_-=0$, Theorem~\ref{app-thm:kernel}(c) says nothing about parameters outside $U$, for which some hidden neurons are never active at the same input. Without biases we also do not know what happens for noninteger powers when a layer $\ell\leq h-2$ has width one.

\subsubsection*{Activations with kinks}
Finally, Theorem~\ref{app-thm:analytic} concerns real-analytic activations. For activations with kinks that do not have property~\Hp{}, we have only Theorem~\ref{app-s-thm:two} and Proposition~\ref{app-prop:polyres} for two layers.

\section{Directed Acyclic Graphs}\label{sec:appendix-dag}

We give the details of the extensions in Section~\ref{sec:extensions}. The neuron laws are obtained by the same calculation as in Proposition~\ref{thm:H}. We first explain why \eqref{eq:excess} suggests looking for subgraphs with a single entry and exit. We then prove completeness for layered networks with arbitrary skip connections and give evidence for the general count. For exponentials and noninteger powers, Theorem~\ref{app-thm:kernel} already covers arbitrary graphs.

\subsection{Setting}\label{dag-sec:setting}

Let $G$ be a finite directed acyclic graph without multiple edges. Its vertices partition into the \emph{inputs} $I$ (no incoming edge), the \emph{outputs} $O$ (no outgoing edge), and the \emph{hidden neurons} $H$. Assume that every hidden neuron has at least one incoming and one outgoing edge, and every output at least one incoming edge. For a vertex $v$, let $\ant(v)$ denote its antecedents (the tails of edges into $v$) and $\suc(v)$ its successors. Fix a topological order of the vertices.

Every edge $a\to v$ carries a weight $w_{av}$. With an activation $\sigma$, the network computes, for $x\in\R^I$,
\begin{equation}\label{dag-eq:dag}
  a_i=x_i\ (i\in I),\quad u_v=\sum_{a\in\ant(v)}w_{av}\,a_a+b_v,\quad a_v=\sigma(u_v)\ (v\in H),\quad f^o_\theta(x)=u_o\ (o\in O).
\end{equation}
\emph{With biases}, the parameter $\theta$ consists of all $w_{av}$ and all $b_v$ for $v\in H\cup O$. \emph{Without biases}, all $b_v$ are zero. Write $D$ for the number of parameters and $S=\lvert H\rvert$.

A multilayer perceptron is the case where vertices are arranged in layers and edges join all pairs of vertices in consecutive layers. An edge between non-consecutive layers is called a \emph{skip connection}. This is the model of \citet{GBRG24,MPG25} without pooling. Unless stated otherwise, there is one output $o$ and $f_\theta=f^o_\theta$.

The gradient of $f_\theta(x)$ from \eqref{dag-eq:dag} with respect to the parameters is given by the backward pass
\[
  g_o=1,\qquad g_v=\sigma'(u_v)\sum_{t\in\suc(v)}w_{vt}\,g_t\quad(v\in H),\qquad\frac{\partial f_\theta(x)}{\partial w_{av}}=g_v\,a_a .
\]
For analytic activations, conservation laws, the vector fields $X_x=\nabla_\theta f_\theta(x)$, the tangent kernel $\NN(\theta)$, the Lie algebra $\fL=\fL(G)$ generated by the $X_x$, and the generic dimension $K=K(G)$ of $\ev_\theta\fL$ are defined as in Appendix~\ref{sec:appendix-setting} and Section~\ref{app-sec:monosetup}. Nothing in these definitions refers to layers. In particular, the theorem of \citet{MGP23} holds: near a point of locally constant Lie rank $K$, smooth $\sigma$ admits exactly $D-K$ independent conservation laws, and in the analytic case the rank is locally constant at a generic parameter.

\subsection{Conservation laws at hidden vertices}\label{dag-sec:verbatim}

Let $\sigma$ have property~\Hp{}, that is, $(pz+q)\,\sigma'(z)=r\,\sigma(z)$, in a network with biases. Or let $\sigma$ have property~\Hz{} ($q=0$) in a network without biases. For a hidden neuron $v$, define
\begin{equation}\label{dag-eq:Lambda}
  \Lambda_v(\theta)=\frac p2\Bigl(\sum_{a\in\ant(v)}w_{av}^2+b_v^2\Bigr)+q\,b_v-\frac r2\sum_{t\in\suc(v)}w_{vt}^2 ,
\end{equation}
and let $\zeta_v=\nabla\Lambda_v$. For $\sigma(z)=z^r$ without biases, $-2\Lambda_v$ is the \emph{balance} $\delta_v=r\sum_{t\in\suc(v)}w_{vt}^2-\sum_{a\in\ant(v)}w_{av}^2$.

\begin{proposition}\label{dag-prop:H}
Theorem~\ref{app-thm:H} holds for every directed acyclic graph: the flow of $\zeta_v$ preserves $f_\theta$, the function $\Lambda_v$ of \eqref{dag-eq:Lambda} is a conservation law on $\R^D$, and the $S$ vectors $\zeta_v(\theta)$ are linearly independent whenever $(p\,w_{av})_{a\in\ant(v)}$ and $p\,b_v+q$ do not all vanish, for every $v\in H$. Hence $\dim\NN(\theta)\geq S$ at such points, and $K\leq D-S$ for analytic $\sigma$.
\end{proposition}

\begin{proof}
The flow of $\zeta_v$ multiplies weights into $v$ by $e^{p\tau}$, multiplies weights out of $v$ by $e^{-r\tau}$, and moves $b_v$ along $\dot b=pb+q$. Pre-activations of vertices before $v$ or unreachable from $v$ are unchanged.

The pre-activation of $v$ becomes the solution $u_\tau$ of $\dot u=pu+q$ with $u_0=u_v$, so $e^{-r\tau}\sigma(u_\tau)=\sigma(u_v)$ by~\Hp{} exactly as in the proof of Theorem~\ref{app-thm:H}. Every successor $t$ therefore receives the same contribution $w_{vt}\,\sigma(u_v)$, leaving all later vertices unchanged.

For independence, suppose $\sum_vc_v\zeta_v(\theta)=0$ and let $v$ be the first hidden neuron in the topological order with $c_v\neq0$. The coordinates $w_{av}$ ($a\in\ant(v)$) and $b_v$ appear only in $\zeta_v$ and in the $\zeta_a$ for $a\in\ant(v)$, where $c_a=0$. Thus $c_v\,(p\,w_{av},\,p\,b_v+q)=0$, a contradiction.
\end{proof}

The induction requires only a topological order. The completeness criterion of Theorem~\ref{app-thm:M} also applies verbatim: on an open set where the $\zeta_v$ are independent, $\NN(\theta)=\spn\{\zeta_v(\theta)\}$ on a dense subset implies that the $\Lambda_v$ are locally complete. The classification of activations in Propositions~\ref{app-prop:classH} and~\ref{app-prop:whyH} does not depend on the graph.

\subsection{Private modules and additional laws}\label{dag-sec:modules}

In this subsection $\sigma(z)=z^r$ with an integer $r\geq2$, without biases. In a layered network with a layer of width one, Theorem~\ref{app-thm:monomial} finds additional laws because the weights behind that layer enter $f_\theta$ through a single number. On a graph, the same phenomenon can occur locally.

\begin{definition}\label{dag-def:module}
A \emph{private module} is a nonempty set $B$ of hidden neurons together with two vertices $u,t\notin B$ (the \emph{entry} and \emph{exit}, with $u\in I\cup H$ and $t\in H\cup O$) such that:
\begin{runlist}{\textup{(\roman{runitem})}}

\item Every antecedent of a neuron in $B$ lies in $B\cup\{u\}$, and every successor lies in $B\cup\{t\}$.

\item All directed paths from $u$ to $t$ with at least one inner vertex and all inner vertices in $B$ have the same number $L\geq1$ of inner vertices.
\end{runlist}
Let $E(B)$ be the set of edges with at least one endpoint in $B$, and define
\[
  \val(B)=\lvert E(B)\rvert-\lvert B\rvert-1\ \geq0 .
\]
\end{definition}

An edge $u\to t$ is allowed and does not belong to $E(B)$. We have $\val(B)=0$ exactly when $B$ is a path $u\to b_1\to\cdots\to b_L\to t$. The simplest module with $\val(B)=1$ consists of two neurons $b_1,b_2$ with single antecedent $u$ and single successor $t$. Since the first neuron of a module in the topological order has $u$ as its only antecedent, \emph{a graph in which every hidden neuron has at least two antecedents has no private module}.

\begin{lemma}\label{dag-lem:T}
Let $(B,u,t)$ be a private module and $s=(w_e)_{e\in E(B)}$. By~\textup{(i)} and~\textup{(ii)}, every $b\in B$ has a well-defined level $\lev(b)\in\{1,\ldots,L\}$, the number of edges on any path from $u$ to $b$, and
\[
  a_b=\tau_b(s)\,a_u^{\,r^{\lev(b)}},\qquad\sum_{b\in B\cap\ant(t)}w_{bt}\,a_b=T(s)\,a_u^{\,r^L},
\]
for polynomials $\tau_b$ and $T$ in $s$. Moreover, $T$ is homogeneous of degree one in the weights of edges into $t$ and of degree $r^L$ in the weights of edges out of $u$, and $f_\theta(x)$ depends on $s$ only through $T(s)$.
\end{lemma}

\begin{proof}
Any path from $u$ to $b$ inside $B$ can be extended to $t$, so two such paths of different lengths would contradict~(ii). Hence $\lev$ is well defined, every antecedent of $b$ has level $\lev(b)-1$ (with $\lev(u)=0$), and the formula for $a_b$ follows by induction. All antecedents of $t$ in $B$ have level $L$. By~(i), neurons in $B$ influence the rest of the network only through their contribution to $u_t$.
\end{proof}

\begin{proposition}[Laws of private modules]\label{dag-prop:module}
Let $\sigma(z)=z^r$, $r\geq2$.
\begin{runlist}{\textup{(\alph{runitem})}}

\item Let $(B,u,t)$ be a private module. Every $C^1$ function $\eta$ of $s=(w_e)_{e\in E(B)}$ with $\langle\nabla\eta,\nabla T\rangle=0$ is a conservation law. Near a generic parameter, with a nonzero incoming weight at every neuron of $B$, there are $\lvert E(B)\rvert-1$ independent laws of this kind, including the balances of neurons in $B$.

\item Let $B_1,\ldots,B_n$ be private modules whose edge sets $E(B_i)$ are pairwise disjoint. Then near a generic parameter there are at least $S+\sum_i\val(B_i)$ independent conservation laws, that is,
\[
  K\ \leq\ D-S-\sum_{i=1}^n\val(B_i).
\]
\end{runlist}
\end{proposition}

\begin{proof}
For~(a), Lemma~\ref{dag-lem:T} gives $f_\theta(x)=F(T(s),\theta',x)$, where $\theta'$ collects the remaining weights. The $s$-components of $X_x$ equal $\partial_TF\cdot\nabla T(s)$, so $\langle\nabla\eta,X_x\rangle=\partial_TF\,\langle\nabla\eta,\nabla T\rangle=0$.

By Euler's identity for the weights into $t$, we have $\nabla T\neq0$ wherever $T\neq0$, so the functions annihilated by $\nabla T$ on $\R^{E(B)}$ have $\lvert E(B)\rvert-1$ independent differentials. The balance $\delta_b$ of each $b\in B$ depends only on $s$, and $T$ is invariant under the rescaling of $b$, giving $\langle\nabla\delta_b,\nabla T\rangle=0$.

For~(b), fix a generic $\theta$ and let $A_i\subset\R^{E(B_i)}$ be the orthogonal complement of $\nabla T_i$, of dimension $\lvert E(B_i)\rvert-1$. These are the differentials of the laws from~(a), and they contain the differentials of the balances of neurons in $B_i$. It suffices to show that the differentials $d\delta_v$ of the $S-\sum_i\lvert B_i\rvert$ hidden neurons outside all $B_i$ are linearly independent modulo $A_1\oplus\cdots\oplus A_n$, giving total dimension $\sum_i(\lvert E(B_i)\rvert-1)+S-\sum_i\lvert B_i\rvert$.

Suppose $\sum_vc_v\,d\delta_v\in\bigoplus_iA_i$, and let $v$ be the first neuron with $c_v\neq0$. The coefficient of any edge $a\to v$ in this sum is $-2c_vw_{av}$, because $c_a=0$ for hidden neurons outside the modules. Thus every edge into $v$ lies in some $E(B_i)$, meaning $v$ is the exit $t_i$ of some module $B_i$.

Fix such an $i$. The $\R^{E(B_i)}$-component of the sum equals $-2c_v\,w_e$ on edges $e$ into $v=t_i$, a multiple of $c_{u_i}$ on edges out of the entry $u_i$, and zero elsewhere. Because $u_i$ precedes $v$ and lies outside all modules (as the $E(B_j)$ are disjoint), $c_{u_i}=0$. By Euler's identity, the inner product of this component with $\nabla T_i$ is $-2c_vT_i\neq0$, contradicting membership in $A_i$.
\end{proof}

\begin{remark}\label{dag-rem:layeredB}
In a layered network $(d_0,\ldots,d_{h-1},1)$, let $q$ be the first index with $d_q=1$. If $q\geq h-1$ there is no excess. If $q\leq h-2$, the neurons of layers $q+1,\ldots,h-1$ form a private module with entry the neuron of layer $q$ (the input if $q=0$) and exit the output, with $\val(B)=\sum_{\ell>q}d_\ell d_{\ell-1}-\sum_{q<\ell<h}d_\ell-1$. This matches the additional laws in Theorem~\ref{app-thm:monomial}(B). Proposition~\ref{dag-prop:module} is thus the general form of the upper bound in that theorem, and Conjecture~\ref{dag-conj:count} below is the general form of its statement.
\end{remark}

\begin{example}\label{dag-ex:three}
The following examples illustrate how the count depends on connectivity. Each graph is specified by the antecedents of its hidden neurons and output, with inputs $x_1,x_2$. In (2) and (3) there is no private module, and Conjecture~\ref{dag-conj:count} below predicts that there are no laws besides the balances.
\begin{runlist}{\textup{(\arabic{runitem})}}

\item \emph{Every depth has at least two neurons, with an additional law.} Neurons $v_1,v_2$ have antecedents $\{x_1,x_2\}$, $v_3,v_4$ have single antecedent $v_1$, $v_5$ has antecedents $\{v_1,v_2\}$, and the output has antecedents $\{v_3,v_4,v_5\}$.

Here $D=11$, $S=5$, and $K\leq5<D-S=6$ by Proposition~\ref{dag-prop:module}. The neurons $v_3,v_4$ form a private module with entry $v_1$ and exit the output: $u_o$ contains $(c_3w_3^r+c_4w_4^r)\,a_{v_1}^r$, so any function of $(w_3,w_4,c_3,c_4)$ annihilated by $\nabla(c_3w_3^r+c_4w_4^r)$ is a law.

\item \emph{A single neuron at depth two, and no private module.} Neurons $v_1,v_2$ have antecedents $\{x_1,x_2\}$, $v_3$ has $\{v_1,v_2\}$, $v_4$ has $\{v_1,v_3\}$, $v_5$ has $\{v_2,v_3\}$, and the output has $\{v_4,v_5\}$. Every path of maximal length passes through $v_3$, but every hidden neuron has two antecedents. Here $D=12$ and $S=5$, so the conjecture predicts $K=7$.

\item \emph{A scalar input, and no private module.} Input $x$ feeds $v_1$, $v_2$ has antecedents $\{x,v_1\}$, and the output has $\{x,v_1,v_2\}$, giving
\[
  f_\theta(x)=c_0x+c_1(w_1x)^r+c_2\bigl(w_2x+w_3(w_1x)^r\bigr)^r.
\]
Here $D=6$ and $S=2$, so the conjecture predicts $K=4$, whereas every layered network with scalar input and scalar output has $K=1$. The set $\{v_1,v_2\}$ satisfies~\textup{(i)} with entry $x$ and exit the output, but fails~\textup{(ii)}. Its weights enter through several coefficients.
\end{runlist}
\end{example}

For a graph $G$, let $m(G)$ be the maximum of $\sum_i\val(B_i)$ over all families of private modules sharing pairwise no neuron and no edge. By Proposition~\ref{dag-prop:module}, $K\leq D-S-m(G)$.

\begin{conjecture}\label{dag-conj:count}
Let $\sigma(z)=z^r$ with integer $r\geq2$, without biases, on a directed acyclic graph $G$ with one output. Then
\[
  K=D-S-m(G) :
\]
near a generic parameter there are exactly $S+m(G)$ independent conservation laws, the balances and the laws of private modules. In particular, if every hidden neuron has at least two antecedents, then $K=D-S$ and every conservation law is locally a function of the balances.
\end{conjecture}

For layered networks this is Theorem~\ref{app-thm:monomial} (Remark~\ref{dag-rem:layeredB}: if every layer below the output has width at least two there is no module).

\emph{Successors.} There is no condition on the number of successors, as in the layered case where every neuron of the last hidden layer has one successor. For ReLU networks on graphs, the known completeness statement assumes two antecedents and two successors for every neuron \citep{MPG25}.

\emph{Several outputs.} We expect the same count for several outputs, where $\fL(G)$ is generated by $\nabla_\theta f^o_\theta(x)$ over all outputs $o$. A module must exit through one vertex, so neurons feeding two outputs never belong to a module ending at an output. For layered networks $(d_0,\ldots,d_h)$ with $d_h\geq2$, this predicts completeness unless two layers of width one surround a wider layer, and that a scalar input alone adds no laws. For layered networks with no width-one layer before the last hidden layer, this is proved in Theorem~\ref{app-m-thm:ext}.

\emph{Modules with paths of several lengths.} If $B$ satisfies~\textup{(i)} and not~\textup{(ii)}, the weights $s$ enter through the coefficients $T_1,\ldots,T_k$ of a polynomial in $a_u$, and the laws supported on $s$ are those annihilated by the Lie algebra generated by $\nabla T_1,\ldots,\nabla T_k$. The conjecture says that there are no such laws besides the balances and the laws of smaller private modules inside $B$.

\subsection{Monomial networks with skip connections}\label{dag-sec:monomial}

Again let $\sigma(z)=z^r$ ($r\geq2$ integer), without biases and with one output. Write $\cK(G)\subseteq\R^D$ for the common kernel of the differentials $d\delta_v(\theta)$ at a fixed generic $\theta$. Then $\ev_\theta\fL(G)\subseteq\cK(G)$ and $\dim\cK(G)=D-S$, so the balances are complete if and only if equality holds.

\subsubsection{Leading parts}
On a graph, $f_\theta$ need not be homogeneous in $x$, yet its coefficients still generate $\fL(G)$: if $f_\theta(x)=\sum_\alpha c_\alpha(\theta)\,x^\alpha$, then $\fL(G)$ is generated by the fields $\nabla c_\alpha$. This lets us extract smaller networks inside $\fL(G)$.

\begin{lemma}[Leading parts]\label{dag-lem:leading}
Let $\omega\in\R^I$. Put $m(i)=\omega_i$ for $i\in I$, $m(v)=r\max_{a\in\ant(v)}m(a)$ for $v\in H$, and $m(o)=\max_{a\in\ant(o)}m(a)$.

Let $G_\omega$ be the subgraph retaining only the edges $a\to v$ where $m(a)$ is maximal among antecedents of $v$. Then the part of $f_\theta(x)$ of $\omega$-weight $m(o)$ equals the function of $G_\omega$ with weights from $\theta$, and all other terms have smaller weight. Hence $\fL(G)$ contains $\fL(G_\omega)$, supported on the weights of $G_\omega$.
\end{lemma}

\begin{proof}
Define $a^\omega_i=x_i$ and $a^\omega_v=\bigl(\sum_aw_{av}a^\omega_a\bigr)^r$, summing over antecedents with maximal $m(a)$. By induction in topological order, $a^\omega_v$ is homogeneous of $\omega$-weight $m(v)$ and $a_v-a^\omega_v$ has strictly smaller weight, as polynomial identities in $\theta$ and $x$. The same holds at the output. Thus the coefficients of the function of $G_\omega$ are precisely those $c_\alpha$ of $f_\theta$ with $\langle\omega,\alpha\rangle=m(o)$, and their gradients generate $\fL(G_\omega)$.
\end{proof}

With $\omega=(1,\ldots,1)$ and $\omega=(-1,\ldots,-1)$ we obtain the highest- and lowest-degree parts. For a layered network with skip connections, the highest-degree part is the layered network itself.

\subsubsection{Arbitrary skip connections}

\begin{theorem}\label{dag-thm:skip}
Let $r\geq2$ and let $G$ be obtained from the layered network $N=(d_0,\ldots,d_{h-1},1)$ with
$d_0,\ldots,d_{h-2}\geq2$ by adding an arbitrary set $E'$ of skip connections, into hidden neurons or into the output. Then $K(G)=D-S$: near a generic parameter every conservation law is a function of the balances of $G$.
\end{theorem}

The balance of a neuron with a skip connection contains the square of its weight, so the balances of
$G$ are not those of $N$.

\begin{proof}
We write the parameters of $G$ as $(\vartheta,s)$ with $\vartheta\in\R^{D_N}$ for $N$ and $s\in\R^{E'}$. A skip connection does not lie on a path of maximal length. So by Lemma~\ref{dag-lem:leading} with $\omega=(1,\ldots,1)$ the Lie algebra $\fL(G)$ contains the fields $(Z,0)$ with $Z\in\fL(N)$, and $Z$ depends on $\vartheta$ only. By Theorem~\ref{app-m-thm:ext} we have $K(N)=D_N-S$. Let $\vartheta_*$ be generic. The values of $\fL(G)$ at $(\vartheta_*,0)$ contain the space $\cK(N)\oplus0$ of dimension $D_N-S$. It suffices to show that they project onto $\R^{E'}$, since then $K(G)\geq D_N-S+\lvert E'\rvert=D-S$, and $K(G)\leq D-S$ by Proposition~\ref{dag-prop:H}.

Suppose that this fails. Then there are numbers $c_{ut}$ for $(u\to t)\in E'$, not all zero, such that the linear form with these coefficients on $\R^{E'}$ vanishes on the projection. At $s=0$ the component of $X_x$ in the direction of the edge $u\to t$ is $g_t(x)\,a_u(x)$, computed in $N$ with the parameter $\vartheta$. Let
\[
  F(\vartheta,x)=\sum_{(u\to t)\in E'}c_{ut}\,g_t(x)\,a_u(x).
\]
Let $Z_1,\ldots,Z_k\in\fL(N)$. At $s=0$ the component of the bracket $[Z_1,[\ldots,[Z_k,X_x]]]$ in the direction of $u\to t$ is obtained by applying the derivations $Z_k,\ldots,Z_1$ to $g_t(x)\,a_u(x)$, because the $Z_i$ have no component in $\R^{E'}$ and do not depend on $s$. Hence $F(\vartheta_*,x)=0$ and $Z_1\cdots Z_kF(\vartheta_*,x)=0$ for all $x$ and all such $Z_i$. Let $L$ be the level set of the balances of $N$ through $\vartheta_*$. Near $\vartheta_*$ its tangent spaces are spanned by the values of $\fL(N)$. If $Z_1,\ldots,Z_K\in\fL(N)$ form a basis of the tangent space at $\vartheta_*$, then the flows of these fields, applied to $\vartheta_*$ one after the other for times $\tau_1,\ldots,\tau_K$, give analytic coordinates on $L$, and all Taylor coefficients of $F(\cdot,x)$ in these coordinates vanish. So $F(\vartheta,x)=0$ for all $\vartheta\in L$ near $\vartheta_*$ and all $x$.

\emph{One pair of layers.} If $u$ belongs to layer $i$ and $t$ to layer $j\geq i+2$, then $g_t\,a_u$ is homogeneous in $x$ of degree $r^{h-1}-r^{j-1}+r^i$. The number $r^{j-1}-r^i=r^i(r^{j-1-i}-1)$ determines $i$ and then $j$, so terms of $F$ that belong to different pairs $(i,j)$ have different degrees. We may therefore assume that $c_{ut}\neq0$ only for $u$ in one layer $i$ and $t$ in one layer $j$.

\emph{Separation of the edges.} Let first $1\leq i$ and $j\leq h-1$. We have $a_u(x)=\sigma(u^i_u(x))$ and $g_t(x)=\Gamma_t(u^j(x))$, where
\[
  \Gamma_t(z)=r\,z_t^{r-1}\,\frac{\partial\Phi}{\partial a_t}\bigl(\sigma(z)\bigr),\qquad z\in\R^{d_j},
\]
and $\Phi(a)$ is the output of the layers $j+1,\ldots,h$ of $N$ as a function of the activations $a\in\R^{d_j}$. We fix a generic $x$ and move $\vartheta$ in $L$ near $\vartheta_*$ with the parameters of the layers $j+1,\ldots,h$ fixed. The balances of the layers after $j$ are then constant. The differentials of the others remain independent when they are restricted to the layers up to $j$, as in the proof of Theorem~\ref{app-thm:H}(iii). So these $\vartheta$ form a submanifold, whose tangent space at $\vartheta_*$ consists of the vectors $\tau\in\cK(N)$ with zero entries in the layers after $j$. By Lemma~\ref{app-m-lem:free} the differential of $\vartheta\mapsto(u^i(x),u^j(x))$ maps it onto $\R^{d_i}\times\R^{d_j}$. Hence $u^i(x)$ and $u^j(x)$ cover an open subset, while $\Phi$ does not change. So the polynomial $\sum_{u,t}c_{ut}\,\sigma(y_u)\,\Gamma_t(z)$ in $(y,z)$ vanishes. At the unit vectors $y=e_u$ and $z=e_t$ this gives $c_{ut}\,\Gamma_t(e_t)=0$, since $r\geq2$ and so $\Gamma_{t'}(e_t)=0$ for $t'\neq t$. The function $\Phi$ is homogeneous of degree $r^{h-1-j}$, so $\Gamma_t(e_t)=r^{h-j}\,\Phi(e_t)$ by Euler's identity. This is a nonzero polynomial in $\vartheta$ and does not vanish at $\vartheta_*$. Hence all $c_{ut}$ vanish, a contradiction.

The remaining cases are simpler. For $i=0$ we have $a_u(x)=x_u$. Hence $\sum_{u,t}c_{ut}\,x_u\,\Gamma_t(z)=0$ for generic $x$ and all $z$. For $j=h$ there is one $t$ and $g_t=1$. In both cases the same evaluation gives $c_{ut}=0$.
\end{proof}

\end{document}